\documentclass[sigconf,nonacm]{acmart}

\setcopyright{none}

\renewcommand\footnotetextcopyrightpermission[1]{}

\usepackage{
    booktabs,
    amsmath,
    graphicx,
    xcolor,
    microtype,
    needspace
}

\definecolor{medcyan}{HTML}{008B8B}

\hypersetup{
    colorlinks=true,
    urlcolor=medcyan,
    linkcolor=black,
    citecolor=black
}

\IfFileExists{libertine.sty}{}{\usepackage{lmodern}}

\newcommand{\nval}[1]{%
    \ifcsname claim#1\endcsname
        \csname claim#1\endcsname
    \else
        \PackageError{paper-evidence}
        {Missing numerical claim #1}
        {Restore the verified definition in generated/numbers.tex.}
    \fi
}

\newcommand{\pair}[2]{%
    #1 $=\nval{#2E}$,
    95\% CI $[\nval{#2L},\nval{#2U}]$,
    $p_H\nval{#2P}$
}

\newcommand{\projectwebsite}{%
    \href{https://supervise-intervene-improve.github.io}{%
        \textcolor{medcyan}{supervise-intervene-improve.github.io}}%
}

\expandafter\def\csname claimArecovery_logisticDesktopRGBestimate\endcsname{0.490}
\expandafter\def\csname claimArecovery_logisticDesktopRGBconf_low\endcsname{0.401}
\expandafter\def\csname claimArecovery_logisticDesktopRGBconf_high\endcsname{0.579}
\expandafter\def\csname claimArecovery_logisticVRRGBestimate\endcsname{0.353}
\expandafter\def\csname claimArecovery_logisticVRRGBconf_low\endcsname{0.269}
\expandafter\def\csname claimArecovery_logisticVRRGBconf_high\endcsname{0.448}
\expandafter\def\csname claimArecovery_logisticVRPointCloudestimate\endcsname{0.727}
\expandafter\def\csname claimArecovery_logisticVRPointCloudconf_low\endcsname{0.660}
\expandafter\def\csname claimArecovery_logisticVRPointCloudconf_high\endcsname{0.785}
\expandafter\def\csname claimArisk_at_request_lmmDesktopRGBestimate\endcsname{0.504}
\expandafter\def\csname claimArisk_at_request_lmmDesktopRGBconf_low\endcsname{0.477}
\expandafter\def\csname claimArisk_at_request_lmmDesktopRGBconf_high\endcsname{0.531}
\expandafter\def\csname claimArisk_at_request_lmmVRRGBestimate\endcsname{0.495}
\expandafter\def\csname claimArisk_at_request_lmmVRRGBconf_low\endcsname{0.467}
\expandafter\def\csname claimArisk_at_request_lmmVRRGBconf_high\endcsname{0.524}
\expandafter\def\csname claimArisk_at_request_lmmVRPointCloudestimate\endcsname{0.482}
\expandafter\def\csname claimArisk_at_request_lmmVRPointCloudconf_low\endcsname{0.460}
\expandafter\def\csname claimArisk_at_request_lmmVRPointCloudconf_high\endcsname{0.504}
\expandafter\def\csname claimArisk_frame_value_stale_sensitivityDesktopRGBestimate\endcsname{0.502}
\expandafter\def\csname claimArisk_frame_value_stale_sensitivityDesktopRGBconf_low\endcsname{0.478}
\expandafter\def\csname claimArisk_frame_value_stale_sensitivityDesktopRGBconf_high\endcsname{0.526}
\expandafter\def\csname claimArisk_frame_value_stale_sensitivityVRRGBestimate\endcsname{0.494}
\expandafter\def\csname claimArisk_frame_value_stale_sensitivityVRRGBconf_low\endcsname{0.469}
\expandafter\def\csname claimArisk_frame_value_stale_sensitivityVRRGBconf_high\endcsname{0.519}
\expandafter\def\csname claimArisk_frame_value_stale_sensitivityVRPointCloudestimate\endcsname{0.481}
\expandafter\def\csname claimArisk_frame_value_stale_sensitivityVRPointCloudconf_low\endcsname{0.460}
\expandafter\def\csname claimArisk_frame_value_stale_sensitivityVRPointCloudconf_high\endcsname{0.501}
\expandafter\def\csname claimAintervention_duration_lmmDesktopRGBestimate\endcsname{43.265}
\expandafter\def\csname claimAintervention_duration_lmmDesktopRGBconf_low\endcsname{36.621}
\expandafter\def\csname claimAintervention_duration_lmmDesktopRGBconf_high\endcsname{51.114}
\expandafter\def\csname claimAintervention_duration_lmmVRRGBestimate\endcsname{46.385}
\expandafter\def\csname claimAintervention_duration_lmmVRRGBconf_low\endcsname{39.241}
\expandafter\def\csname claimAintervention_duration_lmmVRRGBconf_high\endcsname{54.830}
\expandafter\def\csname claimAintervention_duration_lmmVRPointCloudestimate\endcsname{28.910}
\expandafter\def\csname claimAintervention_duration_lmmVRPointCloudconf_low\endcsname{24.784}
\expandafter\def\csname claimAintervention_duration_lmmVRPointCloudconf_high\endcsname{33.724}
\expandafter\def\csname claimAtakeover_time_lmmDesktopRGBestimate\endcsname{2.496}
\expandafter\def\csname claimAtakeover_time_lmmDesktopRGBconf_low\endcsname{2.274}
\expandafter\def\csname claimAtakeover_time_lmmDesktopRGBconf_high\endcsname{2.741}
\expandafter\def\csname claimAtakeover_time_lmmVRRGBestimate\endcsname{2.846}
\expandafter\def\csname claimAtakeover_time_lmmVRRGBconf_low\endcsname{2.591}
\expandafter\def\csname claimAtakeover_time_lmmVRRGBconf_high\endcsname{3.125}
\expandafter\def\csname claimAtakeover_time_lmmVRPointCloudestimate\endcsname{2.329}
\expandafter\def\csname claimAtakeover_time_lmmVRPointCloudconf_low\endcsname{2.152}
\expandafter\def\csname claimAtakeover_time_lmmVRPointCloudconf_high\endcsname{2.521}
\expandafter\def\csname claimAintervention_count_poissonDesktopRGBestimate\endcsname{0.970}
\expandafter\def\csname claimAintervention_count_poissonDesktopRGBconf_low\endcsname{0.836}
\expandafter\def\csname claimAintervention_count_poissonDesktopRGBconf_high\endcsname{1.126}
\expandafter\def\csname claimAintervention_count_poissonVRRGBestimate\endcsname{0.846}
\expandafter\def\csname claimAintervention_count_poissonVRRGBconf_low\endcsname{0.724}
\expandafter\def\csname claimAintervention_count_poissonVRRGBconf_high\endcsname{0.988}
\expandafter\def\csname claimAintervention_count_poissonVRPointCloudestimate\endcsname{1.324}
\expandafter\def\csname claimAintervention_count_poissonVRPointCloudconf_low\endcsname{1.165}
\expandafter\def\csname claimAintervention_count_poissonVRPointCloudconf_high\endcsname{1.503}
\expandafter\def\csname claimArepeated_intervention_logisticDesktopRGBestimate\endcsname{0.031}
\expandafter\def\csname claimArepeated_intervention_logisticDesktopRGBconf_low\endcsname{0.013}
\expandafter\def\csname claimArepeated_intervention_logisticDesktopRGBconf_high\endcsname{0.072}
\expandafter\def\csname claimArepeated_intervention_logisticVRRGBestimate\endcsname{0.070}
\expandafter\def\csname claimArepeated_intervention_logisticVRRGBconf_low\endcsname{0.036}
\expandafter\def\csname claimArepeated_intervention_logisticVRRGBconf_high\endcsname{0.132}
\expandafter\def\csname claimArepeated_intervention_logisticVRPointCloudestimate\endcsname{0.033}
\expandafter\def\csname claimArepeated_intervention_logisticVRPointCloudconf_low\endcsname{0.016}
\expandafter\def\csname claimArepeated_intervention_logisticVRPointCloudconf_high\endcsname{0.067}
\expandafter\def\csname claimAnasa_tlx_effortDesktopRGBestimate\endcsname{11.000}
\expandafter\def\csname claimAnasa_tlx_effortDesktopRGBconf_low\endcsname{9.076}
\expandafter\def\csname claimAnasa_tlx_effortDesktopRGBconf_high\endcsname{12.924}
\expandafter\def\csname claimAnasa_tlx_effortVRRGBestimate\endcsname{11.750}
\expandafter\def\csname claimAnasa_tlx_effortVRRGBconf_low\endcsname{9.826}
\expandafter\def\csname claimAnasa_tlx_effortVRRGBconf_high\endcsname{13.674}
\expandafter\def\csname claimAnasa_tlx_effortVRPointCloudestimate\endcsname{5.875}
\expandafter\def\csname claimAnasa_tlx_effortVRPointCloudconf_low\endcsname{3.951}
\expandafter\def\csname claimAnasa_tlx_effortVRPointCloudconf_high\endcsname{7.799}
\expandafter\def\csname claimAnasa_tlx_frustrationDesktopRGBestimate\endcsname{8.375}
\expandafter\def\csname claimAnasa_tlx_frustrationDesktopRGBconf_low\endcsname{6.235}
\expandafter\def\csname claimAnasa_tlx_frustrationDesktopRGBconf_high\endcsname{10.515}
\expandafter\def\csname claimAnasa_tlx_frustrationVRRGBestimate\endcsname{10.417}
\expandafter\def\csname claimAnasa_tlx_frustrationVRRGBconf_low\endcsname{8.277}
\expandafter\def\csname claimAnasa_tlx_frustrationVRRGBconf_high\endcsname{12.556}
\expandafter\def\csname claimAnasa_tlx_frustrationVRPointCloudestimate\endcsname{2.833}
\expandafter\def\csname claimAnasa_tlx_frustrationVRPointCloudconf_low\endcsname{0.694}
\expandafter\def\csname claimAnasa_tlx_frustrationVRPointCloudconf_high\endcsname{4.973}
\expandafter\def\csname claimAnasa_tlx_mental_demandDesktopRGBestimate\endcsname{12.083}
\expandafter\def\csname claimAnasa_tlx_mental_demandDesktopRGBconf_low\endcsname{10.310}
\expandafter\def\csname claimAnasa_tlx_mental_demandDesktopRGBconf_high\endcsname{13.857}
\expandafter\def\csname claimAnasa_tlx_mental_demandVRRGBestimate\endcsname{13.125}
\expandafter\def\csname claimAnasa_tlx_mental_demandVRRGBconf_low\endcsname{11.352}
\expandafter\def\csname claimAnasa_tlx_mental_demandVRRGBconf_high\endcsname{14.898}
\expandafter\def\csname claimAnasa_tlx_mental_demandVRPointCloudestimate\endcsname{5.750}
\expandafter\def\csname claimAnasa_tlx_mental_demandVRPointCloudconf_low\endcsname{3.977}
\expandafter\def\csname claimAnasa_tlx_mental_demandVRPointCloudconf_high\endcsname{7.523}
\expandafter\def\csname claimAnasa_tlx_performanceDesktopRGBestimate\endcsname{9.583}
\expandafter\def\csname claimAnasa_tlx_performanceDesktopRGBconf_low\endcsname{7.197}
\expandafter\def\csname claimAnasa_tlx_performanceDesktopRGBconf_high\endcsname{11.970}
\expandafter\def\csname claimAnasa_tlx_performanceVRRGBestimate\endcsname{9.750}
\expandafter\def\csname claimAnasa_tlx_performanceVRRGBconf_low\endcsname{7.363}
\expandafter\def\csname claimAnasa_tlx_performanceVRRGBconf_high\endcsname{12.137}
\expandafter\def\csname claimAnasa_tlx_performanceVRPointCloudestimate\endcsname{12.458}
\expandafter\def\csname claimAnasa_tlx_performanceVRPointCloudconf_low\endcsname{10.072}
\expandafter\def\csname claimAnasa_tlx_performanceVRPointCloudconf_high\endcsname{14.845}
\expandafter\def\csname claimAnasa_tlx_physical_demandDesktopRGBestimate\endcsname{7.417}
\expandafter\def\csname claimAnasa_tlx_physical_demandDesktopRGBconf_low\endcsname{5.396}
\expandafter\def\csname claimAnasa_tlx_physical_demandDesktopRGBconf_high\endcsname{9.438}
\expandafter\def\csname claimAnasa_tlx_physical_demandVRRGBestimate\endcsname{7.875}
\expandafter\def\csname claimAnasa_tlx_physical_demandVRRGBconf_low\endcsname{5.854}
\expandafter\def\csname claimAnasa_tlx_physical_demandVRRGBconf_high\endcsname{9.896}
\expandafter\def\csname claimAnasa_tlx_physical_demandVRPointCloudestimate\endcsname{5.042}
\expandafter\def\csname claimAnasa_tlx_physical_demandVRPointCloudconf_low\endcsname{3.021}
\expandafter\def\csname claimAnasa_tlx_physical_demandVRPointCloudconf_high\endcsname{7.063}
\expandafter\def\csname claimAnasa_tlx_temporal_demandDesktopRGBestimate\endcsname{8.833}
\expandafter\def\csname claimAnasa_tlx_temporal_demandDesktopRGBconf_low\endcsname{6.911}
\expandafter\def\csname claimAnasa_tlx_temporal_demandDesktopRGBconf_high\endcsname{10.756}
\expandafter\def\csname claimAnasa_tlx_temporal_demandVRRGBestimate\endcsname{9.792}
\expandafter\def\csname claimAnasa_tlx_temporal_demandVRRGBconf_low\endcsname{7.869}
\expandafter\def\csname claimAnasa_tlx_temporal_demandVRRGBconf_high\endcsname{11.714}
\expandafter\def\csname claimAnasa_tlx_temporal_demandVRPointCloudestimate\endcsname{5.292}
\expandafter\def\csname claimAnasa_tlx_temporal_demandVRPointCloudconf_low\endcsname{3.369}
\expandafter\def\csname claimAnasa_tlx_temporal_demandVRPointCloudconf_high\endcsname{7.214}
\expandafter\def\csname claimBrecovery_logisticKTestimate\endcsname{0.889}
\expandafter\def\csname claimBrecovery_logisticKTconf_low\endcsname{0.830}
\expandafter\def\csname claimBrecovery_logisticKTconf_high\endcsname{0.929}
\expandafter\def\csname claimBrecovery_logisticMCestimate\endcsname{0.783}
\expandafter\def\csname claimBrecovery_logisticMCconf_low\endcsname{0.701}
\expandafter\def\csname claimBrecovery_logisticMCconf_high\endcsname{0.847}
\expandafter\def\csname claimBrecovery_logisticFACTRestimate\endcsname{0.847}
\expandafter\def\csname claimBrecovery_logisticFACTRconf_low\endcsname{0.772}
\expandafter\def\csname claimBrecovery_logisticFACTRconf_high\endcsname{0.900}
\expandafter\def\csname claimBhuman_completed_recovery_logisticKTestimate\endcsname{0.818}
\expandafter\def\csname claimBhuman_completed_recovery_logisticKTconf_low\endcsname{0.745}
\expandafter\def\csname claimBhuman_completed_recovery_logisticKTconf_high\endcsname{0.873}
\expandafter\def\csname claimBhuman_completed_recovery_logisticMCestimate\endcsname{0.666}
\expandafter\def\csname claimBhuman_completed_recovery_logisticMCconf_low\endcsname{0.575}
\expandafter\def\csname claimBhuman_completed_recovery_logisticMCconf_high\endcsname{0.746}
\expandafter\def\csname claimBhuman_completed_recovery_logisticFACTRestimate\endcsname{0.699}
\expandafter\def\csname claimBhuman_completed_recovery_logisticFACTRconf_low\endcsname{0.606}
\expandafter\def\csname claimBhuman_completed_recovery_logisticFACTRconf_high\endcsname{0.778}
\expandafter\def\csname claimBrisk_at_request_lmmKTestimate\endcsname{0.514}
\expandafter\def\csname claimBrisk_at_request_lmmKTconf_low\endcsname{0.486}
\expandafter\def\csname claimBrisk_at_request_lmmKTconf_high\endcsname{0.541}
\expandafter\def\csname claimBrisk_at_request_lmmMCestimate\endcsname{0.504}
\expandafter\def\csname claimBrisk_at_request_lmmMCconf_low\endcsname{0.477}
\expandafter\def\csname claimBrisk_at_request_lmmMCconf_high\endcsname{0.531}
\expandafter\def\csname claimBrisk_at_request_lmmFACTRestimate\endcsname{0.540}
\expandafter\def\csname claimBrisk_at_request_lmmFACTRconf_low\endcsname{0.511}
\expandafter\def\csname claimBrisk_at_request_lmmFACTRconf_high\endcsname{0.568}
\expandafter\def\csname claimBrisk_nearest_wall_sensitivityKTestimate\endcsname{0.509}
\expandafter\def\csname claimBrisk_nearest_wall_sensitivityKTconf_low\endcsname{0.485}
\expandafter\def\csname claimBrisk_nearest_wall_sensitivityKTconf_high\endcsname{0.532}
\expandafter\def\csname claimBrisk_nearest_wall_sensitivityMCestimate\endcsname{0.500}
\expandafter\def\csname claimBrisk_nearest_wall_sensitivityMCconf_low\endcsname{0.478}
\expandafter\def\csname claimBrisk_nearest_wall_sensitivityMCconf_high\endcsname{0.522}
\expandafter\def\csname claimBrisk_nearest_wall_sensitivityFACTRestimate\endcsname{0.536}
\expandafter\def\csname claimBrisk_nearest_wall_sensitivityFACTRconf_low\endcsname{0.511}
\expandafter\def\csname claimBrisk_nearest_wall_sensitivityFACTRconf_high\endcsname{0.561}
\expandafter\def\csname claimBintervention_duration_lmmKTestimate\endcsname{29.268}
\expandafter\def\csname claimBintervention_duration_lmmKTconf_low\endcsname{25.425}
\expandafter\def\csname claimBintervention_duration_lmmKTconf_high\endcsname{33.693}
\expandafter\def\csname claimBintervention_duration_lmmMCestimate\endcsname{29.534}
\expandafter\def\csname claimBintervention_duration_lmmMCconf_low\endcsname{25.708}
\expandafter\def\csname claimBintervention_duration_lmmMCconf_high\endcsname{33.930}
\expandafter\def\csname claimBintervention_duration_lmmFACTRestimate\endcsname{35.235}
\expandafter\def\csname claimBintervention_duration_lmmFACTRconf_low\endcsname{30.487}
\expandafter\def\csname claimBintervention_duration_lmmFACTRconf_high\endcsname{40.724}
\expandafter\def\csname claimBtotal_intervention_time_lmmKTestimate\endcsname{33.135}
\expandafter\def\csname claimBtotal_intervention_time_lmmKTconf_low\endcsname{29.032}
\expandafter\def\csname claimBtotal_intervention_time_lmmKTconf_high\endcsname{37.818}
\expandafter\def\csname claimBtotal_intervention_time_lmmMCestimate\endcsname{29.869}
\expandafter\def\csname claimBtotal_intervention_time_lmmMCconf_low\endcsname{26.215}
\expandafter\def\csname claimBtotal_intervention_time_lmmMCconf_high\endcsname{34.032}
\expandafter\def\csname claimBtotal_intervention_time_lmmFACTRestimate\endcsname{41.487}
\expandafter\def\csname claimBtotal_intervention_time_lmmFACTRconf_low\endcsname{36.224}
\expandafter\def\csname claimBtotal_intervention_time_lmmFACTRconf_high\endcsname{47.515}
\expandafter\def\csname claimBtakeover_time_lmmKTestimate\endcsname{2.181}
\expandafter\def\csname claimBtakeover_time_lmmKTconf_low\endcsname{2.024}
\expandafter\def\csname claimBtakeover_time_lmmKTconf_high\endcsname{2.351}
\expandafter\def\csname claimBtakeover_time_lmmMCestimate\endcsname{0.0014}
\expandafter\def\csname claimBtakeover_time_lmmMCconf_low\endcsname{0.0013}
\expandafter\def\csname claimBtakeover_time_lmmMCconf_high\endcsname{0.0015}
\expandafter\def\csname claimBtakeover_time_lmmFACTRestimate\endcsname{2.738}
\expandafter\def\csname claimBtakeover_time_lmmFACTRconf_low\endcsname{2.529}
\expandafter\def\csname claimBtakeover_time_lmmFACTRconf_high\endcsname{2.965}
\expandafter\def\csname claimBintervention_count_poissonKTestimate\endcsname{1.321}
\expandafter\def\csname claimBintervention_count_poissonKTconf_low\endcsname{1.139}
\expandafter\def\csname claimBintervention_count_poissonKTconf_high\endcsname{1.534}
\expandafter\def\csname claimBintervention_count_poissonMCestimate\endcsname{1.437}
\expandafter\def\csname claimBintervention_count_poissonMCconf_low\endcsname{1.242}
\expandafter\def\csname claimBintervention_count_poissonMCconf_high\endcsname{1.662}
\expandafter\def\csname claimBintervention_count_poissonFACTRestimate\endcsname{1.099}
\expandafter\def\csname claimBintervention_count_poissonFACTRconf_low\endcsname{0.939}
\expandafter\def\csname claimBintervention_count_poissonFACTRconf_high\endcsname{1.287}
\expandafter\def\csname claimBrepeated_intervention_logisticKTestimate\endcsname{0.016}
\expandafter\def\csname claimBrepeated_intervention_logisticKTconf_low\endcsname{0.006}
\expandafter\def\csname claimBrepeated_intervention_logisticKTconf_high\endcsname{0.043}
\expandafter\def\csname claimBrepeated_intervention_logisticMCestimate\endcsname{0.043}
\expandafter\def\csname claimBrepeated_intervention_logisticMCconf_low\endcsname{0.019}
\expandafter\def\csname claimBrepeated_intervention_logisticMCconf_high\endcsname{0.090}
\expandafter\def\csname claimBrepeated_intervention_logisticFACTRestimate\endcsname{0.011}
\expandafter\def\csname claimBrepeated_intervention_logisticFACTRconf_low\endcsname{0.003}
\expandafter\def\csname claimBrepeated_intervention_logisticFACTRconf_high\endcsname{0.040}
\expandafter\def\csname claimBnasa_tlx_effortKTestimate\endcsname{7.167}
\expandafter\def\csname claimBnasa_tlx_effortKTconf_low\endcsname{5.278}
\expandafter\def\csname claimBnasa_tlx_effortKTconf_high\endcsname{9.056}
\expandafter\def\csname claimBnasa_tlx_effortMCestimate\endcsname{8.875}
\expandafter\def\csname claimBnasa_tlx_effortMCconf_low\endcsname{6.986}
\expandafter\def\csname claimBnasa_tlx_effortMCconf_high\endcsname{10.764}
\expandafter\def\csname claimBnasa_tlx_effortFACTRestimate\endcsname{8.292}
\expandafter\def\csname claimBnasa_tlx_effortFACTRconf_low\endcsname{6.403}
\expandafter\def\csname claimBnasa_tlx_effortFACTRconf_high\endcsname{10.181}
\expandafter\def\csname claimBnasa_tlx_frustrationKTestimate\endcsname{3.708}
\expandafter\def\csname claimBnasa_tlx_frustrationKTconf_low\endcsname{1.778}
\expandafter\def\csname claimBnasa_tlx_frustrationKTconf_high\endcsname{5.639}
\expandafter\def\csname claimBnasa_tlx_frustrationMCestimate\endcsname{7.333}
\expandafter\def\csname claimBnasa_tlx_frustrationMCconf_low\endcsname{5.403}
\expandafter\def\csname claimBnasa_tlx_frustrationMCconf_high\endcsname{9.264}
\expandafter\def\csname claimBnasa_tlx_frustrationFACTRestimate\endcsname{5.417}
\expandafter\def\csname claimBnasa_tlx_frustrationFACTRconf_low\endcsname{3.486}
\expandafter\def\csname claimBnasa_tlx_frustrationFACTRconf_high\endcsname{7.347}
\expandafter\def\csname claimBnasa_tlx_mental_demandKTestimate\endcsname{5.208}
\expandafter\def\csname claimBnasa_tlx_mental_demandKTconf_low\endcsname{3.331}
\expandafter\def\csname claimBnasa_tlx_mental_demandKTconf_high\endcsname{7.086}
\expandafter\def\csname claimBnasa_tlx_mental_demandMCestimate\endcsname{8.500}
\expandafter\def\csname claimBnasa_tlx_mental_demandMCconf_low\endcsname{6.623}
\expandafter\def\csname claimBnasa_tlx_mental_demandMCconf_high\endcsname{10.377}
\expandafter\def\csname claimBnasa_tlx_mental_demandFACTRestimate\endcsname{8.250}
\expandafter\def\csname claimBnasa_tlx_mental_demandFACTRconf_low\endcsname{6.373}
\expandafter\def\csname claimBnasa_tlx_mental_demandFACTRconf_high\endcsname{10.127}
\expandafter\def\csname claimBnasa_tlx_performanceKTestimate\endcsname{15.667}
\expandafter\def\csname claimBnasa_tlx_performanceKTconf_low\endcsname{13.699}
\expandafter\def\csname claimBnasa_tlx_performanceKTconf_high\endcsname{17.635}
\expandafter\def\csname claimBnasa_tlx_performanceMCestimate\endcsname{13.000}
\expandafter\def\csname claimBnasa_tlx_performanceMCconf_low\endcsname{11.032}
\expandafter\def\csname claimBnasa_tlx_performanceMCconf_high\endcsname{14.968}
\expandafter\def\csname claimBnasa_tlx_performanceFACTRestimate\endcsname{13.917}
\expandafter\def\csname claimBnasa_tlx_performanceFACTRconf_low\endcsname{11.949}
\expandafter\def\csname claimBnasa_tlx_performanceFACTRconf_high\endcsname{15.885}
\expandafter\def\csname claimBnasa_tlx_physical_demandKTestimate\endcsname{8.583}
\expandafter\def\csname claimBnasa_tlx_physical_demandKTconf_low\endcsname{6.717}
\expandafter\def\csname claimBnasa_tlx_physical_demandKTconf_high\endcsname{10.449}
\expandafter\def\csname claimBnasa_tlx_physical_demandMCestimate\endcsname{7.667}
\expandafter\def\csname claimBnasa_tlx_physical_demandMCconf_low\endcsname{5.801}
\expandafter\def\csname claimBnasa_tlx_physical_demandMCconf_high\endcsname{9.533}
\expandafter\def\csname claimBnasa_tlx_physical_demandFACTRestimate\endcsname{6.875}
\expandafter\def\csname claimBnasa_tlx_physical_demandFACTRconf_low\endcsname{5.009}
\expandafter\def\csname claimBnasa_tlx_physical_demandFACTRconf_high\endcsname{8.741}
\expandafter\def\csname claimBnasa_tlx_temporal_demandKTestimate\endcsname{5.583}
\expandafter\def\csname claimBnasa_tlx_temporal_demandKTconf_low\endcsname{3.761}
\expandafter\def\csname claimBnasa_tlx_temporal_demandKTconf_high\endcsname{7.405}
\expandafter\def\csname claimBnasa_tlx_temporal_demandMCestimate\endcsname{8.208}
\expandafter\def\csname claimBnasa_tlx_temporal_demandMCconf_low\endcsname{6.386}
\expandafter\def\csname claimBnasa_tlx_temporal_demandMCconf_high\endcsname{10.030}
\expandafter\def\csname claimBnasa_tlx_temporal_demandFACTRestimate\endcsname{7.167}
\expandafter\def\csname claimBnasa_tlx_temporal_demandFACTRconf_low\endcsname{5.345}
\expandafter\def\csname claimBnasa_tlx_temporal_demandFACTRconf_high\endcsname{8.989}
\expandafter\def\csname claimCactive_correctionF1estimate\endcsname{29.174}
\expandafter\def\csname claimCactive_correctionF1conf_low\endcsname{25.572}
\expandafter\def\csname claimCactive_correctionF1conf_high\endcsname{33.285}
\expandafter\def\csname claimCactive_correctionF3estimate\endcsname{29.910}
\expandafter\def\csname claimCactive_correctionF3conf_low\endcsname{26.393}
\expandafter\def\csname claimCactive_correctionF3conf_high\endcsname{33.895}
\expandafter\def\csname claimCactive_correctionF6estimate\endcsname{27.442}
\expandafter\def\csname claimCactive_correctionF6conf_low\endcsname{24.283}
\expandafter\def\csname claimCactive_correctionF6conf_high\endcsname{31.012}
\expandafter\def\csname claimCactive_correctionF9estimate\endcsname{30.832}
\expandafter\def\csname claimCactive_correctionF9conf_low\endcsname{27.287}
\expandafter\def\csname claimCactive_correctionF9conf_high\endcsname{34.837}
\expandafter\def\csname claimCcompleted_response_delayF1estimate\endcsname{6.600}
\expandafter\def\csname claimCcompleted_response_delayF1conf_low\endcsname{5.578}
\expandafter\def\csname claimCcompleted_response_delayF1conf_high\endcsname{7.809}
\expandafter\def\csname claimCcompleted_response_delayF3estimate\endcsname{17.678}
\expandafter\def\csname claimCcompleted_response_delayF3conf_low\endcsname{15.245}
\expandafter\def\csname claimCcompleted_response_delayF3conf_high\endcsname{20.500}
\expandafter\def\csname claimCcompleted_response_delayF6estimate\endcsname{21.984}
\expandafter\def\csname claimCcompleted_response_delayF6conf_low\endcsname{18.950}
\expandafter\def\csname claimCcompleted_response_delayF6conf_high\endcsname{25.504}
\expandafter\def\csname claimCcompleted_response_delayF9estimate\endcsname{21.134}
\expandafter\def\csname claimCcompleted_response_delayF9conf_low\endcsname{17.953}
\expandafter\def\csname claimCcompleted_response_delayF9conf_high\endcsname{24.878}
\expandafter\def\csname claimCcoverageF1estimate\endcsname{0.957}
\expandafter\def\csname claimCcoverageF1conf_low\endcsname{0.912}
\expandafter\def\csname claimCcoverageF1conf_high\endcsname{0.980}
\expandafter\def\csname claimCcoverageF3estimate\endcsname{0.530}
\expandafter\def\csname claimCcoverageF3conf_low\endcsname{0.474}
\expandafter\def\csname claimCcoverageF3conf_high\endcsname{0.585}
\expandafter\def\csname claimCcoverageF6estimate\endcsname{0.234}
\expandafter\def\csname claimCcoverageF6conf_low\endcsname{0.202}
\expandafter\def\csname claimCcoverageF6conf_high\endcsname{0.268}
\expandafter\def\csname claimCcoverageF9estimate\endcsname{0.156}
\expandafter\def\csname claimCcoverageF9conf_low\endcsname{0.134}
\expandafter\def\csname claimCcoverageF9conf_high\endcsname{0.180}
\expandafter\def\csname claimCfleet_attention_switchF3estimate\endcsname{5.458}
\expandafter\def\csname claimCfleet_attention_switchF3conf_low\endcsname{4.970}
\expandafter\def\csname claimCfleet_attention_switchF3conf_high\endcsname{5.946}
\expandafter\def\csname claimCfleet_attention_switchF6estimate\endcsname{5.208}
\expandafter\def\csname claimCfleet_attention_switchF6conf_low\endcsname{4.714}
\expandafter\def\csname claimCfleet_attention_switchF6conf_high\endcsname{5.703}
\expandafter\def\csname claimCfleet_attention_switchF9estimate\endcsname{4.833}
\expandafter\def\csname claimCfleet_attention_switchF9conf_low\endcsname{4.175}
\expandafter\def\csname claimCfleet_attention_switchF9conf_high\endcsname{5.492}
\expandafter\def\csname claimCfleet_awarenessF1estimate\endcsname{6.583}
\expandafter\def\csname claimCfleet_awarenessF1conf_low\endcsname{6.259}
\expandafter\def\csname claimCfleet_awarenessF1conf_high\endcsname{6.908}
\expandafter\def\csname claimCfleet_awarenessF3estimate\endcsname{5.833}
\expandafter\def\csname claimCfleet_awarenessF3conf_low\endcsname{5.485}
\expandafter\def\csname claimCfleet_awarenessF3conf_high\endcsname{6.182}
\expandafter\def\csname claimCfleet_awarenessF6estimate\endcsname{5.417}
\expandafter\def\csname claimCfleet_awarenessF6conf_low\endcsname{4.917}
\expandafter\def\csname claimCfleet_awarenessF6conf_high\endcsname{5.917}
\expandafter\def\csname claimCfleet_awarenessF9estimate\endcsname{5.083}
\expandafter\def\csname claimCfleet_awarenessF9conf_low\endcsname{4.374}
\expandafter\def\csname claimCfleet_awarenessF9conf_high\endcsname{5.792}
\expandafter\def\csname claimCfleet_keep_upF1estimate\endcsname{6.250}
\expandafter\def\csname claimCfleet_keep_upF1conf_low\endcsname{5.867}
\expandafter\def\csname claimCfleet_keep_upF1conf_high\endcsname{6.633}
\expandafter\def\csname claimCfleet_keep_upF3estimate\endcsname{5.875}
\expandafter\def\csname claimCfleet_keep_upF3conf_low\endcsname{5.478}
\expandafter\def\csname claimCfleet_keep_upF3conf_high\endcsname{6.272}
\expandafter\def\csname claimCfleet_keep_upF6estimate\endcsname{5.333}
\expandafter\def\csname claimCfleet_keep_upF6conf_low\endcsname{4.873}
\expandafter\def\csname claimCfleet_keep_upF6conf_high\endcsname{5.794}
\expandafter\def\csname claimCfleet_keep_upF9estimate\endcsname{5.167}
\expandafter\def\csname claimCfleet_keep_upF9conf_low\endcsname{4.608}
\expandafter\def\csname claimCfleet_keep_upF9conf_high\endcsname{5.726}
\expandafter\def\csname claimCfleet_prioritizationF3estimate\endcsname{5.083}
\expandafter\def\csname claimCfleet_prioritizationF3conf_low\endcsname{4.521}
\expandafter\def\csname claimCfleet_prioritizationF3conf_high\endcsname{5.645}
\expandafter\def\csname claimCfleet_prioritizationF6estimate\endcsname{4.792}
\expandafter\def\csname claimCfleet_prioritizationF6conf_low\endcsname{4.236}
\expandafter\def\csname claimCfleet_prioritizationF6conf_high\endcsname{5.347}
\expandafter\def\csname claimCfleet_prioritizationF9estimate\endcsname{3.750}
\expandafter\def\csname claimCfleet_prioritizationF9conf_low\endcsname{3.091}
\expandafter\def\csname claimCfleet_prioritizationF9conf_high\endcsname{4.409}
\expandafter\def\csname claimCfleet_response_timeF1estimate\endcsname{6.542}
\expandafter\def\csname claimCfleet_response_timeF1conf_low\endcsname{5.975}
\expandafter\def\csname claimCfleet_response_timeF1conf_high\endcsname{7.108}
\expandafter\def\csname claimCfleet_response_timeF3estimate\endcsname{5.667}
\expandafter\def\csname claimCfleet_response_timeF3conf_low\endcsname{5.100}
\expandafter\def\csname claimCfleet_response_timeF3conf_high\endcsname{6.233}
\expandafter\def\csname claimCfleet_response_timeF6estimate\endcsname{5.042}
\expandafter\def\csname claimCfleet_response_timeF6conf_low\endcsname{4.475}
\expandafter\def\csname claimCfleet_response_timeF6conf_high\endcsname{5.608}
\expandafter\def\csname claimCfleet_response_timeF9estimate\endcsname{4.042}
\expandafter\def\csname claimCfleet_response_timeF9conf_low\endcsname{3.475}
\expandafter\def\csname claimCfleet_response_timeF9conf_high\endcsname{4.608}
\expandafter\def\csname claimCmean_concurrent_needsF1estimate\endcsname{0.126}
\expandafter\def\csname claimCmean_concurrent_needsF1conf_low\endcsname{0.094}
\expandafter\def\csname claimCmean_concurrent_needsF1conf_high\endcsname{0.159}
\expandafter\def\csname claimCmean_concurrent_needsF3estimate\endcsname{1.198}
\expandafter\def\csname claimCmean_concurrent_needsF3conf_low\endcsname{1.137}
\expandafter\def\csname claimCmean_concurrent_needsF3conf_high\endcsname{1.261}
\expandafter\def\csname claimCmean_concurrent_needsF6estimate\endcsname{3.392}
\expandafter\def\csname claimCmean_concurrent_needsF6conf_low\endcsname{3.270}
\expandafter\def\csname claimCmean_concurrent_needsF6conf_high\endcsname{3.518}
\expandafter\def\csname claimCmean_concurrent_needsF9estimate\endcsname{5.233}
\expandafter\def\csname claimCmean_concurrent_needsF9conf_low\endcsname{5.059}
\expandafter\def\csname claimCmean_concurrent_needsF9conf_high\endcsname{5.411}
\expandafter\def\csname claimCmissedF3estimate\endcsname{0.390}
\expandafter\def\csname claimCmissedF3conf_low\endcsname{0.332}
\expandafter\def\csname claimCmissedF3conf_high\endcsname{0.451}
\expandafter\def\csname claimCmissedF6estimate\endcsname{0.732}
\expandafter\def\csname claimCmissedF6conf_low\endcsname{0.691}
\expandafter\def\csname claimCmissedF6conf_high\endcsname{0.769}
\expandafter\def\csname claimCmissedF9estimate\endcsname{0.824}
\expandafter\def\csname claimCmissedF9conf_low\endcsname{0.795}
\expandafter\def\csname claimCmissedF9conf_high\endcsname{0.850}
\expandafter\def\csname claimCnasa_effortF1estimate\endcsname{5.583}
\expandafter\def\csname claimCnasa_effortF1conf_low\endcsname{3.481}
\expandafter\def\csname claimCnasa_effortF1conf_high\endcsname{7.686}
\expandafter\def\csname claimCnasa_effortF3estimate\endcsname{7.125}
\expandafter\def\csname claimCnasa_effortF3conf_low\endcsname{5.098}
\expandafter\def\csname claimCnasa_effortF3conf_high\endcsname{9.152}
\expandafter\def\csname claimCnasa_effortF6estimate\endcsname{8.167}
\expandafter\def\csname claimCnasa_effortF6conf_low\endcsname{6.192}
\expandafter\def\csname claimCnasa_effortF6conf_high\endcsname{10.141}
\expandafter\def\csname claimCnasa_effortF9estimate\endcsname{9.458}
\expandafter\def\csname claimCnasa_effortF9conf_low\endcsname{7.457}
\expandafter\def\csname claimCnasa_effortF9conf_high\endcsname{11.459}
\expandafter\def\csname claimCnasa_frustrationF1estimate\endcsname{3.042}
\expandafter\def\csname claimCnasa_frustrationF1conf_low\endcsname{1.828}
\expandafter\def\csname claimCnasa_frustrationF1conf_high\endcsname{4.255}
\expandafter\def\csname claimCnasa_frustrationF3estimate\endcsname{3.583}
\expandafter\def\csname claimCnasa_frustrationF3conf_low\endcsname{2.264}
\expandafter\def\csname claimCnasa_frustrationF3conf_high\endcsname{4.903}
\expandafter\def\csname claimCnasa_frustrationF6estimate\endcsname{4.208}
\expandafter\def\csname claimCnasa_frustrationF6conf_low\endcsname{2.664}
\expandafter\def\csname claimCnasa_frustrationF6conf_high\endcsname{5.752}
\expandafter\def\csname claimCnasa_frustrationF9estimate\endcsname{4.875}
\expandafter\def\csname claimCnasa_frustrationF9conf_low\endcsname{3.054}
\expandafter\def\csname claimCnasa_frustrationF9conf_high\endcsname{6.696}
\expandafter\def\csname claimCnasa_mentalF1estimate\endcsname{3.917}
\expandafter\def\csname claimCnasa_mentalF1conf_low\endcsname{2.285}
\expandafter\def\csname claimCnasa_mentalF1conf_high\endcsname{5.549}
\expandafter\def\csname claimCnasa_mentalF3estimate\endcsname{5.083}
\expandafter\def\csname claimCnasa_mentalF3conf_low\endcsname{3.528}
\expandafter\def\csname claimCnasa_mentalF3conf_high\endcsname{6.639}
\expandafter\def\csname claimCnasa_mentalF6estimate\endcsname{5.667}
\expandafter\def\csname claimCnasa_mentalF6conf_low\endcsname{4.172}
\expandafter\def\csname claimCnasa_mentalF6conf_high\endcsname{7.162}
\expandafter\def\csname claimCnasa_mentalF9estimate\endcsname{6.292}
\expandafter\def\csname claimCnasa_mentalF9conf_low\endcsname{4.786}
\expandafter\def\csname claimCnasa_mentalF9conf_high\endcsname{7.798}
\expandafter\def\csname claimCnasa_performanceF1estimate\endcsname{16.292}
\expandafter\def\csname claimCnasa_performanceF1conf_low\endcsname{14.871}
\expandafter\def\csname claimCnasa_performanceF1conf_high\endcsname{17.712}
\expandafter\def\csname claimCnasa_performanceF3estimate\endcsname{15.542}
\expandafter\def\csname claimCnasa_performanceF3conf_low\endcsname{14.131}
\expandafter\def\csname claimCnasa_performanceF3conf_high\endcsname{16.952}
\expandafter\def\csname claimCnasa_performanceF6estimate\endcsname{15.083}
\expandafter\def\csname claimCnasa_performanceF6conf_low\endcsname{13.610}
\expandafter\def\csname claimCnasa_performanceF6conf_high\endcsname{16.557}
\expandafter\def\csname claimCnasa_performanceF9estimate\endcsname{13.833}
\expandafter\def\csname claimCnasa_performanceF9conf_low\endcsname{12.214}
\expandafter\def\csname claimCnasa_performanceF9conf_high\endcsname{15.453}
\expandafter\def\csname claimCnasa_physicalF1estimate\endcsname{5.458}
\expandafter\def\csname claimCnasa_physicalF1conf_low\endcsname{3.631}
\expandafter\def\csname claimCnasa_physicalF1conf_high\endcsname{7.286}
\expandafter\def\csname claimCnasa_physicalF3estimate\endcsname{6.000}
\expandafter\def\csname claimCnasa_physicalF3conf_low\endcsname{4.276}
\expandafter\def\csname claimCnasa_physicalF3conf_high\endcsname{7.724}
\expandafter\def\csname claimCnasa_physicalF6estimate\endcsname{6.208}
\expandafter\def\csname claimCnasa_physicalF6conf_low\endcsname{4.452}
\expandafter\def\csname claimCnasa_physicalF6conf_high\endcsname{7.965}
\expandafter\def\csname claimCnasa_physicalF9estimate\endcsname{7.583}
\expandafter\def\csname claimCnasa_physicalF9conf_low\endcsname{5.584}
\expandafter\def\csname claimCnasa_physicalF9conf_high\endcsname{9.583}
\expandafter\def\csname claimCnasa_temporalF1estimate\endcsname{4.500}
\expandafter\def\csname claimCnasa_temporalF1conf_low\endcsname{2.726}
\expandafter\def\csname claimCnasa_temporalF1conf_high\endcsname{6.274}
\expandafter\def\csname claimCnasa_temporalF3estimate\endcsname{4.958}
\expandafter\def\csname claimCnasa_temporalF3conf_low\endcsname{3.229}
\expandafter\def\csname claimCnasa_temporalF3conf_high\endcsname{6.688}
\expandafter\def\csname claimCnasa_temporalF6estimate\endcsname{5.667}
\expandafter\def\csname claimCnasa_temporalF6conf_low\endcsname{3.893}
\expandafter\def\csname claimCnasa_temporalF6conf_high\endcsname{7.441}
\expandafter\def\csname claimCnasa_temporalF9estimate\endcsname{7.292}
\expandafter\def\csname claimCnasa_temporalF9conf_low\endcsname{5.349}
\expandafter\def\csname claimCnasa_temporalF9conf_high\endcsname{9.234}
\expandafter\def\csname claimCnasa_unweighted_overallF1estimate\endcsname{6.465}
\expandafter\def\csname claimCnasa_unweighted_overallF1conf_low\endcsname{5.368}
\expandafter\def\csname claimCnasa_unweighted_overallF1conf_high\endcsname{7.562}
\expandafter\def\csname claimCnasa_unweighted_overallF3estimate\endcsname{7.049}
\expandafter\def\csname claimCnasa_unweighted_overallF3conf_low\endcsname{5.950}
\expandafter\def\csname claimCnasa_unweighted_overallF3conf_high\endcsname{8.148}
\expandafter\def\csname claimCnasa_unweighted_overallF6estimate\endcsname{7.500}
\expandafter\def\csname claimCnasa_unweighted_overallF6conf_low\endcsname{6.370}
\expandafter\def\csname claimCnasa_unweighted_overallF6conf_high\endcsname{8.630}
\expandafter\def\csname claimCnasa_unweighted_overallF9estimate\endcsname{8.222}
\expandafter\def\csname claimCnasa_unweighted_overallF9conf_low\endcsname{7.031}
\expandafter\def\csname claimCnasa_unweighted_overallF9conf_high\endcsname{9.413}
\expandafter\def\csname claimCoperator_utilizationF1estimate\endcsname{0.512}
\expandafter\def\csname claimCoperator_utilizationF1conf_low\endcsname{0.469}
\expandafter\def\csname claimCoperator_utilizationF1conf_high\endcsname{0.555}
\expandafter\def\csname claimCoperator_utilizationF3estimate\endcsname{0.635}
\expandafter\def\csname claimCoperator_utilizationF3conf_low\endcsname{0.596}
\expandafter\def\csname claimCoperator_utilizationF3conf_high\endcsname{0.671}
\expandafter\def\csname claimCoperator_utilizationF6estimate\endcsname{0.646}
\expandafter\def\csname claimCoperator_utilizationF6conf_low\endcsname{0.610}
\expandafter\def\csname claimCoperator_utilizationF6conf_high\endcsname{0.680}
\expandafter\def\csname claimCoperator_utilizationF9estimate\endcsname{0.646}
\expandafter\def\csname claimCoperator_utilizationF9conf_low\endcsname{0.611}
\expandafter\def\csname claimCoperator_utilizationF9conf_high\endcsname{0.680}
\expandafter\def\csname claimCpost_release_recoveryF1estimate\endcsname{0.938}
\expandafter\def\csname claimCpost_release_recoveryF1conf_low\endcsname{0.879}
\expandafter\def\csname claimCpost_release_recoveryF1conf_high\endcsname{0.970}
\expandafter\def\csname claimCpost_release_recoveryF3estimate\endcsname{0.944}
\expandafter\def\csname claimCpost_release_recoveryF3conf_low\endcsname{0.893}
\expandafter\def\csname claimCpost_release_recoveryF3conf_high\endcsname{0.971}
\expandafter\def\csname claimCpost_release_recoveryF6estimate\endcsname{0.966}
\expandafter\def\csname claimCpost_release_recoveryF6conf_low\endcsname{0.926}
\expandafter\def\csname claimCpost_release_recoveryF6conf_high\endcsname{0.985}
\expandafter\def\csname claimCpost_release_recoveryF9estimate\endcsname{0.977}
\expandafter\def\csname claimCpost_release_recoveryF9conf_low\endcsname{0.945}
\expandafter\def\csname claimCpost_release_recoveryF9conf_high\endcsname{0.991}
\expandafter\def\csname claimCuseful_throughputF1estimate\endcsname{0.798}
\expandafter\def\csname claimCuseful_throughputF1conf_low\endcsname{0.667}
\expandafter\def\csname claimCuseful_throughputF1conf_high\endcsname{0.955}
\expandafter\def\csname claimCuseful_throughputF3estimate\endcsname{0.946}
\expandafter\def\csname claimCuseful_throughputF3conf_low\endcsname{0.804}
\expandafter\def\csname claimCuseful_throughputF3conf_high\endcsname{1.113}
\expandafter\def\csname claimCuseful_throughputF6estimate\endcsname{1.026}
\expandafter\def\csname claimCuseful_throughputF6conf_low\endcsname{0.876}
\expandafter\def\csname claimCuseful_throughputF6conf_high\endcsname{1.201}
\expandafter\def\csname claimCuseful_throughputF9estimate\endcsname{1.051}
\expandafter\def\csname claimCuseful_throughputF9conf_low\endcsname{0.899}
\expandafter\def\csname claimCuseful_throughputF9conf_high\endcsname{1.228}
\expandafter\def\csname claimAN\endcsname{24}
\expandafter\def\csname claimABlocks\endcsname{144}
\expandafter\def\csname claimARequests\endcsname{740}
\expandafter\def\csname claimAShort\endcsname{25}
\expandafter\def\csname claimARetained\endcsname{708}
\expandafter\def\csname claimAKnown\endcsname{708}
\expandafter\def\csname claimASuccess\endcsname{407}
\expandafter\def\csname claimAIncomplete\endcsname{7}
\expandafter\def\csname claimACensored\endcsname{0}
\expandafter\def\csname claimADesktopRGBsuccessful_recoveries\endcsname{109}
\expandafter\def\csname claimADesktopRGBrecovery_known_n\endcsname{210}
\expandafter\def\csname claimADesktopRGBretained_attempts\endcsname{210}
\expandafter\def\csname claimAVRRGBsuccessful_recoveries\endcsname{75}
\expandafter\def\csname claimAVRRGBrecovery_known_n\endcsname{189}
\expandafter\def\csname claimAVRRGBretained_attempts\endcsname{189}
\expandafter\def\csname claimAVRPointCloudsuccessful_recoveries\endcsname{223}
\expandafter\def\csname claimAVRPointCloudrecovery_known_n\endcsname{309}
\expandafter\def\csname claimAVRPointCloudretained_attempts\endcsname{309}
\expandafter\def\csname claimAEpisodes\endcsname{6771}
\expandafter\def\csname claimACompletedEpisodes\endcsname{5481}
\expandafter\def\csname claimACensoredEpisodes\endcsname{1290}
\expandafter\def\csname claimBN\endcsname{24}
\expandafter\def\csname claimBBlocks\endcsname{143}
\expandafter\def\csname claimBRequests\endcsname{972}
\expandafter\def\csname claimBShort\endcsname{36}
\expandafter\def\csname claimBRetained\endcsname{910}
\expandafter\def\csname claimBKnown\endcsname{857}
\expandafter\def\csname claimBSuccess\endcsname{687}
\expandafter\def\csname claimBIncomplete\endcsname{26}
\expandafter\def\csname claimBCensored\endcsname{53}
\expandafter\def\csname claimBKTsuccessful_recoveries\endcsname{253}
\expandafter\def\csname claimBKTrecovery_known_n\endcsname{299}
\expandafter\def\csname claimBKTretained_attempts\endcsname{309}
\expandafter\def\csname claimBMCsuccessful_recoveries\endcsname{245}
\expandafter\def\csname claimBMCrecovery_known_n\endcsname{324}
\expandafter\def\csname claimBMCretained_attempts\endcsname{347}
\expandafter\def\csname claimBFACTRsuccessful_recoveries\endcsname{189}
\expandafter\def\csname claimBFACTRrecovery_known_n\endcsname{234}
\expandafter\def\csname claimBFACTRretained_attempts\endcsname{254}
\expandafter\def\csname claimBEpisodes\endcsname{6921}
\expandafter\def\csname claimBCompletedEpisodes\endcsname{5635}
\expandafter\def\csname claimBCensoredEpisodes\endcsname{1286}
\expandafter\def\csname claimBImmediate\endcsname{652}
\expandafter\def\csname claimBContinuation\endcsname{35}
\expandafter\def\csname claimCN\endcsname{24}
\expandafter\def\csname claimCBlocks\endcsname{95}
\expandafter\def\csname claimCNeeds\endcsname{2663}
\expandafter\def\csname claimCResponded\endcsname{756}
\expandafter\def\csname claimCMissed\endcsname{1590}
\expandafter\def\csname claimCUnresolved\endcsname{235}
\expandafter\def\csname claimCRetained\endcsname{772}
\expandafter\def\csname claimCKnown\endcsname{737}
\expandafter\def\csname claimCSuccess\endcsname{694}
\expandafter\def\csname claimCRequests\endcsname{892}
\expandafter\def\csname claimCShort\endcsname{48}
\expandafter\def\csname claimCScheduled\endcsname{1395}
\expandafter\def\csname claimCActivated\endcsname{1392}
\expandafter\def\csname claimCUnactivated\endcsname{3}
\expandafter\def\csname claimCActivationDelay\endcsname{32.06}
\expandafter\def\csname claimThreeStudies\endcsname{3}
\expandafter\def\csname claimTwoTasks\endcsname{2}
\expandafter\def\csname claimABConditions\endcsname{3}
\expandafter\def\csname claimNineCells\endcsname{9}
\expandafter\def\csname claimViews\endcsname{4}
\expandafter\def\csname claimFleetDuration\endcsname{450}
\expandafter\def\csname claimFleetRate\endcsname{0.4}
\expandafter\def\csname claimCutoff\endcsname{1.5}
\expandafter\def\csname claimLikertMax\endcsname{7}
\expandafter\def\csname claimTLXMax\endcsname{20}
\expandafter\def\csname claimTLXMin\endcsname{0}
\expandafter\def\csname claimTLXDims\endcsname{6}
\expandafter\def\csname claimFleetOrders\endcsname{24}
\expandafter\def\csname claimShortBlock\endcsname{442.96}
\expandafter\def\csname claimConfidence\endcsname{95}
\expandafter\def\csname claimARdvrE\endcsname{1.759}
\expandafter\def\csname claimARdvrL\endcsname{1.123}
\expandafter\def\csname claimARdvrU\endcsname{2.755}
\expandafter\def\csname claimARdvrP\endcsname{= .014}
\expandafter\def\csname claimARdpcE\endcsname{0.362}
\expandafter\def\csname claimARdpcL\endcsname{0.241}
\expandafter\def\csname claimARdpcU\endcsname{0.543}
\expandafter\def\csname claimARdpcP\endcsname{< .001}
\expandafter\def\csname claimARvrpcE\endcsname{0.206}
\expandafter\def\csname claimARvrpcL\endcsname{0.132}
\expandafter\def\csname claimARvrpcU\endcsname{0.320}
\expandafter\def\csname claimARvrpcP\endcsname{< .001}
\expandafter\def\csname claimATdvrE\endcsname{0.933}
\expandafter\def\csname claimATdvrL\endcsname{0.814}
\expandafter\def\csname claimATdvrU\endcsname{1.069}
\expandafter\def\csname claimATdvrP\endcsname{= .316}
\expandafter\def\csname claimATdpcE\endcsname{1.497}
\expandafter\def\csname claimATdpcL\endcsname{1.322}
\expandafter\def\csname claimATdpcU\endcsname{1.695}
\expandafter\def\csname claimATdpcP\endcsname{< .001}
\expandafter\def\csname claimATvrpcE\endcsname{1.604}
\expandafter\def\csname claimATvrpcL\endcsname{1.412}
\expandafter\def\csname claimATvrpcU\endcsname{1.824}
\expandafter\def\csname claimATvrpcP\endcsname{< .001}
\expandafter\def\csname claimAMdpcE\endcsname{6.333}
\expandafter\def\csname claimAMdpcL\endcsname{4.710}
\expandafter\def\csname claimAMdpcU\endcsname{7.957}
\expandafter\def\csname claimAMdpcP\endcsname{< .001}
\expandafter\def\csname claimAMvrpcE\endcsname{7.375}
\expandafter\def\csname claimAMvrpcL\endcsname{5.752}
\expandafter\def\csname claimAMvrpcU\endcsname{8.998}
\expandafter\def\csname claimAMvrpcP\endcsname{< .001}
\expandafter\def\csname claimBRktmcE\endcsname{2.212}
\expandafter\def\csname claimBRktmcL\endcsname{1.393}
\expandafter\def\csname claimBRktmcU\endcsname{3.511}
\expandafter\def\csname claimBRktmcP\endcsname{= .002}
\expandafter\def\csname claimBRktfE\endcsname{1.442}
\expandafter\def\csname claimBRktfL\endcsname{0.870}
\expandafter\def\csname claimBRktfU\endcsname{2.389}
\expandafter\def\csname claimBRktfP\endcsname{= .156}
\expandafter\def\csname claimBRmcfE\endcsname{0.652}
\expandafter\def\csname claimBRmcfL\endcsname{0.415}
\expandafter\def\csname claimBRmcfU\endcsname{1.024}
\expandafter\def\csname claimBRmcfP\endcsname{= .127}
\expandafter\def\csname claimBTktmcE\endcsname{0.991}
\expandafter\def\csname claimBTktmcL\endcsname{0.902}
\expandafter\def\csname claimBTktmcU\endcsname{1.089}
\expandafter\def\csname claimBTktmcP\endcsname{= .850}
\expandafter\def\csname claimBTktfE\endcsname{0.831}
\expandafter\def\csname claimBTktfL\endcsname{0.752}
\expandafter\def\csname claimBTktfU\endcsname{0.918}
\expandafter\def\csname claimBTktfP\endcsname{< .001}
\expandafter\def\csname claimBTmcfE\endcsname{0.838}
\expandafter\def\csname claimBTmcfL\endcsname{0.760}
\expandafter\def\csname claimBTmcfU\endcsname{0.925}
\expandafter\def\csname claimBTmcfP\endcsname{< .001}
\expandafter\def\csname claimBPktfE\endcsname{0.797}
\expandafter\def\csname claimBPktfL\endcsname{0.736}
\expandafter\def\csname claimBPktfU\endcsname{0.863}
\expandafter\def\csname claimBPktfP\endcsname{< .001}
\expandafter\def\csname claimBTotalE\endcsname{1.109}
\expandafter\def\csname claimBTotalL\endcsname{1.019}
\expandafter\def\csname claimBTotalU\endcsname{1.208}
\expandafter\def\csname claimBTotalP\endcsname{= .017}
\expandafter\def\csname claimBMktmcE\endcsname{-3.292}
\expandafter\def\csname claimBMktmcL\endcsname{-4.918}
\expandafter\def\csname claimBMktmcU\endcsname{-1.665}
\expandafter\def\csname claimBMktmcP\endcsname{= .003}
\expandafter\def\csname claimBMktfE\endcsname{-3.042}
\expandafter\def\csname claimBMktfL\endcsname{-4.668}
\expandafter\def\csname claimBMktfU\endcsname{-1.415}
\expandafter\def\csname claimBMktfP\endcsname{= .008}
\expandafter\def\csname claimBPerfE\endcsname{2.667}
\expandafter\def\csname claimBPerfL\endcsname{0.647}
\expandafter\def\csname claimBPerfU\endcsname{4.687}
\expandafter\def\csname claimBPerfP\endcsname{= .152}
\expandafter\def\csname claimBFrustE\endcsname{-3.625}
\expandafter\def\csname claimBFrustL\endcsname{-5.757}
\expandafter\def\csname claimBFrustU\endcsname{-1.493}
\expandafter\def\csname claimBFrustP\endcsname{= .021}
\expandafter\def\csname claimCThroughE\endcsname{1.316}
\expandafter\def\csname claimCThroughL\endcsname{1.059}
\expandafter\def\csname claimCThroughU\endcsname{1.636}
\expandafter\def\csname claimCThroughP\endcsname{= .080}
\expandafter\def\csname claimCCov31E\endcsname{0.051}
\expandafter\def\csname claimCCov31L\endcsname{0.023}
\expandafter\def\csname claimCCov31U\endcsname{0.111}
\expandafter\def\csname claimCCov31P\endcsname{< .001}
\expandafter\def\csname claimCCov96E\endcsname{0.605}
\expandafter\def\csname claimCCov96L\endcsname{0.486}
\expandafter\def\csname claimCCov96U\endcsname{0.753}
\expandafter\def\csname claimCCov96P\endcsname{< .001}
\expandafter\def\csname claimCDelay31E\endcsname{2.678}
\expandafter\def\csname claimCDelay31L\endcsname{2.218}
\expandafter\def\csname claimCDelay31U\endcsname{3.235}
\expandafter\def\csname claimCDelay31P\endcsname{< .001}
\expandafter\def\csname claimCDelay61E\endcsname{3.331}
\expandafter\def\csname claimCDelay61L\endcsname{2.727}
\expandafter\def\csname claimCDelay61U\endcsname{4.069}
\expandafter\def\csname claimCDelay61P\endcsname{< .001}
\expandafter\def\csname claimCDelay91E\endcsname{3.202}
\expandafter\def\csname claimCDelay91L\endcsname{2.566}
\expandafter\def\csname claimCDelay91U\endcsname{3.996}
\expandafter\def\csname claimCDelay91P\endcsname{< .001}
\expandafter\def\csname claimCOThroughX\endcsname{7.22}
\expandafter\def\csname claimCOThroughP\endcsname{= .065}
\expandafter\def\csname claimCOCoverageX\endcsname{309.16}
\expandafter\def\csname claimCOCoverageP\endcsname{< .001}
\expandafter\def\csname claimCOActiveX\endcsname{5.02}
\expandafter\def\csname claimCOActiveP\endcsname{= .171}
\expandafter\def\csname claimCORecoveryX\endcsname{5.26}
\expandafter\def\csname claimCORecoveryP\endcsname{= .154}
\expandafter\def\csname claimCOTimeX\endcsname{1054.75}
\expandafter\def\csname claimCOTimeP\endcsname{< .001}
\expandafter\def\csname claimASpatialX\endcsname{19.75}
\expandafter\def\csname claimASpatialW\endcsname{0.411}
\expandafter\def\csname claimASpatialP\endcsname{< .001}
\expandafter\def\csname claimAPoseX\endcsname{34.80}
\expandafter\def\csname claimAPoseW\endcsname{0.725}
\expandafter\def\csname claimAPoseP\endcsname{< .001}
\expandafter\def\csname claimBMappingX\endcsname{10.53}
\expandafter\def\csname claimBMappingW\endcsname{0.219}
\expandafter\def\csname claimBMappingP\endcsname{= .031}
\expandafter\def\csname claimBPrecisionX\endcsname{13.58}
\expandafter\def\csname claimBPrecisionW\endcsname{0.283}
\expandafter\def\csname claimBPrecisionP\endcsname{= .008}
\expandafter\def\csname claimBControlX\endcsname{7.75}
\expandafter\def\csname claimBControlW\endcsname{0.162}
\expandafter\def\csname claimBControlP\endcsname{= .104}
\expandafter\def\csname claimBSensTimeX\endcsname{11.58}
\expandafter\def\csname claimBSensTimeW\endcsname{0.241}
\expandafter\def\csname claimBSensTimeP\endcsname{= .012}
\expandafter\def\csname claimBSensRecoveryX\endcsname{3.85}
\expandafter\def\csname claimBSensRecoveryW\endcsname{0.080}
\expandafter\def\csname claimBSensRecoveryP\endcsname{= .292}
\expandafter\def\csname claimAPrefoverallDesktopRGB\endcsname{1}
\expandafter\def\csname claimAPrefoverallVRRGB\endcsname{0}
\expandafter\def\csname claimAPrefoverallVRPointCloud\endcsname{23}
\expandafter\def\csname claimAPrefq2DesktopRGB\endcsname{1}
\expandafter\def\csname claimAPrefq2VRRGB\endcsname{0}
\expandafter\def\csname claimAPrefq2VRPointCloud\endcsname{23}
\expandafter\def\csname claimAPrefq3DesktopRGB\endcsname{6}
\expandafter\def\csname claimAPrefq3VRRGB\endcsname{3}
\expandafter\def\csname claimAPrefq3VRPointCloud\endcsname{15}
\expandafter\def\csname claimAPrefq4DesktopRGB\endcsname{10}
\expandafter\def\csname claimAPrefq4VRRGB\endcsname{0}
\expandafter\def\csname claimAPrefq4VRPointCloud\endcsname{14}
\expandafter\def\csname claimAPrefq5DesktopRGB\endcsname{8}
\expandafter\def\csname claimAPrefq5VRRGB\endcsname{0}
\expandafter\def\csname claimAPrefq5VRPointCloud\endcsname{16}
\expandafter\def\csname claimBPrefoverallKT\endcsname{10}
\expandafter\def\csname claimBPrefoverallMC\endcsname{13}
\expandafter\def\csname claimBPrefoverallFACTR\endcsname{1}
\expandafter\def\csname claimBPrefq2KT\endcsname{18}
\expandafter\def\csname claimBPrefq2MC\endcsname{6}
\expandafter\def\csname claimBPrefq2FACTR\endcsname{0}
\expandafter\def\csname claimBPrefq3KT\endcsname{14}
\expandafter\def\csname claimBPrefq3MC\endcsname{7}
\expandafter\def\csname claimBPrefq3FACTR\endcsname{3}
\expandafter\def\csname claimBPrefq4KT\endcsname{15}
\expandafter\def\csname claimBPrefq4MC\endcsname{4}
\expandafter\def\csname claimBPrefq4FACTR\endcsname{5}
\expandafter\def\csname claimBPrefq5KT\endcsname{15}
\expandafter\def\csname claimBPrefq5MC\endcsname{6}
\expandafter\def\csname claimBPrefq5FACTR\endcsname{3}
\expandafter\def\csname claimAFullPair0effect\endcsname{1.759}
\expandafter\def\csname claimAFullPair0lower\endcsname{1.123}
\expandafter\def\csname claimAFullPair0upper\endcsname{2.755}
\expandafter\def\csname claimAFullPair0p_holm\endcsname{= .014}
\expandafter\def\csname claimAFullPair1effect\endcsname{0.362}
\expandafter\def\csname claimAFullPair1lower\endcsname{0.241}
\expandafter\def\csname claimAFullPair1upper\endcsname{0.543}
\expandafter\def\csname claimAFullPair1p_holm\endcsname{< .001}
\expandafter\def\csname claimAFullPair2effect\endcsname{0.206}
\expandafter\def\csname claimAFullPair2lower\endcsname{0.132}
\expandafter\def\csname claimAFullPair2upper\endcsname{0.320}
\expandafter\def\csname claimAFullPair2p_holm\endcsname{< .001}
\expandafter\def\csname claimAFullPair3effect\endcsname{0.008}
\expandafter\def\csname claimAFullPair3lower\endcsname{-0.023}
\expandafter\def\csname claimAFullPair3upper\endcsname{0.040}
\expandafter\def\csname claimAFullPair3p_holm\endcsname{= .725}
\expandafter\def\csname claimAFullPair4effect\endcsname{0.022}
\expandafter\def\csname claimAFullPair4lower\endcsname{-0.006}
\expandafter\def\csname claimAFullPair4upper\endcsname{0.049}
\expandafter\def\csname claimAFullPair4p_holm\endcsname{= .360}
\expandafter\def\csname claimAFullPair5effect\endcsname{0.013}
\expandafter\def\csname claimAFullPair5lower\endcsname{-0.016}
\expandafter\def\csname claimAFullPair5upper\endcsname{0.042}
\expandafter\def\csname claimAFullPair5p_holm\endcsname{= .725}
\expandafter\def\csname claimAFullPair6effect\endcsname{0.008}
\expandafter\def\csname claimAFullPair6lower\endcsname{-0.019}
\expandafter\def\csname claimAFullPair6upper\endcsname{0.035}
\expandafter\def\csname claimAFullPair6p_holm\endcsname{= .593}
\expandafter\def\csname claimAFullPair7effect\endcsname{0.021}
\expandafter\def\csname claimAFullPair7lower\endcsname{-0.003}
\expandafter\def\csname claimAFullPair7upper\endcsname{0.045}
\expandafter\def\csname claimAFullPair7p_holm\endcsname{= .249}
\expandafter\def\csname claimAFullPair8effect\endcsname{0.014}
\expandafter\def\csname claimAFullPair8lower\endcsname{-0.012}
\expandafter\def\csname claimAFullPair8upper\endcsname{0.039}
\expandafter\def\csname claimAFullPair8p_holm\endcsname{= .593}
\expandafter\def\csname claimAFullPair9effect\endcsname{0.933}
\expandafter\def\csname claimAFullPair9lower\endcsname{0.814}
\expandafter\def\csname claimAFullPair9upper\endcsname{1.069}
\expandafter\def\csname claimAFullPair9p_holm\endcsname{= .316}
\expandafter\def\csname claimAFullPair10effect\endcsname{1.497}
\expandafter\def\csname claimAFullPair10lower\endcsname{1.322}
\expandafter\def\csname claimAFullPair10upper\endcsname{1.695}
\expandafter\def\csname claimAFullPair10p_holm\endcsname{< .001}
\expandafter\def\csname claimAFullPair11effect\endcsname{1.604}
\expandafter\def\csname claimAFullPair11lower\endcsname{1.412}
\expandafter\def\csname claimAFullPair11upper\endcsname{1.824}
\expandafter\def\csname claimAFullPair11p_holm\endcsname{< .001}
\expandafter\def\csname claimAFullPair12effect\endcsname{0.877}
\expandafter\def\csname claimAFullPair12lower\endcsname{0.792}
\expandafter\def\csname claimAFullPair12upper\endcsname{0.971}
\expandafter\def\csname claimAFullPair12p_holm\endcsname{= .024}
\expandafter\def\csname claimAFullPair13effect\endcsname{1.072}
\expandafter\def\csname claimAFullPair13lower\endcsname{0.977}
\expandafter\def\csname claimAFullPair13upper\endcsname{1.176}
\expandafter\def\csname claimAFullPair13p_holm\endcsname{= .143}
\expandafter\def\csname claimAFullPair14effect\endcsname{1.222}
\expandafter\def\csname claimAFullPair14lower\endcsname{1.110}
\expandafter\def\csname claimAFullPair14upper\endcsname{1.345}
\expandafter\def\csname claimAFullPair14p_holm\endcsname{< .001}
\expandafter\def\csname claimAFullPair15effect\endcsname{1.147}
\expandafter\def\csname claimAFullPair15lower\endcsname{0.942}
\expandafter\def\csname claimAFullPair15upper\endcsname{1.397}
\expandafter\def\csname claimAFullPair15p_holm\endcsname{= .172}
\expandafter\def\csname claimAFullPair16effect\endcsname{0.733}
\expandafter\def\csname claimAFullPair16lower\endcsname{0.615}
\expandafter\def\csname claimAFullPair16upper\endcsname{0.874}
\expandafter\def\csname claimAFullPair16p_holm\endcsname{= .001}
\expandafter\def\csname claimAFullPair17effect\endcsname{0.639}
\expandafter\def\csname claimAFullPair17lower\endcsname{0.533}
\expandafter\def\csname claimAFullPair17upper\endcsname{0.766}
\expandafter\def\csname claimAFullPair17p_holm\endcsname{< .001}
\expandafter\def\csname claimAFullPair18effect\endcsname{0.430}
\expandafter\def\csname claimAFullPair18lower\endcsname{0.152}
\expandafter\def\csname claimAFullPair18upper\endcsname{1.215}
\expandafter\def\csname claimAFullPair18p_holm\endcsname{= .239}
\expandafter\def\csname claimAFullPair19effect\endcsname{0.942}
\expandafter\def\csname claimAFullPair19lower\endcsname{0.334}
\expandafter\def\csname claimAFullPair19upper\endcsname{2.653}
\expandafter\def\csname claimAFullPair19p_holm\endcsname{= .910}
\expandafter\def\csname claimAFullPair20effect\endcsname{2.193}
\expandafter\def\csname claimAFullPair20lower\endcsname{0.912}
\expandafter\def\csname claimAFullPair20upper\endcsname{5.275}
\expandafter\def\csname claimAFullPair20p_holm\endcsname{= .239}
\expandafter\def\csname claimAFullPair21effect\endcsname{-0.750}
\expandafter\def\csname claimAFullPair21lower\endcsname{-2.380}
\expandafter\def\csname claimAFullPair21upper\endcsname{0.880}
\expandafter\def\csname claimAFullPair21p_holm\endcsname{= 1.000}
\expandafter\def\csname claimAFullPair22effect\endcsname{5.125}
\expandafter\def\csname claimAFullPair22lower\endcsname{3.495}
\expandafter\def\csname claimAFullPair22upper\endcsname{6.755}
\expandafter\def\csname claimAFullPair22p_holm\endcsname{< .001}
\expandafter\def\csname claimAFullPair23effect\endcsname{5.875}
\expandafter\def\csname claimAFullPair23lower\endcsname{4.245}
\expandafter\def\csname claimAFullPair23upper\endcsname{7.505}
\expandafter\def\csname claimAFullPair23p_holm\endcsname{< .001}
\expandafter\def\csname claimAFullPair24effect\endcsname{-2.042}
\expandafter\def\csname claimAFullPair24lower\endcsname{-3.978}
\expandafter\def\csname claimAFullPair24upper\endcsname{-0.105}
\expandafter\def\csname claimAFullPair24p_holm\endcsname{= .314}
\expandafter\def\csname claimAFullPair25effect\endcsname{5.542}
\expandafter\def\csname claimAFullPair25lower\endcsname{3.605}
\expandafter\def\csname claimAFullPair25upper\endcsname{7.478}
\expandafter\def\csname claimAFullPair25p_holm\endcsname{< .001}
\expandafter\def\csname claimAFullPair26effect\endcsname{7.583}
\expandafter\def\csname claimAFullPair26lower\endcsname{5.647}
\expandafter\def\csname claimAFullPair26upper\endcsname{9.520}
\expandafter\def\csname claimAFullPair26p_holm\endcsname{< .001}
\expandafter\def\csname claimAFullPair27effect\endcsname{-1.042}
\expandafter\def\csname claimAFullPair27lower\endcsname{-2.665}
\expandafter\def\csname claimAFullPair27upper\endcsname{0.582}
\expandafter\def\csname claimAFullPair27p_holm\endcsname{= 1.000}
\expandafter\def\csname claimAFullPair28effect\endcsname{6.333}
\expandafter\def\csname claimAFullPair28lower\endcsname{4.710}
\expandafter\def\csname claimAFullPair28upper\endcsname{7.957}
\expandafter\def\csname claimAFullPair28p_holm\endcsname{< .001}
\expandafter\def\csname claimAFullPair29effect\endcsname{7.375}
\expandafter\def\csname claimAFullPair29lower\endcsname{5.752}
\expandafter\def\csname claimAFullPair29upper\endcsname{8.998}
\expandafter\def\csname claimAFullPair29p_holm\endcsname{< .001}
\expandafter\def\csname claimAFullPair30effect\endcsname{-0.167}
\expandafter\def\csname claimAFullPair30lower\endcsname{-3.237}
\expandafter\def\csname claimAFullPair30upper\endcsname{2.904}
\expandafter\def\csname claimAFullPair30p_holm\endcsname{= 1.000}
\expandafter\def\csname claimAFullPair31effect\endcsname{-2.875}
\expandafter\def\csname claimAFullPair31lower\endcsname{-5.946}
\expandafter\def\csname claimAFullPair31upper\endcsname{0.196}
\expandafter\def\csname claimAFullPair31p_holm\endcsname{= .460}
\expandafter\def\csname claimAFullPair32effect\endcsname{-2.708}
\expandafter\def\csname claimAFullPair32lower\endcsname{-5.779}
\expandafter\def\csname claimAFullPair32upper\endcsname{0.362}
\expandafter\def\csname claimAFullPair32p_holm\endcsname{= .494}
\expandafter\def\csname claimAFullPair33effect\endcsname{-0.458}
\expandafter\def\csname claimAFullPair33lower\endcsname{-1.891}
\expandafter\def\csname claimAFullPair33upper\endcsname{0.975}
\expandafter\def\csname claimAFullPair33p_holm\endcsname{= 1.000}
\expandafter\def\csname claimAFullPair34effect\endcsname{2.375}
\expandafter\def\csname claimAFullPair34lower\endcsname{0.942}
\expandafter\def\csname claimAFullPair34upper\endcsname{3.808}
\expandafter\def\csname claimAFullPair34p_holm\endcsname{= .015}
\expandafter\def\csname claimAFullPair35effect\endcsname{2.833}
\expandafter\def\csname claimAFullPair35lower\endcsname{1.400}
\expandafter\def\csname claimAFullPair35upper\endcsname{4.266}
\expandafter\def\csname claimAFullPair35p_holm\endcsname{= .003}
\expandafter\def\csname claimAFullPair36effect\endcsname{-0.958}
\expandafter\def\csname claimAFullPair36lower\endcsname{-2.566}
\expandafter\def\csname claimAFullPair36upper\endcsname{0.649}
\expandafter\def\csname claimAFullPair36p_holm\endcsname{= 1.000}
\expandafter\def\csname claimAFullPair37effect\endcsname{3.542}
\expandafter\def\csname claimAFullPair37lower\endcsname{1.934}
\expandafter\def\csname claimAFullPair37upper\endcsname{5.149}
\expandafter\def\csname claimAFullPair37p_holm\endcsname{< .001}
\expandafter\def\csname claimAFullPair38effect\endcsname{4.500}
\expandafter\def\csname claimAFullPair38lower\endcsname{2.893}
\expandafter\def\csname claimAFullPair38upper\endcsname{6.107}
\expandafter\def\csname claimAFullPair38p_holm\endcsname{< .001}
\expandafter\def\csname claimAFullPair39effect\endcsname{0.152}
\expandafter\def\csname claimAFullPair39p_holm\endcsname{= 1.000}
\expandafter\def\csname claimAFullPair40effect\endcsname{-1.000}
\expandafter\def\csname claimAFullPair40p_holm\endcsname{= .026}
\expandafter\def\csname claimAFullPair41effect\endcsname{-1.000}
\expandafter\def\csname claimAFullPair41p_holm\endcsname{= .026}
\expandafter\def\csname claimAFullPair42effect\endcsname{0.431}
\expandafter\def\csname claimAFullPair42p_holm\endcsname{= 1.000}
\expandafter\def\csname claimAFullPair43effect\endcsname{-0.926}
\expandafter\def\csname claimAFullPair43p_holm\endcsname{= .020}
\expandafter\def\csname claimAFullPair44effect\endcsname{-0.953}
\expandafter\def\csname claimAFullPair44p_holm\endcsname{= .008}
\expandafter\def\csname claimAFullPair45effect\endcsname{0.601}
\expandafter\def\csname claimAFullPair45p_holm\endcsname{= .414}
\expandafter\def\csname claimAFullPair46effect\endcsname{-1.000}
\expandafter\def\csname claimAFullPair46p_holm\endcsname{= .002}
\expandafter\def\csname claimAFullPair47effect\endcsname{-1.000}
\expandafter\def\csname claimAFullPair47p_holm\endcsname{< .001}
\expandafter\def\csname claimAFullPair48effect\endcsname{-0.132}
\expandafter\def\csname claimAFullPair48p_holm\endcsname{= 1.000}
\expandafter\def\csname claimAFullPair49effect\endcsname{-0.359}
\expandafter\def\csname claimAFullPair49p_holm\endcsname{= 1.000}
\expandafter\def\csname claimAFullPair50effect\endcsname{-0.258}
\expandafter\def\csname claimAFullPair50p_holm\endcsname{= 1.000}
\expandafter\def\csname claimAFullPair51effect\endcsname{-0.073}
\expandafter\def\csname claimAFullPair51p_holm\endcsname{= 1.000}
\expandafter\def\csname claimAFullPair52effect\endcsname{-0.444}
\expandafter\def\csname claimAFullPair52p_holm\endcsname{= 1.000}
\expandafter\def\csname claimAFullPair53effect\endcsname{-0.136}
\expandafter\def\csname claimAFullPair53p_holm\endcsname{= 1.000}
\expandafter\def\csname claimAFullPair54effect\endcsname{-0.187}
\expandafter\def\csname claimAFullPair54p_holm\endcsname{= 1.000}
\expandafter\def\csname claimAFullPair55effect\endcsname{0.019}
\expandafter\def\csname claimAFullPair55p_holm\endcsname{= 1.000}
\expandafter\def\csname claimAFullPair56effect\endcsname{0.203}
\expandafter\def\csname claimAFullPair56p_holm\endcsname{= 1.000}
\expandafter\def\csname claimAFullPair57effect\endcsname{0.103}
\expandafter\def\csname claimAFullPair57p_holm\endcsname{= 1.000}
\expandafter\def\csname claimAFullPair58effect\endcsname{-0.846}
\expandafter\def\csname claimAFullPair58p_holm\endcsname{= .114}
\expandafter\def\csname claimAFullPair59effect\endcsname{-0.824}
\expandafter\def\csname claimAFullPair59p_holm\endcsname{= .048}
\expandafter\def\csname claimAFullPair60effect\endcsname{0.275}
\expandafter\def\csname claimAFullPair60p_holm\endcsname{= 1.000}
\expandafter\def\csname claimAFullPair61effect\endcsname{-0.717}
\expandafter\def\csname claimAFullPair61p_holm\endcsname{= .217}
\expandafter\def\csname claimAFullPair62effect\endcsname{-0.869}
\expandafter\def\csname claimAFullPair62p_holm\endcsname{= .028}
\expandafter\def\csname claimAFullPair63effect\endcsname{-0.440}
\expandafter\def\csname claimAFullPair63p_holm\endcsname{= .172}
\expandafter\def\csname claimAFullPair64effect\endcsname{0.940}
\expandafter\def\csname claimAFullPair64p_holm\endcsname{< .001}
\expandafter\def\csname claimAFullPair65effect\endcsname{1.000}
\expandafter\def\csname claimAFullPair65p_holm\endcsname{< .001}
\expandafter\def\csname claimAFullPair66effect\endcsname{-0.440}
\expandafter\def\csname claimAFullPair66p_holm\endcsname{= .172}
\expandafter\def\csname claimAFullPair67effect\endcsname{0.940}
\expandafter\def\csname claimAFullPair67p_holm\endcsname{< .001}
\expandafter\def\csname claimAFullPair68effect\endcsname{1.000}
\expandafter\def\csname claimAFullPair68p_holm\endcsname{< .001}
\expandafter\def\csname claimAFullPair69effect\endcsname{-0.240}
\expandafter\def\csname claimAFullPair69p_holm\endcsname{= .508}
\expandafter\def\csname claimAFullPair70effect\endcsname{0.523}
\expandafter\def\csname claimAFullPair70p_holm\endcsname{= .122}
\expandafter\def\csname claimAFullPair71effect\endcsname{0.707}
\expandafter\def\csname claimAFullPair71p_holm\endcsname{= .012}
\expandafter\def\csname claimAFullPair72effect\endcsname{-0.787}
\expandafter\def\csname claimAFullPair72p_holm\endcsname{= .005}
\expandafter\def\csname claimAFullPair73effect\endcsname{0.253}
\expandafter\def\csname claimAFullPair73p_holm\endcsname{= .508}
\expandafter\def\csname claimAFullPair74effect\endcsname{0.950}
\expandafter\def\csname claimAFullPair74p_holm\endcsname{< .001}
\expandafter\def\csname claimAFullPair75effect\endcsname{-0.717}
\expandafter\def\csname claimAFullPair75p_holm\endcsname{= .012}
\expandafter\def\csname claimAFullPair76effect\endcsname{0.467}
\expandafter\def\csname claimAFullPair76p_holm\endcsname{= .172}
\expandafter\def\csname claimAFullPair77effect\endcsname{1.000}
\expandafter\def\csname claimAFullPair77p_holm\endcsname{< .001}
\expandafter\def\csname claimBFullPair0effect\endcsname{2.212}
\expandafter\def\csname claimBFullPair0lower\endcsname{1.393}
\expandafter\def\csname claimBFullPair0upper\endcsname{3.511}
\expandafter\def\csname claimBFullPair0p_holm\endcsname{= .002}
\expandafter\def\csname claimBFullPair1effect\endcsname{1.442}
\expandafter\def\csname claimBFullPair1lower\endcsname{0.870}
\expandafter\def\csname claimBFullPair1upper\endcsname{2.389}
\expandafter\def\csname claimBFullPair1p_holm\endcsname{= .156}
\expandafter\def\csname claimBFullPair2effect\endcsname{0.652}
\expandafter\def\csname claimBFullPair2lower\endcsname{0.415}
\expandafter\def\csname claimBFullPair2upper\endcsname{1.024}
\expandafter\def\csname claimBFullPair2p_holm\endcsname{= .127}
\expandafter\def\csname claimBFullPair3effect\endcsname{2.252}
\expandafter\def\csname claimBFullPair3lower\endcsname{1.507}
\expandafter\def\csname claimBFullPair3upper\endcsname{3.366}
\expandafter\def\csname claimBFullPair3p_holm\endcsname{< .001}
\expandafter\def\csname claimBFullPair4effect\endcsname{1.933}
\expandafter\def\csname claimBFullPair4lower\endcsname{1.263}
\expandafter\def\csname claimBFullPair4upper\endcsname{2.958}
\expandafter\def\csname claimBFullPair4p_holm\endcsname{= .005}
\expandafter\def\csname claimBFullPair5effect\endcsname{0.858}
\expandafter\def\csname claimBFullPair5lower\endcsname{0.586}
\expandafter\def\csname claimBFullPair5upper\endcsname{1.257}
\expandafter\def\csname claimBFullPair5p_holm\endcsname{= .432}
\expandafter\def\csname claimBFullPair6effect\endcsname{0.010}
\expandafter\def\csname claimBFullPair6lower\endcsname{-0.013}
\expandafter\def\csname claimBFullPair6upper\endcsname{0.033}
\expandafter\def\csname claimBFullPair6p_holm\endcsname{= .403}
\expandafter\def\csname claimBFullPair7effect\endcsname{-0.026}
\expandafter\def\csname claimBFullPair7lower\endcsname{-0.051}
\expandafter\def\csname claimBFullPair7upper\endcsname{-0.002}
\expandafter\def\csname claimBFullPair7p_holm\endcsname{= .074}
\expandafter\def\csname claimBFullPair8effect\endcsname{-0.036}
\expandafter\def\csname claimBFullPair8lower\endcsname{-0.061}
\expandafter\def\csname claimBFullPair8upper\endcsname{-0.012}
\expandafter\def\csname claimBFullPair8p_holm\endcsname{= .012}
\expandafter\def\csname claimBFullPair9effect\endcsname{0.009}
\expandafter\def\csname claimBFullPair9lower\endcsname{-0.016}
\expandafter\def\csname claimBFullPair9upper\endcsname{0.033}
\expandafter\def\csname claimBFullPair9p_holm\endcsname{= .500}
\expandafter\def\csname claimBFullPair10effect\endcsname{-0.028}
\expandafter\def\csname claimBFullPair10lower\endcsname{-0.054}
\expandafter\def\csname claimBFullPair10upper\endcsname{-0.001}
\expandafter\def\csname claimBFullPair10p_holm\endcsname{= .078}
\expandafter\def\csname claimBFullPair11effect\endcsname{-0.036}
\expandafter\def\csname claimBFullPair11lower\endcsname{-0.062}
\expandafter\def\csname claimBFullPair11upper\endcsname{-0.010}
\expandafter\def\csname claimBFullPair11p_holm\endcsname{= .018}
\expandafter\def\csname claimBFullPair12effect\endcsname{0.991}
\expandafter\def\csname claimBFullPair12lower\endcsname{0.902}
\expandafter\def\csname claimBFullPair12upper\endcsname{1.089}
\expandafter\def\csname claimBFullPair12p_holm\endcsname{= .850}
\expandafter\def\csname claimBFullPair13effect\endcsname{0.831}
\expandafter\def\csname claimBFullPair13lower\endcsname{0.752}
\expandafter\def\csname claimBFullPair13upper\endcsname{0.918}
\expandafter\def\csname claimBFullPair13p_holm\endcsname{< .001}
\expandafter\def\csname claimBFullPair14effect\endcsname{0.838}
\expandafter\def\csname claimBFullPair14lower\endcsname{0.760}
\expandafter\def\csname claimBFullPair14upper\endcsname{0.925}
\expandafter\def\csname claimBFullPair14p_holm\endcsname{< .001}
\expandafter\def\csname claimBFullPair15effect\endcsname{1.109}
\expandafter\def\csname claimBFullPair15lower\endcsname{1.019}
\expandafter\def\csname claimBFullPair15upper\endcsname{1.208}
\expandafter\def\csname claimBFullPair15p_holm\endcsname{= .017}
\expandafter\def\csname claimBFullPair16effect\endcsname{0.799}
\expandafter\def\csname claimBFullPair16lower\endcsname{0.730}
\expandafter\def\csname claimBFullPair16upper\endcsname{0.874}
\expandafter\def\csname claimBFullPair16p_holm\endcsname{< .001}
\expandafter\def\csname claimBFullPair17effect\endcsname{0.720}
\expandafter\def\csname claimBFullPair17lower\endcsname{0.659}
\expandafter\def\csname claimBFullPair17upper\endcsname{0.787}
\expandafter\def\csname claimBFullPair17p_holm\endcsname{< .001}
\expandafter\def\csname claimBFullPair18effect\endcsname{1553.328}
\expandafter\def\csname claimBFullPair18lower\endcsname{1440.582}
\expandafter\def\csname claimBFullPair18upper\endcsname{1674.897}
\expandafter\def\csname claimBFullPair18p_holm\endcsname{< .001}
\expandafter\def\csname claimBFullPair19effect\endcsname{0.797}
\expandafter\def\csname claimBFullPair19lower\endcsname{0.736}
\expandafter\def\csname claimBFullPair19upper\endcsname{0.863}
\expandafter\def\csname claimBFullPair19p_holm\endcsname{< .001}
\expandafter\def\csname claimBFullPair20effect\endcsname{0.001}
\expandafter\def\csname claimBFullPair20lower\endcsname{0.000474}
\expandafter\def\csname claimBFullPair20upper\endcsname{0.001}
\expandafter\def\csname claimBFullPair20p_holm\endcsname{< .001}
\expandafter\def\csname claimBFullPair21effect\endcsname{0.920}
\expandafter\def\csname claimBFullPair21lower\endcsname{0.788}
\expandafter\def\csname claimBFullPair21upper\endcsname{1.074}
\expandafter\def\csname claimBFullPair21p_holm\endcsname{= .290}
\expandafter\def\csname claimBFullPair22effect\endcsname{1.202}
\expandafter\def\csname claimBFullPair22lower\endcsname{1.017}
\expandafter\def\csname claimBFullPair22upper\endcsname{1.420}
\expandafter\def\csname claimBFullPair22p_holm\endcsname{= .061}
\expandafter\def\csname claimBFullPair23effect\endcsname{1.307}
\expandafter\def\csname claimBFullPair23lower\endcsname{1.110}
\expandafter\def\csname claimBFullPair23upper\endcsname{1.538}
\expandafter\def\csname claimBFullPair23p_holm\endcsname{= .004}
\expandafter\def\csname claimBFullPair24effect\endcsname{0.372}
\expandafter\def\csname claimBFullPair24lower\endcsname{0.155}
\expandafter\def\csname claimBFullPair24upper\endcsname{0.896}
\expandafter\def\csname claimBFullPair24p_holm\endcsname{= .074}
\expandafter\def\csname claimBFullPair25effect\endcsname{1.481}
\expandafter\def\csname claimBFullPair25lower\endcsname{0.392}
\expandafter\def\csname claimBFullPair25upper\endcsname{5.598}
\expandafter\def\csname claimBFullPair25p_holm\endcsname{= .563}
\expandafter\def\csname claimBFullPair26effect\endcsname{3.981}
\expandafter\def\csname claimBFullPair26lower\endcsname{1.191}
\expandafter\def\csname claimBFullPair26upper\endcsname{13.302}
\expandafter\def\csname claimBFullPair26p_holm\endcsname{= .074}
\expandafter\def\csname claimBFullPair27effect\endcsname{-1.708}
\expandafter\def\csname claimBFullPair27lower\endcsname{-3.597}
\expandafter\def\csname claimBFullPair27upper\endcsname{0.180}
\expandafter\def\csname claimBFullPair27p_holm\endcsname{= .953}
\expandafter\def\csname claimBFullPair28effect\endcsname{-1.125}
\expandafter\def\csname claimBFullPair28lower\endcsname{-3.014}
\expandafter\def\csname claimBFullPair28upper\endcsname{0.764}
\expandafter\def\csname claimBFullPair28p_holm\endcsname{= 1.000}
\expandafter\def\csname claimBFullPair29effect\endcsname{0.583}
\expandafter\def\csname claimBFullPair29lower\endcsname{-1.305}
\expandafter\def\csname claimBFullPair29upper\endcsname{2.472}
\expandafter\def\csname claimBFullPair29p_holm\endcsname{= 1.000}
\expandafter\def\csname claimBFullPair30effect\endcsname{-3.625}
\expandafter\def\csname claimBFullPair30lower\endcsname{-5.757}
\expandafter\def\csname claimBFullPair30upper\endcsname{-1.493}
\expandafter\def\csname claimBFullPair30p_holm\endcsname{= .021}
\expandafter\def\csname claimBFullPair31effect\endcsname{-1.708}
\expandafter\def\csname claimBFullPair31lower\endcsname{-3.840}
\expandafter\def\csname claimBFullPair31upper\endcsname{0.424}
\expandafter\def\csname claimBFullPair31p_holm\endcsname{= .953}
\expandafter\def\csname claimBFullPair32effect\endcsname{1.917}
\expandafter\def\csname claimBFullPair32lower\endcsname{-0.215}
\expandafter\def\csname claimBFullPair32upper\endcsname{4.049}
\expandafter\def\csname claimBFullPair32p_holm\endcsname{= .953}
\expandafter\def\csname claimBFullPair33effect\endcsname{-3.292}
\expandafter\def\csname claimBFullPair33lower\endcsname{-4.918}
\expandafter\def\csname claimBFullPair33upper\endcsname{-1.665}
\expandafter\def\csname claimBFullPair33p_holm\endcsname{= .003}
\expandafter\def\csname claimBFullPair34effect\endcsname{-3.042}
\expandafter\def\csname claimBFullPair34lower\endcsname{-4.668}
\expandafter\def\csname claimBFullPair34upper\endcsname{-1.415}
\expandafter\def\csname claimBFullPair34p_holm\endcsname{= .008}
\expandafter\def\csname claimBFullPair35effect\endcsname{0.250}
\expandafter\def\csname claimBFullPair35lower\endcsname{-1.377}
\expandafter\def\csname claimBFullPair35upper\endcsname{1.877}
\expandafter\def\csname claimBFullPair35p_holm\endcsname{= 1.000}
\expandafter\def\csname claimBFullPair36effect\endcsname{2.667}
\expandafter\def\csname claimBFullPair36lower\endcsname{0.647}
\expandafter\def\csname claimBFullPair36upper\endcsname{4.687}
\expandafter\def\csname claimBFullPair36p_holm\endcsname{= .152}
\expandafter\def\csname claimBFullPair37effect\endcsname{1.750}
\expandafter\def\csname claimBFullPair37lower\endcsname{-0.270}
\expandafter\def\csname claimBFullPair37upper\endcsname{3.770}
\expandafter\def\csname claimBFullPair37p_holm\endcsname{= .953}
\expandafter\def\csname claimBFullPair38effect\endcsname{-0.917}
\expandafter\def\csname claimBFullPair38lower\endcsname{-2.937}
\expandafter\def\csname claimBFullPair38upper\endcsname{1.103}
\expandafter\def\csname claimBFullPair38p_holm\endcsname{= 1.000}
\expandafter\def\csname claimBFullPair39effect\endcsname{0.917}
\expandafter\def\csname claimBFullPair39lower\endcsname{-1.020}
\expandafter\def\csname claimBFullPair39upper\endcsname{2.853}
\expandafter\def\csname claimBFullPair39p_holm\endcsname{= 1.000}
\expandafter\def\csname claimBFullPair40effect\endcsname{1.708}
\expandafter\def\csname claimBFullPair40lower\endcsname{-0.228}
\expandafter\def\csname claimBFullPair40upper\endcsname{3.645}
\expandafter\def\csname claimBFullPair40p_holm\endcsname{= .953}
\expandafter\def\csname claimBFullPair41effect\endcsname{0.792}
\expandafter\def\csname claimBFullPair41lower\endcsname{-1.145}
\expandafter\def\csname claimBFullPair41upper\endcsname{2.728}
\expandafter\def\csname claimBFullPair41p_holm\endcsname{= 1.000}
\expandafter\def\csname claimBFullPair42effect\endcsname{-2.625}
\expandafter\def\csname claimBFullPair42lower\endcsname{-4.364}
\expandafter\def\csname claimBFullPair42upper\endcsname{-0.886}
\expandafter\def\csname claimBFullPair42p_holm\endcsname{= .059}
\expandafter\def\csname claimBFullPair43effect\endcsname{-1.583}
\expandafter\def\csname claimBFullPair43lower\endcsname{-3.323}
\expandafter\def\csname claimBFullPair43upper\endcsname{0.156}
\expandafter\def\csname claimBFullPair43p_holm\endcsname{= .953}
\expandafter\def\csname claimBFullPair44effect\endcsname{1.042}
\expandafter\def\csname claimBFullPair44lower\endcsname{-0.698}
\expandafter\def\csname claimBFullPair44upper\endcsname{2.781}
\expandafter\def\csname claimBFullPair44p_holm\endcsname{= 1.000}
\expandafter\def\csname claimBFullPair45effect\endcsname{0.308}
\expandafter\def\csname claimBFullPair45p_holm\endcsname{= 1.000}
\expandafter\def\csname claimBFullPair46effect\endcsname{0.382}
\expandafter\def\csname claimBFullPair46p_holm\endcsname{= 1.000}
\expandafter\def\csname claimBFullPair47effect\endcsname{0.124}
\expandafter\def\csname claimBFullPair47p_holm\endcsname{= 1.000}
\expandafter\def\csname claimBFullPair48effect\endcsname{0.885}
\expandafter\def\csname claimBFullPair48p_holm\endcsname{= .103}
\expandafter\def\csname claimBFullPair49effect\endcsname{0.829}
\expandafter\def\csname claimBFullPair49p_holm\endcsname{= .103}
\expandafter\def\csname claimBFullPair50effect\endcsname{0.019}
\expandafter\def\csname claimBFullPair50p_holm\endcsname{= 1.000}
\expandafter\def\csname claimBFullPair51effect\endcsname{0.853}
\expandafter\def\csname claimBFullPair51p_holm\endcsname{= .047}
\expandafter\def\csname claimBFullPair52effect\endcsname{0.843}
\expandafter\def\csname claimBFullPair52p_holm\endcsname{= .037}
\expandafter\def\csname claimBFullPair53effect\endcsname{-0.076}
\expandafter\def\csname claimBFullPair53p_holm\endcsname{= 1.000}
\expandafter\def\csname claimBFullPair54effect\endcsname{0.533}
\expandafter\def\csname claimBFullPair54p_holm\endcsname{= 1.000}
\expandafter\def\csname claimBFullPair55effect\endcsname{0.449}
\expandafter\def\csname claimBFullPair55p_holm\endcsname{= 1.000}
\expandafter\def\csname claimBFullPair56effect\endcsname{-0.038}
\expandafter\def\csname claimBFullPair56p_holm\endcsname{= 1.000}
\expandafter\def\csname claimBFullPair57effect\endcsname{0.700}
\expandafter\def\csname claimBFullPair57p_holm\endcsname{= .262}
\expandafter\def\csname claimBFullPair58effect\endcsname{0.817}
\expandafter\def\csname claimBFullPair58p_holm\endcsname{= .081}
\expandafter\def\csname claimBFullPair59effect\endcsname{-0.100}
\expandafter\def\csname claimBFullPair59p_holm\endcsname{= 1.000}
\expandafter\def\csname claimBFullPair60effect\endcsname{-0.091}
\expandafter\def\csname claimBFullPair60p_holm\endcsname{= 1.000}
\expandafter\def\csname claimBFullPair61effect\endcsname{0.127}
\expandafter\def\csname claimBFullPair61p_holm\endcsname{= 1.000}
\expandafter\def\csname claimBFullPair62effect\endcsname{0.143}
\expandafter\def\csname claimBFullPair62p_holm\endcsname{= 1.000}
\expandafter\def\csname claimBFullPair63effect\endcsname{0.298}
\expandafter\def\csname claimBFullPair63p_holm\endcsname{= 1.000}
\expandafter\def\csname claimBFullPair64effect\endcsname{0.132}
\expandafter\def\csname claimBFullPair64p_holm\endcsname{= 1.000}
\expandafter\def\csname claimBFullPair65effect\endcsname{-0.359}
\expandafter\def\csname claimBFullPair65p_holm\endcsname{= 1.000}
\expandafter\def\csname claimBFullPair66effect\endcsname{-0.160}
\expandafter\def\csname claimBFullPair66p_holm\endcsname{= 1.000}
\expandafter\def\csname claimBFullPair67effect\endcsname{-0.600}
\expandafter\def\csname claimBFullPair67p_holm\endcsname{= .043}
\expandafter\def\csname claimBFullPair68effect\endcsname{-0.420}
\expandafter\def\csname claimBFullPair68p_holm\endcsname{= .390}
\expandafter\def\csname claimBFullPair69effect\endcsname{-0.540}
\expandafter\def\csname claimBFullPair69p_holm\endcsname{= .122}
\expandafter\def\csname claimBFullPair70effect\endcsname{-0.820}
\expandafter\def\csname claimBFullPair70p_holm\endcsname{= .003}
\expandafter\def\csname claimBFullPair71effect\endcsname{-0.193}
\expandafter\def\csname claimBFullPair71p_holm\endcsname{= 1.000}
\expandafter\def\csname claimBFullPair72effect\endcsname{-0.557}
\expandafter\def\csname claimBFullPair72p_holm\endcsname{= .111}
\expandafter\def\csname claimBFullPair73effect\endcsname{-0.830}
\expandafter\def\csname claimBFullPair73p_holm\endcsname{= .003}
\expandafter\def\csname claimBFullPair74effect\endcsname{-0.310}
\expandafter\def\csname claimBFullPair74p_holm\endcsname{= .872}
\expandafter\def\csname claimBFullPair75effect\endcsname{-0.700}
\expandafter\def\csname claimBFullPair75p_holm\endcsname{= .023}
\expandafter\def\csname claimBFullPair76effect\endcsname{-0.653}
\expandafter\def\csname claimBFullPair76p_holm\endcsname{= .043}
\expandafter\def\csname claimBFullPair77effect\endcsname{0.000}
\expandafter\def\csname claimBFullPair77p_holm\endcsname{= 1.000}
\expandafter\def\csname claimBFullPair78effect\endcsname{-0.560}
\expandafter\def\csname claimBFullPair78p_holm\endcsname{= .111}
\expandafter\def\csname claimBFullPair79effect\endcsname{-0.683}
\expandafter\def\csname claimBFullPair79p_holm\endcsname{= .025}
\expandafter\def\csname claimBFullPair80effect\endcsname{-0.040}
\expandafter\def\csname claimBFullPair80p_holm\endcsname{= 1.000}
\expandafter\def\csname claimCFullPair0effect\endcsname{-0.250}
\expandafter\def\csname claimCFullPair0lower\endcsname{-0.767}
\expandafter\def\csname claimCFullPair0upper\endcsname{0.267}
\expandafter\def\csname claimCFullPair0p_holm\endcsname{= .932}
\expandafter\def\csname claimCFullPair1effect\endcsname{-0.625}
\expandafter\def\csname claimCFullPair1lower\endcsname{-1.360}
\expandafter\def\csname claimCFullPair1upper\endcsname{0.110}
\expandafter\def\csname claimCFullPair1p_holm\endcsname{= .710}
\expandafter\def\csname claimCFullPair2effect\endcsname{-0.375}
\expandafter\def\csname claimCFullPair2lower\endcsname{-0.892}
\expandafter\def\csname claimCFullPair2upper\endcsname{0.142}
\expandafter\def\csname claimCFullPair2p_holm\endcsname{= .932}
\expandafter\def\csname claimCFullPair3effect\endcsname{-0.750}
\expandafter\def\csname claimCFullPair3lower\endcsname{-1.192}
\expandafter\def\csname claimCFullPair3upper\endcsname{-0.308}
\expandafter\def\csname claimCFullPair3p_holm\endcsname{= .015}
\expandafter\def\csname claimCFullPair4effect\endcsname{-1.167}
\expandafter\def\csname claimCFullPair4lower\endcsname{-1.751}
\expandafter\def\csname claimCFullPair4upper\endcsname{-0.583}
\expandafter\def\csname claimCFullPair4p_holm\endcsname{= .002}
\expandafter\def\csname claimCFullPair5effect\endcsname{-0.417}
\expandafter\def\csname claimCFullPair5lower\endcsname{-0.896}
\expandafter\def\csname claimCFullPair5upper\endcsname{0.063}
\expandafter\def\csname claimCFullPair5p_holm\endcsname{= .710}
\expandafter\def\csname claimCFullPair6effect\endcsname{-1.500}
\expandafter\def\csname claimCFullPair6lower\endcsname{-2.282}
\expandafter\def\csname claimCFullPair6upper\endcsname{-0.718}
\expandafter\def\csname claimCFullPair6p_holm\endcsname{= .003}
\expandafter\def\csname claimCFullPair7effect\endcsname{-0.750}
\expandafter\def\csname claimCFullPair7lower\endcsname{-1.396}
\expandafter\def\csname claimCFullPair7upper\endcsname{-0.104}
\expandafter\def\csname claimCFullPair7p_holm\endcsname{= .274}
\expandafter\def\csname claimCFullPair8effect\endcsname{-0.333}
\expandafter\def\csname claimCFullPair8lower\endcsname{-0.813}
\expandafter\def\csname claimCFullPair8upper\endcsname{0.146}
\expandafter\def\csname claimCFullPair8p_holm\endcsname{= .932}
\expandafter\def\csname claimCFullPair9effect\endcsname{-0.375}
\expandafter\def\csname claimCFullPair9lower\endcsname{-0.921}
\expandafter\def\csname claimCFullPair9upper\endcsname{0.171}
\expandafter\def\csname claimCFullPair9p_holm\endcsname{= .932}
\expandafter\def\csname claimCFullPair10effect\endcsname{-0.917}
\expandafter\def\csname claimCFullPair10lower\endcsname{-1.510}
\expandafter\def\csname claimCFullPair10upper\endcsname{-0.324}
\expandafter\def\csname claimCFullPair10p_holm\endcsname{= .034}
\expandafter\def\csname claimCFullPair11effect\endcsname{-0.542}
\expandafter\def\csname claimCFullPair11lower\endcsname{-1.099}
\expandafter\def\csname claimCFullPair11upper\endcsname{0.016}
\expandafter\def\csname claimCFullPair11p_holm\endcsname{= .520}
\expandafter\def\csname claimCFullPair12effect\endcsname{-1.083}
\expandafter\def\csname claimCFullPair12lower\endcsname{-1.755}
\expandafter\def\csname claimCFullPair12upper\endcsname{-0.412}
\expandafter\def\csname claimCFullPair12p_holm\endcsname{= .025}
\expandafter\def\csname claimCFullPair13effect\endcsname{-0.708}
\expandafter\def\csname claimCFullPair13lower\endcsname{-1.325}
\expandafter\def\csname claimCFullPair13upper\endcsname{-0.092}
\expandafter\def\csname claimCFullPair13p_holm\endcsname{= .274}
\expandafter\def\csname claimCFullPair14effect\endcsname{-0.167}
\expandafter\def\csname claimCFullPair14lower\endcsname{-0.724}
\expandafter\def\csname claimCFullPair14upper\endcsname{0.391}
\expandafter\def\csname claimCFullPair14p_holm\endcsname{= .932}
\expandafter\def\csname claimCFullPair15effect\endcsname{-0.292}
\expandafter\def\csname claimCFullPair15lower\endcsname{-0.828}
\expandafter\def\csname claimCFullPair15upper\endcsname{0.244}
\expandafter\def\csname claimCFullPair15p_holm\endcsname{= .932}
\expandafter\def\csname claimCFullPair16effect\endcsname{-1.333}
\expandafter\def\csname claimCFullPair16lower\endcsname{-2.030}
\expandafter\def\csname claimCFullPair16upper\endcsname{-0.636}
\expandafter\def\csname claimCFullPair16p_holm\endcsname{= .003}
\expandafter\def\csname claimCFullPair17effect\endcsname{-1.042}
\expandafter\def\csname claimCFullPair17lower\endcsname{-1.578}
\expandafter\def\csname claimCFullPair17upper\endcsname{-0.506}
\expandafter\def\csname claimCFullPair17p_holm\endcsname{= .003}
\expandafter\def\csname claimCFullPair18effect\endcsname{-0.875}
\expandafter\def\csname claimCFullPair18lower\endcsname{-1.506}
\expandafter\def\csname claimCFullPair18upper\endcsname{-0.244}
\expandafter\def\csname claimCFullPair18p_holm\endcsname{= .085}
\expandafter\def\csname claimCFullPair19effect\endcsname{-1.500}
\expandafter\def\csname claimCFullPair19lower\endcsname{-2.131}
\expandafter\def\csname claimCFullPair19upper\endcsname{-0.869}
\expandafter\def\csname claimCFullPair19p_holm\endcsname{< .001}
\expandafter\def\csname claimCFullPair20effect\endcsname{-0.625}
\expandafter\def\csname claimCFullPair20lower\endcsname{-1.256}
\expandafter\def\csname claimCFullPair20upper\endcsname{0.006}
\expandafter\def\csname claimCFullPair20p_holm\endcsname{= .520}
\expandafter\def\csname claimCFullPair21effect\endcsname{-2.500}
\expandafter\def\csname claimCFullPair21lower\endcsname{-3.131}
\expandafter\def\csname claimCFullPair21upper\endcsname{-1.869}
\expandafter\def\csname claimCFullPair21p_holm\endcsname{< .001}
\expandafter\def\csname claimCFullPair22effect\endcsname{-1.625}
\expandafter\def\csname claimCFullPair22lower\endcsname{-2.256}
\expandafter\def\csname claimCFullPair22upper\endcsname{-0.994}
\expandafter\def\csname claimCFullPair22p_holm\endcsname{< .001}
\expandafter\def\csname claimCFullPair23effect\endcsname{-1.000}
\expandafter\def\csname claimCFullPair23lower\endcsname{-1.631}
\expandafter\def\csname claimCFullPair23upper\endcsname{-0.369}
\expandafter\def\csname claimCFullPair23p_holm\endcsname{= .028}
\expandafter\def\csname claimCFullPair24effect\endcsname{0.583}
\expandafter\def\csname claimCFullPair24lower\endcsname{-0.008}
\expandafter\def\csname claimCFullPair24upper\endcsname{1.174}
\expandafter\def\csname claimCFullPair24p_holm\endcsname{= .106}
\expandafter\def\csname claimCFullPair25effect\endcsname{1.035}
\expandafter\def\csname claimCFullPair25lower\endcsname{0.375}
\expandafter\def\csname claimCFullPair25upper\endcsname{1.695}
\expandafter\def\csname claimCFullPair25p_holm\endcsname{= .008}
\expandafter\def\csname claimCFullPair26effect\endcsname{0.451}
\expandafter\def\csname claimCFullPair26lower\endcsname{-0.157}
\expandafter\def\csname claimCFullPair26upper\endcsname{1.060}
\expandafter\def\csname claimCFullPair26p_holm\endcsname{= .146}
\expandafter\def\csname claimCFullPair27effect\endcsname{1.757}
\expandafter\def\csname claimCFullPair27lower\endcsname{0.985}
\expandafter\def\csname claimCFullPair27upper\endcsname{2.529}
\expandafter\def\csname claimCFullPair27p_holm\endcsname{< .001}
\expandafter\def\csname claimCFullPair28effect\endcsname{1.174}
\expandafter\def\csname claimCFullPair28lower\endcsname{0.480}
\expandafter\def\csname claimCFullPair28upper\endcsname{1.867}
\expandafter\def\csname claimCFullPair28p_holm\endcsname{= .005}
\expandafter\def\csname claimCFullPair29effect\endcsname{0.722}
\expandafter\def\csname claimCFullPair29lower\endcsname{0.114}
\expandafter\def\csname claimCFullPair29upper\endcsname{1.330}
\expandafter\def\csname claimCFullPair29p_holm\endcsname{= .060}
\expandafter\def\csname claimCFullPair30effect\endcsname{1.542}
\expandafter\def\csname claimCFullPair30lower\endcsname{0.180}
\expandafter\def\csname claimCFullPair30upper\endcsname{2.903}
\expandafter\def\csname claimCFullPair30p_holm\endcsname{= .640}
\expandafter\def\csname claimCFullPair31effect\endcsname{2.583}
\expandafter\def\csname claimCFullPair31lower\endcsname{1.093}
\expandafter\def\csname claimCFullPair31upper\endcsname{4.073}
\expandafter\def\csname claimCFullPair31p_holm\endcsname{= .024}
\expandafter\def\csname claimCFullPair32effect\endcsname{1.042}
\expandafter\def\csname claimCFullPair32lower\endcsname{-0.352}
\expandafter\def\csname claimCFullPair32upper\endcsname{2.435}
\expandafter\def\csname claimCFullPair32p_holm\endcsname{= 1.000}
\expandafter\def\csname claimCFullPair33effect\endcsname{3.875}
\expandafter\def\csname claimCFullPair33lower\endcsname{2.172}
\expandafter\def\csname claimCFullPair33upper\endcsname{5.578}
\expandafter\def\csname claimCFullPair33p_holm\endcsname{< .001}
\expandafter\def\csname claimCFullPair34effect\endcsname{2.333}
\expandafter\def\csname claimCFullPair34lower\endcsname{0.780}
\expandafter\def\csname claimCFullPair34upper\endcsname{3.887}
\expandafter\def\csname claimCFullPair34p_holm\endcsname{= .099}
\expandafter\def\csname claimCFullPair35effect\endcsname{1.292}
\expandafter\def\csname claimCFullPair35lower\endcsname{-0.102}
\expandafter\def\csname claimCFullPair35upper\endcsname{2.685}
\expandafter\def\csname claimCFullPair35p_holm\endcsname{= 1.000}
\expandafter\def\csname claimCFullPair36effect\endcsname{0.542}
\expandafter\def\csname claimCFullPair36lower\endcsname{-0.663}
\expandafter\def\csname claimCFullPair36upper\endcsname{1.747}
\expandafter\def\csname claimCFullPair36p_holm\endcsname{= 1.000}
\expandafter\def\csname claimCFullPair37effect\endcsname{1.167}
\expandafter\def\csname claimCFullPair37lower\endcsname{-0.171}
\expandafter\def\csname claimCFullPair37upper\endcsname{2.504}
\expandafter\def\csname claimCFullPair37p_holm\endcsname{= 1.000}
\expandafter\def\csname claimCFullPair38effect\endcsname{0.625}
\expandafter\def\csname claimCFullPair38lower\endcsname{-0.613}
\expandafter\def\csname claimCFullPair38upper\endcsname{1.863}
\expandafter\def\csname claimCFullPair38p_holm\endcsname{= 1.000}
\expandafter\def\csname claimCFullPair39effect\endcsname{1.833}
\expandafter\def\csname claimCFullPair39lower\endcsname{0.280}
\expandafter\def\csname claimCFullPair39upper\endcsname{3.387}
\expandafter\def\csname claimCFullPair39p_holm\endcsname{= .538}
\expandafter\def\csname claimCFullPair40effect\endcsname{1.292}
\expandafter\def\csname claimCFullPair40lower\endcsname{-0.110}
\expandafter\def\csname claimCFullPair40upper\endcsname{2.693}
\expandafter\def\csname claimCFullPair40p_holm\endcsname{= 1.000}
\expandafter\def\csname claimCFullPair41effect\endcsname{0.667}
\expandafter\def\csname claimCFullPair41lower\endcsname{-0.571}
\expandafter\def\csname claimCFullPair41upper\endcsname{1.904}
\expandafter\def\csname claimCFullPair41p_holm\endcsname{= 1.000}
\expandafter\def\csname claimCFullPair42effect\endcsname{1.167}
\expandafter\def\csname claimCFullPair42lower\endcsname{-0.127}
\expandafter\def\csname claimCFullPair42upper\endcsname{2.461}
\expandafter\def\csname claimCFullPair42p_holm\endcsname{= 1.000}
\expandafter\def\csname claimCFullPair43effect\endcsname{1.750}
\expandafter\def\csname claimCFullPair43lower\endcsname{0.362}
\expandafter\def\csname claimCFullPair43upper\endcsname{3.138}
\expandafter\def\csname claimCFullPair43p_holm\endcsname{= .364}
\expandafter\def\csname claimCFullPair44effect\endcsname{0.583}
\expandafter\def\csname claimCFullPair44lower\endcsname{-0.734}
\expandafter\def\csname claimCFullPair44upper\endcsname{1.900}
\expandafter\def\csname claimCFullPair44p_holm\endcsname{= 1.000}
\expandafter\def\csname claimCFullPair45effect\endcsname{2.375}
\expandafter\def\csname claimCFullPair45lower\endcsname{0.826}
\expandafter\def\csname claimCFullPair45upper\endcsname{3.924}
\expandafter\def\csname claimCFullPair45p_holm\endcsname{= .085}
\expandafter\def\csname claimCFullPair46effect\endcsname{1.208}
\expandafter\def\csname claimCFullPair46lower\endcsname{-0.227}
\expandafter\def\csname claimCFullPair46upper\endcsname{2.644}
\expandafter\def\csname claimCFullPair46p_holm\endcsname{= 1.000}
\expandafter\def\csname claimCFullPair47effect\endcsname{0.625}
\expandafter\def\csname claimCFullPair47lower\endcsname{-0.692}
\expandafter\def\csname claimCFullPair47upper\endcsname{1.942}
\expandafter\def\csname claimCFullPair47p_holm\endcsname{= 1.000}
\expandafter\def\csname claimCFullPair48effect\endcsname{-0.750}
\expandafter\def\csname claimCFullPair48lower\endcsname{-2.081}
\expandafter\def\csname claimCFullPair48upper\endcsname{0.581}
\expandafter\def\csname claimCFullPair48p_holm\endcsname{= 1.000}
\expandafter\def\csname claimCFullPair49effect\endcsname{-1.208}
\expandafter\def\csname claimCFullPair49lower\endcsname{-2.653}
\expandafter\def\csname claimCFullPair49upper\endcsname{0.236}
\expandafter\def\csname claimCFullPair49p_holm\endcsname{= 1.000}
\expandafter\def\csname claimCFullPair50effect\endcsname{-0.458}
\expandafter\def\csname claimCFullPair50lower\endcsname{-1.817}
\expandafter\def\csname claimCFullPair50upper\endcsname{0.900}
\expandafter\def\csname claimCFullPair50p_holm\endcsname{= 1.000}
\expandafter\def\csname claimCFullPair51effect\endcsname{-2.458}
\expandafter\def\csname claimCFullPair51lower\endcsname{-4.092}
\expandafter\def\csname claimCFullPair51upper\endcsname{-0.824}
\expandafter\def\csname claimCFullPair51p_holm\endcsname{= .099}
\expandafter\def\csname claimCFullPair52effect\endcsname{-1.708}
\expandafter\def\csname claimCFullPair52lower\endcsname{-3.208}
\expandafter\def\csname claimCFullPair52upper\endcsname{-0.208}
\expandafter\def\csname claimCFullPair52p_holm\endcsname{= .640}
\expandafter\def\csname claimCFullPair53effect\endcsname{-1.250}
\expandafter\def\csname claimCFullPair53lower\endcsname{-2.609}
\expandafter\def\csname claimCFullPair53upper\endcsname{0.109}
\expandafter\def\csname claimCFullPair53p_holm\endcsname{= 1.000}
\expandafter\def\csname claimCFullPair54effect\endcsname{0.542}
\expandafter\def\csname claimCFullPair54lower\endcsname{-0.383}
\expandafter\def\csname claimCFullPair54upper\endcsname{1.467}
\expandafter\def\csname claimCFullPair54p_holm\endcsname{= 1.000}
\expandafter\def\csname claimCFullPair55effect\endcsname{0.750}
\expandafter\def\csname claimCFullPair55lower\endcsname{-0.587}
\expandafter\def\csname claimCFullPair55upper\endcsname{2.087}
\expandafter\def\csname claimCFullPair55p_holm\endcsname{= 1.000}
\expandafter\def\csname claimCFullPair56effect\endcsname{0.208}
\expandafter\def\csname claimCFullPair56lower\endcsname{-0.829}
\expandafter\def\csname claimCFullPair56upper\endcsname{1.246}
\expandafter\def\csname claimCFullPair56p_holm\endcsname{= 1.000}
\expandafter\def\csname claimCFullPair57effect\endcsname{2.125}
\expandafter\def\csname claimCFullPair57lower\endcsname{0.250}
\expandafter\def\csname claimCFullPair57upper\endcsname{4.000}
\expandafter\def\csname claimCFullPair57p_holm\endcsname{= .640}
\expandafter\def\csname claimCFullPair58effect\endcsname{1.583}
\expandafter\def\csname claimCFullPair58lower\endcsname{0.075}
\expandafter\def\csname claimCFullPair58upper\endcsname{3.091}
\expandafter\def\csname claimCFullPair58p_holm\endcsname{= .871}
\expandafter\def\csname claimCFullPair59effect\endcsname{1.375}
\expandafter\def\csname claimCFullPair59lower\endcsname{0.337}
\expandafter\def\csname claimCFullPair59upper\endcsname{2.413}
\expandafter\def\csname claimCFullPair59p_holm\endcsname{= .264}
\expandafter\def\csname claimCFullPair60effect\endcsname{0.458}
\expandafter\def\csname claimCFullPair60lower\endcsname{-0.598}
\expandafter\def\csname claimCFullPair60upper\endcsname{1.514}
\expandafter\def\csname claimCFullPair60p_holm\endcsname{= 1.000}
\expandafter\def\csname claimCFullPair61effect\endcsname{1.167}
\expandafter\def\csname claimCFullPair61lower\endcsname{-0.123}
\expandafter\def\csname claimCFullPair61upper\endcsname{2.457}
\expandafter\def\csname claimCFullPair61p_holm\endcsname{= 1.000}
\expandafter\def\csname claimCFullPair62effect\endcsname{0.708}
\expandafter\def\csname claimCFullPair62lower\endcsname{-0.408}
\expandafter\def\csname claimCFullPair62upper\endcsname{1.824}
\expandafter\def\csname claimCFullPair62p_holm\endcsname{= 1.000}
\expandafter\def\csname claimCFullPair63effect\endcsname{2.792}
\expandafter\def\csname claimCFullPair63lower\endcsname{1.153}
\expandafter\def\csname claimCFullPair63upper\endcsname{4.430}
\expandafter\def\csname claimCFullPair63p_holm\endcsname{= .028}
\expandafter\def\csname claimCFullPair64effect\endcsname{2.333}
\expandafter\def\csname claimCFullPair64lower\endcsname{0.936}
\expandafter\def\csname claimCFullPair64upper\endcsname{3.730}
\expandafter\def\csname claimCFullPair64p_holm\endcsname{= .035}
\expandafter\def\csname claimCFullPair65effect\endcsname{1.625}
\expandafter\def\csname claimCFullPair65lower\endcsname{0.509}
\expandafter\def\csname claimCFullPair65upper\endcsname{2.741}
\expandafter\def\csname claimCFullPair65p_holm\endcsname{= .125}
\expandafter\def\csname claimCFullPair66effect\endcsname{1.025}
\expandafter\def\csname claimCFullPair66lower\endcsname{0.913}
\expandafter\def\csname claimCFullPair66upper\endcsname{1.152}
\expandafter\def\csname claimCFullPair66p_holm\endcsname{= 1.000}
\expandafter\def\csname claimCFullPair67effect\endcsname{0.941}
\expandafter\def\csname claimCFullPair67lower\endcsname{0.839}
\expandafter\def\csname claimCFullPair67upper\endcsname{1.055}
\expandafter\def\csname claimCFullPair67p_holm\endcsname{= 1.000}
\expandafter\def\csname claimCFullPair68effect\endcsname{0.917}
\expandafter\def\csname claimCFullPair68lower\endcsname{0.824}
\expandafter\def\csname claimCFullPair68upper\endcsname{1.022}
\expandafter\def\csname claimCFullPair68p_holm\endcsname{= .583}
\expandafter\def\csname claimCFullPair69effect\endcsname{1.057}
\expandafter\def\csname claimCFullPair69lower\endcsname{0.941}
\expandafter\def\csname claimCFullPair69upper\endcsname{1.187}
\expandafter\def\csname claimCFullPair69p_holm\endcsname{= 1.000}
\expandafter\def\csname claimCFullPair70effect\endcsname{1.031}
\expandafter\def\csname claimCFullPair70lower\endcsname{0.925}
\expandafter\def\csname claimCFullPair70upper\endcsname{1.149}
\expandafter\def\csname claimCFullPair70p_holm\endcsname{= 1.000}
\expandafter\def\csname claimCFullPair71effect\endcsname{1.124}
\expandafter\def\csname claimCFullPair71lower\endcsname{1.010}
\expandafter\def\csname claimCFullPair71upper\endcsname{1.249}
\expandafter\def\csname claimCFullPair71p_holm\endcsname{= .188}
\expandafter\def\csname claimCFullPair72effect\endcsname{2.678}
\expandafter\def\csname claimCFullPair72lower\endcsname{2.218}
\expandafter\def\csname claimCFullPair72upper\endcsname{3.235}
\expandafter\def\csname claimCFullPair72p_holm\endcsname{< .001}
\expandafter\def\csname claimCFullPair73effect\endcsname{3.331}
\expandafter\def\csname claimCFullPair73lower\endcsname{2.727}
\expandafter\def\csname claimCFullPair73upper\endcsname{4.069}
\expandafter\def\csname claimCFullPair73p_holm\endcsname{< .001}
\expandafter\def\csname claimCFullPair74effect\endcsname{1.244}
\expandafter\def\csname claimCFullPair74lower\endcsname{1.040}
\expandafter\def\csname claimCFullPair74upper\endcsname{1.487}
\expandafter\def\csname claimCFullPair74p_holm\endcsname{= .051}
\expandafter\def\csname claimCFullPair75effect\endcsname{3.202}
\expandafter\def\csname claimCFullPair75lower\endcsname{2.566}
\expandafter\def\csname claimCFullPair75upper\endcsname{3.996}
\expandafter\def\csname claimCFullPair75p_holm\endcsname{< .001}
\expandafter\def\csname claimCFullPair76effect\endcsname{1.195}
\expandafter\def\csname claimCFullPair76lower\endcsname{0.983}
\expandafter\def\csname claimCFullPair76upper\endcsname{1.454}
\expandafter\def\csname claimCFullPair76p_holm\endcsname{= .147}
\expandafter\def\csname claimCFullPair77effect\endcsname{0.961}
\expandafter\def\csname claimCFullPair77lower\endcsname{0.805}
\expandafter\def\csname claimCFullPair77upper\endcsname{1.149}
\expandafter\def\csname claimCFullPair77p_holm\endcsname{= .664}
\expandafter\def\csname claimCFullPair78effect\endcsname{0.051}
\expandafter\def\csname claimCFullPair78lower\endcsname{0.023}
\expandafter\def\csname claimCFullPair78upper\endcsname{0.111}
\expandafter\def\csname claimCFullPair78p_holm\endcsname{< .001}
\expandafter\def\csname claimCFullPair79effect\endcsname{0.014}
\expandafter\def\csname claimCFullPair79lower\endcsname{0.006}
\expandafter\def\csname claimCFullPair79upper\endcsname{0.030}
\expandafter\def\csname claimCFullPair79p_holm\endcsname{< .001}
\expandafter\def\csname claimCFullPair80effect\endcsname{0.270}
\expandafter\def\csname claimCFullPair80lower\endcsname{0.209}
\expandafter\def\csname claimCFullPair80upper\endcsname{0.351}
\expandafter\def\csname claimCFullPair80p_holm\endcsname{< .001}
\expandafter\def\csname claimCFullPair81effect\endcsname{0.008}
\expandafter\def\csname claimCFullPair81lower\endcsname{0.004}
\expandafter\def\csname claimCFullPair81upper\endcsname{0.018}
\expandafter\def\csname claimCFullPair81p_holm\endcsname{< .001}
\expandafter\def\csname claimCFullPair82effect\endcsname{0.164}
\expandafter\def\csname claimCFullPair82lower\endcsname{0.127}
\expandafter\def\csname claimCFullPair82upper\endcsname{0.211}
\expandafter\def\csname claimCFullPair82p_holm\endcsname{< .001}
\expandafter\def\csname claimCFullPair83effect\endcsname{0.605}
\expandafter\def\csname claimCFullPair83lower\endcsname{0.486}
\expandafter\def\csname claimCFullPair83upper\endcsname{0.753}
\expandafter\def\csname claimCFullPair83p_holm\endcsname{< .001}
\expandafter\def\csname claimCFullPair84effect\endcsname{0.669}
\expandafter\def\csname claimCFullPair84lower\endcsname{0.633}
\expandafter\def\csname claimCFullPair84upper\endcsname{0.705}
\expandafter\def\csname claimCFullPair84p_holm\endcsname{< .001}
\expandafter\def\csname claimCFullPair85effect\endcsname{1.361}
\expandafter\def\csname claimCFullPair85lower\endcsname{1.325}
\expandafter\def\csname claimCFullPair85upper\endcsname{1.397}
\expandafter\def\csname claimCFullPair85p_holm\endcsname{< .001}
\expandafter\def\csname claimCFullPair86effect\endcsname{0.692}
\expandafter\def\csname claimCFullPair86lower\endcsname{0.656}
\expandafter\def\csname claimCFullPair86upper\endcsname{0.728}
\expandafter\def\csname claimCFullPair86p_holm\endcsname{< .001}
\expandafter\def\csname claimCFullPair87effect\endcsname{1.711}
\expandafter\def\csname claimCFullPair87lower\endcsname{1.675}
\expandafter\def\csname claimCFullPair87upper\endcsname{1.747}
\expandafter\def\csname claimCFullPair87p_holm\endcsname{< .001}
\expandafter\def\csname claimCFullPair88effect\endcsname{1.042}
\expandafter\def\csname claimCFullPair88lower\endcsname{1.006}
\expandafter\def\csname claimCFullPair88upper\endcsname{1.078}
\expandafter\def\csname claimCFullPair88p_holm\endcsname{< .001}
\expandafter\def\csname claimCFullPair89effect\endcsname{0.350}
\expandafter\def\csname claimCFullPair89lower\endcsname{0.314}
\expandafter\def\csname claimCFullPair89upper\endcsname{0.386}
\expandafter\def\csname claimCFullPair89p_holm\endcsname{< .001}
\expandafter\def\csname claimCFullPair90effect\endcsname{4.273}
\expandafter\def\csname claimCFullPair90lower\endcsname{3.232}
\expandafter\def\csname claimCFullPair90upper\endcsname{5.649}
\expandafter\def\csname claimCFullPair90p_holm\endcsname{< .001}
\expandafter\def\csname claimCFullPair91effect\endcsname{7.343}
\expandafter\def\csname claimCFullPair91lower\endcsname{5.581}
\expandafter\def\csname claimCFullPair91upper\endcsname{9.660}
\expandafter\def\csname claimCFullPair91p_holm\endcsname{< .001}
\expandafter\def\csname claimCFullPair92effect\endcsname{1.719}
\expandafter\def\csname claimCFullPair92lower\endcsname{1.374}
\expandafter\def\csname claimCFullPair92upper\endcsname{2.150}
\expandafter\def\csname claimCFullPair92p_holm\endcsname{< .001}
\expandafter\def\csname claimCFullPair93effect\endcsname{0.504}
\expandafter\def\csname claimCFullPair93lower\endcsname{0.370}
\expandafter\def\csname claimCFullPair93upper\endcsname{0.638}
\expandafter\def\csname claimCFullPair93p_holm\endcsname{< .001}
\expandafter\def\csname claimCFullPair94effect\endcsname{0.553}
\expandafter\def\csname claimCFullPair94lower\endcsname{0.412}
\expandafter\def\csname claimCFullPair94upper\endcsname{0.695}
\expandafter\def\csname claimCFullPair94p_holm\endcsname{< .001}
\expandafter\def\csname claimCFullPair95effect\endcsname{0.049}
\expandafter\def\csname claimCFullPair95lower\endcsname{-0.085}
\expandafter\def\csname claimCFullPair95upper\endcsname{0.183}
\expandafter\def\csname claimCFullPair95p_holm\endcsname{= 1.000}
\expandafter\def\csname claimCFullPair96effect\endcsname{0.555}
\expandafter\def\csname claimCFullPair96lower\endcsname{0.401}
\expandafter\def\csname claimCFullPair96upper\endcsname{0.709}
\expandafter\def\csname claimCFullPair96p_holm\endcsname{< .001}
\expandafter\def\csname claimCFullPair97effect\endcsname{0.051}
\expandafter\def\csname claimCFullPair97lower\endcsname{-0.092}
\expandafter\def\csname claimCFullPair97upper\endcsname{0.194}
\expandafter\def\csname claimCFullPair97p_holm\endcsname{= 1.000}
\expandafter\def\csname claimCFullPair98effect\endcsname{0.002}
\expandafter\def\csname claimCFullPair98lower\endcsname{-0.132}
\expandafter\def\csname claimCFullPair98upper\endcsname{0.136}
\expandafter\def\csname claimCFullPair98p_holm\endcsname{= 1.000}
\expandafter\def\csname claimCFullPair99effect\endcsname{1.110}
\expandafter\def\csname claimCFullPair99lower\endcsname{0.477}
\expandafter\def\csname claimCFullPair99upper\endcsname{2.579}
\expandafter\def\csname claimCFullPair99p_holm\endcsname{= .880}
\expandafter\def\csname claimCFullPair100effect\endcsname{1.858}
\expandafter\def\csname claimCFullPair100lower\endcsname{0.751}
\expandafter\def\csname claimCFullPair100upper\endcsname{4.595}
\expandafter\def\csname claimCFullPair100p_holm\endcsname{= .721}
\expandafter\def\csname claimCFullPair101effect\endcsname{1.674}
\expandafter\def\csname claimCFullPair101lower\endcsname{0.691}
\expandafter\def\csname claimCFullPair101upper\endcsname{4.055}
\expandafter\def\csname claimCFullPair101p_holm\endcsname{= .760}
\expandafter\def\csname claimCFullPair102effect\endcsname{2.828}
\expandafter\def\csname claimCFullPair102lower\endcsname{1.010}
\expandafter\def\csname claimCFullPair102upper\endcsname{7.916}
\expandafter\def\csname claimCFullPair102p_holm\endcsname{= .287}
\expandafter\def\csname claimCFullPair103effect\endcsname{2.549}
\expandafter\def\csname claimCFullPair103lower\endcsname{0.928}
\expandafter\def\csname claimCFullPair103upper\endcsname{6.998}
\expandafter\def\csname claimCFullPair103p_holm\endcsname{= .347}
\expandafter\def\csname claimCFullPair104effect\endcsname{1.522}
\expandafter\def\csname claimCFullPair104lower\endcsname{0.524}
\expandafter\def\csname claimCFullPair104upper\endcsname{4.422}
\expandafter\def\csname claimCFullPair104p_holm\endcsname{= .880}
\expandafter\def\csname claimCFullPair105effect\endcsname{0.083}
\expandafter\def\csname claimCFullPair105lower\endcsname{0.063}
\expandafter\def\csname claimCFullPair105upper\endcsname{0.110}
\expandafter\def\csname claimCFullPair105p_holm\endcsname{< .001}
\expandafter\def\csname claimCFullPair106effect\endcsname{0.030}
\expandafter\def\csname claimCFullPair106lower\endcsname{0.023}
\expandafter\def\csname claimCFullPair106upper\endcsname{0.039}
\expandafter\def\csname claimCFullPair106p_holm\endcsname{< .001}
\expandafter\def\csname claimCFullPair107effect\endcsname{0.361}
\expandafter\def\csname claimCFullPair107lower\endcsname{0.324}
\expandafter\def\csname claimCFullPair107upper\endcsname{0.402}
\expandafter\def\csname claimCFullPair107p_holm\endcsname{< .001}
\expandafter\def\csname claimCFullPair108effect\endcsname{0.020}
\expandafter\def\csname claimCFullPair108lower\endcsname{0.015}
\expandafter\def\csname claimCFullPair108upper\endcsname{0.026}
\expandafter\def\csname claimCFullPair108p_holm\endcsname{< .001}
\expandafter\def\csname claimCFullPair109effect\endcsname{0.236}
\expandafter\def\csname claimCFullPair109lower\endcsname{0.208}
\expandafter\def\csname claimCFullPair109upper\endcsname{0.268}
\expandafter\def\csname claimCFullPair109p_holm\endcsname{< .001}
\expandafter\def\csname claimCFullPair110effect\endcsname{0.654}
\expandafter\def\csname claimCFullPair110lower\endcsname{0.605}
\expandafter\def\csname claimCFullPair110upper\endcsname{0.708}
\expandafter\def\csname claimCFullPair110p_holm\endcsname{< .001}
\expandafter\def\csname claimCFullPair111effect\endcsname{1.185}
\expandafter\def\csname claimCFullPair111lower\endcsname{0.949}
\expandafter\def\csname claimCFullPair111upper\endcsname{1.481}
\expandafter\def\csname claimCFullPair111p_holm\endcsname{= .538}
\expandafter\def\csname claimCFullPair112effect\endcsname{1.285}
\expandafter\def\csname claimCFullPair112lower\endcsname{1.033}
\expandafter\def\csname claimCFullPair112upper\endcsname{1.599}
\expandafter\def\csname claimCFullPair112p_holm\endcsname{= .122}
\expandafter\def\csname claimCFullPair113effect\endcsname{1.084}
\expandafter\def\csname claimCFullPair113lower\endcsname{0.882}
\expandafter\def\csname claimCFullPair113upper\endcsname{1.333}
\expandafter\def\csname claimCFullPair113p_holm\endcsname{= .950}
\expandafter\def\csname claimCFullPair114effect\endcsname{1.316}
\expandafter\def\csname claimCFullPair114lower\endcsname{1.059}
\expandafter\def\csname claimCFullPair114upper\endcsname{1.636}
\expandafter\def\csname claimCFullPair114p_holm\endcsname{= .080}
\expandafter\def\csname claimCFullPair115effect\endcsname{1.111}
\expandafter\def\csname claimCFullPair115lower\endcsname{0.904}
\expandafter\def\csname claimCFullPair115upper\endcsname{1.364}
\expandafter\def\csname claimCFullPair115p_holm\endcsname{= .950}
\expandafter\def\csname claimCFullPair116effect\endcsname{1.024}
\expandafter\def\csname claimCFullPair116lower\endcsname{0.838}
\expandafter\def\csname claimCFullPair116upper\endcsname{1.252}
\expandafter\def\csname claimCFullPair116p_holm\endcsname{= .950}
\expandafter\def\csname claimASpatial0median\endcsname{6.00}
\expandafter\def\csname claimASpatial0q1\endcsname{5.00}
\expandafter\def\csname claimASpatial0q3\endcsname{7.00}
\expandafter\def\csname claimASpatial1median\endcsname{5.50}
\expandafter\def\csname claimASpatial1q1\endcsname{3.00}
\expandafter\def\csname claimASpatial1q3\endcsname{6.25}
\expandafter\def\csname claimASpatial2median\endcsname{7.00}
\expandafter\def\csname claimASpatial2q1\endcsname{7.00}
\expandafter\def\csname claimASpatial2q3\endcsname{7.00}
\expandafter\def\csname claimAOmnibus0n\endcsname{24}
\expandafter\def\csname claimAOmnibus0statistic\endcsname{18.81}
\expandafter\def\csname claimAOmnibus0df\endcsname{2}
\expandafter\def\csname claimAOmnibus0effect_size\endcsname{0.392}
\expandafter\def\csname claimAOmnibus0p_value_holm\endcsname{< .001}
\expandafter\def\csname claimAOmnibus1n\endcsname{24}
\expandafter\def\csname claimAOmnibus1statistic\endcsname{19.75}
\expandafter\def\csname claimAOmnibus1df\endcsname{2}
\expandafter\def\csname claimAOmnibus1effect_size\endcsname{0.411}
\expandafter\def\csname claimAOmnibus1p_value_holm\endcsname{< .001}
\expandafter\def\csname claimAOmnibus2n\endcsname{24}
\expandafter\def\csname claimAOmnibus2statistic\endcsname{34.80}
\expandafter\def\csname claimAOmnibus2df\endcsname{2}
\expandafter\def\csname claimAOmnibus2effect_size\endcsname{0.725}
\expandafter\def\csname claimAOmnibus2p_value_holm\endcsname{< .001}
\expandafter\def\csname claimAOmnibus3n\endcsname{24}
\expandafter\def\csname claimAOmnibus3statistic\endcsname{0.79}
\expandafter\def\csname claimAOmnibus3df\endcsname{2}
\expandafter\def\csname claimAOmnibus3effect_size\endcsname{0.017}
\expandafter\def\csname claimAOmnibus3p_value_holm\endcsname{= 1.000}
\expandafter\def\csname claimAOmnibus4n\endcsname{24}
\expandafter\def\csname claimAOmnibus4statistic\endcsname{1.48}
\expandafter\def\csname claimAOmnibus4df\endcsname{2}
\expandafter\def\csname claimAOmnibus4effect_size\endcsname{0.031}
\expandafter\def\csname claimAOmnibus4p_value_holm\endcsname{= 1.000}
\expandafter\def\csname claimAOmnibus5n\endcsname{24}
\expandafter\def\csname claimAOmnibus5statistic\endcsname{0.97}
\expandafter\def\csname claimAOmnibus5df\endcsname{2}
\expandafter\def\csname claimAOmnibus5effect_size\endcsname{0.020}
\expandafter\def\csname claimAOmnibus5p_value_holm\endcsname{= 1.000}
\expandafter\def\csname claimAOmnibus6n\endcsname{24}
\expandafter\def\csname claimAOmnibus6statistic\endcsname{11.11}
\expandafter\def\csname claimAOmnibus6df\endcsname{2}
\expandafter\def\csname claimAOmnibus6effect_size\endcsname{0.231}
\expandafter\def\csname claimAOmnibus6p_value_holm\endcsname{= .015}
\expandafter\def\csname claimAOmnibus7n\endcsname{24}
\expandafter\def\csname claimAOmnibus7statistic\endcsname{14.86}
\expandafter\def\csname claimAOmnibus7df\endcsname{2}
\expandafter\def\csname claimAOmnibus7effect_size\endcsname{0.310}
\expandafter\def\csname claimAOmnibus7p_value_holm\endcsname{= .003}
\expandafter\def\csname claimAOmnibus8n\endcsname{24}
\expandafter\def\csname claimAOmnibus8statistic\endcsname{21.15}
\expandafter\def\csname claimAOmnibus8df\endcsname{2}
\expandafter\def\csname claimAOmnibus8effect_size\endcsname{0.441}
\expandafter\def\csname claimAOmnibus8p_value_holm\endcsname{< .001}
\expandafter\def\csname claimAOmnibus9n\endcsname{21}
\expandafter\def\csname claimAOmnibus9statistic\endcsname{2.00}
\expandafter\def\csname claimAOmnibus9df\endcsname{2}
\expandafter\def\csname claimAOmnibus9effect_size\endcsname{0.048}
\expandafter\def\csname claimAOmnibus9p_value_holm\endcsname{= .368}
\expandafter\def\csname claimAOmnibus10n\endcsname{24}
\expandafter\def\csname claimAOmnibus10statistic\endcsname{29.25}
\expandafter\def\csname claimAOmnibus10df\endcsname{2}
\expandafter\def\csname claimAOmnibus10effect_size\endcsname{0.609}
\expandafter\def\csname claimAOmnibus10p_value_holm\endcsname{< .001}
\expandafter\def\csname claimAOmnibus11n\endcsname{24}
\expandafter\def\csname claimAOmnibus11statistic\endcsname{6.58}
\expandafter\def\csname claimAOmnibus11df\endcsname{2}
\expandafter\def\csname claimAOmnibus11effect_size\endcsname{0.137}
\expandafter\def\csname claimAOmnibus11p_value_holm\endcsname{= .112}
\expandafter\def\csname claimAOmnibus12n\endcsname{24}
\expandafter\def\csname claimAOmnibus12statistic\endcsname{32.46}
\expandafter\def\csname claimAOmnibus12df\endcsname{2}
\expandafter\def\csname claimAOmnibus12effect_size\endcsname{0.676}
\expandafter\def\csname claimAOmnibus12p_value_holm\endcsname{< .001}
\expandafter\def\csname claimAOmnibus13n\endcsname{24}
\expandafter\def\csname claimAOmnibus13statistic\endcsname{5.48}
\expandafter\def\csname claimAOmnibus13df\endcsname{2}
\expandafter\def\csname claimAOmnibus13effect_size\endcsname{0.114}
\expandafter\def\csname claimAOmnibus13p_value_holm\endcsname{= .129}
\expandafter\def\csname claimAOmnibus14n\endcsname{24}
\expandafter\def\csname claimAOmnibus14statistic\endcsname{35.58}
\expandafter\def\csname claimAOmnibus14df\endcsname{2}
\expandafter\def\csname claimAOmnibus14effect_size\endcsname{0.741}
\expandafter\def\csname claimAOmnibus14p_value_holm\endcsname{< .001}
\expandafter\def\csname claimAOmnibus15n\endcsname{24}
\expandafter\def\csname claimAOmnibus15statistic\endcsname{35.58}
\expandafter\def\csname claimAOmnibus15df\endcsname{2}
\expandafter\def\csname claimAOmnibus15effect_size\endcsname{0.741}
\expandafter\def\csname claimAOmnibus15p_value_holm\endcsname{< .001}
\expandafter\def\csname claimAOmnibus16n\endcsname{24}
\expandafter\def\csname claimAOmnibus16statistic\endcsname{11.58}
\expandafter\def\csname claimAOmnibus16df\endcsname{2}
\expandafter\def\csname claimAOmnibus16effect_size\endcsname{0.241}
\expandafter\def\csname claimAOmnibus16p_value_holm\endcsname{= .003}
\expandafter\def\csname claimAOmnibus17n\endcsname{24}
\expandafter\def\csname claimAOmnibus17statistic\endcsname{23.58}
\expandafter\def\csname claimAOmnibus17df\endcsname{2}
\expandafter\def\csname claimAOmnibus17effect_size\endcsname{0.491}
\expandafter\def\csname claimAOmnibus17p_value_holm\endcsname{< .001}
\expandafter\def\csname claimAOmnibus18n\endcsname{24}
\expandafter\def\csname claimAOmnibus18statistic\endcsname{26.08}
\expandafter\def\csname claimAOmnibus18df\endcsname{2}
\expandafter\def\csname claimAOmnibus18effect_size\endcsname{0.543}
\expandafter\def\csname claimAOmnibus18p_value_holm\endcsname{< .001}
\expandafter\def\csname claimBOmnibus0n\endcsname{24}
\expandafter\def\csname claimBOmnibus0statistic\endcsname{2.00}
\expandafter\def\csname claimBOmnibus0df\endcsname{2}
\expandafter\def\csname claimBOmnibus0effect_size\endcsname{0.042}
\expandafter\def\csname claimBOmnibus0p_value_holm\endcsname{= .840}
\expandafter\def\csname claimBOmnibus1n\endcsname{24}
\expandafter\def\csname claimBOmnibus1statistic\endcsname{10.53}
\expandafter\def\csname claimBOmnibus1df\endcsname{2}
\expandafter\def\csname claimBOmnibus1effect_size\endcsname{0.219}
\expandafter\def\csname claimBOmnibus1p_value_holm\endcsname{= .031}
\expandafter\def\csname claimBOmnibus2n\endcsname{24}
\expandafter\def\csname claimBOmnibus2statistic\endcsname{13.58}
\expandafter\def\csname claimBOmnibus2df\endcsname{2}
\expandafter\def\csname claimBOmnibus2effect_size\endcsname{0.283}
\expandafter\def\csname claimBOmnibus2p_value_holm\endcsname{= .008}
\expandafter\def\csname claimBOmnibus3n\endcsname{24}
\expandafter\def\csname claimBOmnibus3statistic\endcsname{5.38}
\expandafter\def\csname claimBOmnibus3df\endcsname{2}
\expandafter\def\csname claimBOmnibus3effect_size\endcsname{0.112}
\expandafter\def\csname claimBOmnibus3p_value_holm\endcsname{= .272}
\expandafter\def\csname claimBOmnibus4n\endcsname{24}
\expandafter\def\csname claimBOmnibus4statistic\endcsname{7.75}
\expandafter\def\csname claimBOmnibus4df\endcsname{2}
\expandafter\def\csname claimBOmnibus4effect_size\endcsname{0.162}
\expandafter\def\csname claimBOmnibus4p_value_holm\endcsname{= .104}
\expandafter\def\csname claimBOmnibus5n\endcsname{24}
\expandafter\def\csname claimBOmnibus5statistic\endcsname{0.65}
\expandafter\def\csname claimBOmnibus5df\endcsname{2}
\expandafter\def\csname claimBOmnibus5effect_size\endcsname{0.014}
\expandafter\def\csname claimBOmnibus5p_value_holm\endcsname{= .840}
\expandafter\def\csname claimBOmnibus6n\endcsname{24}
\expandafter\def\csname claimBOmnibus6statistic\endcsname{2.55}
\expandafter\def\csname claimBOmnibus6df\endcsname{2}
\expandafter\def\csname claimBOmnibus6effect_size\endcsname{0.053}
\expandafter\def\csname claimBOmnibus6p_value_holm\endcsname{= .840}
\expandafter\def\csname claimBOmnibus7n\endcsname{24}
\expandafter\def\csname claimBOmnibus7statistic\endcsname{3.85}
\expandafter\def\csname claimBOmnibus7df\endcsname{2}
\expandafter\def\csname claimBOmnibus7effect_size\endcsname{0.080}
\expandafter\def\csname claimBOmnibus7p_value_holm\endcsname{= .292}
\expandafter\def\csname claimBOmnibus8n\endcsname{24}
\expandafter\def\csname claimBOmnibus8statistic\endcsname{7.00}
\expandafter\def\csname claimBOmnibus8df\endcsname{2}
\expandafter\def\csname claimBOmnibus8effect_size\endcsname{0.146}
\expandafter\def\csname claimBOmnibus8p_value_holm\endcsname{= .091}
\expandafter\def\csname claimBOmnibus9n\endcsname{24}
\expandafter\def\csname claimBOmnibus9statistic\endcsname{11.58}
\expandafter\def\csname claimBOmnibus9df\endcsname{2}
\expandafter\def\csname claimBOmnibus9effect_size\endcsname{0.241}
\expandafter\def\csname claimBOmnibus9p_value_holm\endcsname{= .012}
\expandafter\def\csname claimBOmnibus10n\endcsname{24}
\expandafter\def\csname claimBOmnibus10statistic\endcsname{39.00}
\expandafter\def\csname claimBOmnibus10df\endcsname{2}
\expandafter\def\csname claimBOmnibus10effect_size\endcsname{0.812}
\expandafter\def\csname claimBOmnibus10p_value_holm\endcsname{< .001}
\expandafter\def\csname claimBOmnibus11n\endcsname{24}
\expandafter\def\csname claimBOmnibus11statistic\endcsname{22.93}
\expandafter\def\csname claimBOmnibus11df\endcsname{2}
\expandafter\def\csname claimBOmnibus11effect_size\endcsname{0.478}
\expandafter\def\csname claimBOmnibus11p_value_holm\endcsname{< .001}
\expandafter\def\csname claimBOmnibus12n\endcsname{24}
\expandafter\def\csname claimBOmnibus12statistic\endcsname{2.30}
\expandafter\def\csname claimBOmnibus12df\endcsname{2}
\expandafter\def\csname claimBOmnibus12effect_size\endcsname{0.048}
\expandafter\def\csname claimBOmnibus12p_value_holm\endcsname{= .316}
\expandafter\def\csname claimBOmnibus13n\endcsname{24}
\expandafter\def\csname claimBOmnibus13statistic\endcsname{5.25}
\expandafter\def\csname claimBOmnibus13df\endcsname{2}
\expandafter\def\csname claimBOmnibus13effect_size\endcsname{0.109}
\expandafter\def\csname claimBOmnibus13p_value_holm\endcsname{= .072}
\expandafter\def\csname claimBOmnibus14n\endcsname{24}
\expandafter\def\csname claimBOmnibus14statistic\endcsname{14.58}
\expandafter\def\csname claimBOmnibus14df\endcsname{2}
\expandafter\def\csname claimBOmnibus14effect_size\endcsname{0.304}
\expandafter\def\csname claimBOmnibus14p_value_holm\endcsname{= .003}
\expandafter\def\csname claimBOmnibus15n\endcsname{24}
\expandafter\def\csname claimBOmnibus15statistic\endcsname{14.33}
\expandafter\def\csname claimBOmnibus15df\endcsname{2}
\expandafter\def\csname claimBOmnibus15effect_size\endcsname{0.299}
\expandafter\def\csname claimBOmnibus15p_value_holm\endcsname{= .003}
\expandafter\def\csname claimBOmnibus16n\endcsname{24}
\expandafter\def\csname claimBOmnibus16statistic\endcsname{12.25}
\expandafter\def\csname claimBOmnibus16df\endcsname{2}
\expandafter\def\csname claimBOmnibus16effect_size\endcsname{0.255}
\expandafter\def\csname claimBOmnibus16p_value_holm\endcsname{= .007}
\expandafter\def\csname claimBOmnibus17n\endcsname{24}
\expandafter\def\csname claimBOmnibus17statistic\endcsname{10.58}
\expandafter\def\csname claimBOmnibus17df\endcsname{2}
\expandafter\def\csname claimBOmnibus17effect_size\endcsname{0.220}
\expandafter\def\csname claimBOmnibus17p_value_holm\endcsname{= .010}
\expandafter\def\csname claimCEffortE\endcsname{3.875}
\expandafter\def\csname claimCEffortL\endcsname{2.172}
\expandafter\def\csname claimCEffortU\endcsname{5.578}
\expandafter\def\csname claimCEffortP\endcsname{< .001}
\expandafter\def\csname claimCTemporalE\endcsname{2.792}
\expandafter\def\csname claimCTemporalL\endcsname{1.153}
\expandafter\def\csname claimCTemporalU\endcsname{4.430}
\expandafter\def\csname claimCTemporalP\endcsname{= .028}
\expandafter\def\csname claimCPreferredThree\endcsname{10}
\expandafter\def\csname claimCBalanceThree\endcsname{13}
\expandafter\def\csname claimBPlannedBlocks\endcsname{144}
\expandafter\def\csname claimBInvalidBlock\endcsname{1}
\expandafter\def\csname claimDBAagecount\endcsname{24}
\expandafter\def\csname claimDBAagemean\endcsname{23.4}
\expandafter\def\csname claimDBAagestd\endcsname{4.2}
\expandafter\def\csname claimDBAagemin\endcsname{18}
\expandafter\def\csname claimDBAagemax\endcsname{39}
\expandafter\def\csname claimDBBagecount\endcsname{24}
\expandafter\def\csname claimDBBagemean\endcsname{23.9}
\expandafter\def\csname claimDBBagestd\endcsname{3.2}
\expandafter\def\csname claimDBBagemin\endcsname{18}
\expandafter\def\csname claimDBBagemax\endcsname{30}
\expandafter\def\csname claimDBCagecount\endcsname{24}
\expandafter\def\csname claimDBCagemean\endcsname{24.9}
\expandafter\def\csname claimDBCagestd\endcsname{2.4}
\expandafter\def\csname claimDBCagemin\endcsname{20}
\expandafter\def\csname claimDBCagemax\endcsname{30}
\expandafter\def\csname claimDBAagecount\endcsname{24}
\expandafter\def\csname claimDBAagemean\endcsname{23.4}
\expandafter\def\csname claimDBAagestd\endcsname{4.2}
\expandafter\def\csname claimDBAagemin\endcsname{18}
\expandafter\def\csname claimDBAagemax\endcsname{39}
\expandafter\def\csname claimDBBagecount\endcsname{24}
\expandafter\def\csname claimDBBagemean\endcsname{23.9}
\expandafter\def\csname claimDBBagestd\endcsname{3.2}
\expandafter\def\csname claimDBBagemin\endcsname{18}
\expandafter\def\csname claimDBBagemax\endcsname{30}
\expandafter\def\csname claimDBCagecount\endcsname{24}
\expandafter\def\csname claimDBCagemean\endcsname{24.9}
\expandafter\def\csname claimDBCagestd\endcsname{2.4}
\expandafter\def\csname claimDBCagemin\endcsname{20}
\expandafter\def\csname claimDBCagemax\endcsname{30}
\expandafter\def\csname claimDBAagecount\endcsname{24}
\expandafter\def\csname claimDBAagemean\endcsname{23.4}
\expandafter\def\csname claimDBAagestd\endcsname{4.2}
\expandafter\def\csname claimDBAagemin\endcsname{18}
\expandafter\def\csname claimDBAagemax\endcsname{39}
\expandafter\def\csname claimDBBagecount\endcsname{24}
\expandafter\def\csname claimDBBagemean\endcsname{23.9}
\expandafter\def\csname claimDBBagestd\endcsname{3.2}
\expandafter\def\csname claimDBBagemin\endcsname{18}
\expandafter\def\csname claimDBBagemax\endcsname{30}
\expandafter\def\csname claimDBCagecount\endcsname{24}
\expandafter\def\csname claimDBCagemean\endcsname{24.9}
\expandafter\def\csname claimDBCagestd\endcsname{2.4}
\expandafter\def\csname claimDBCagemin\endcsname{20}
\expandafter\def\csname claimDBCagemax\endcsname{30}
\expandafter\def\csname claimDBAagecount\endcsname{24}
\expandafter\def\csname claimDBAagemean\endcsname{23.4}
\expandafter\def\csname claimDBAagestd\endcsname{4.2}
\expandafter\def\csname claimDBAagemin\endcsname{18}
\expandafter\def\csname claimDBAagemax\endcsname{39}
\expandafter\def\csname claimDBBagecount\endcsname{24}
\expandafter\def\csname claimDBBagemean\endcsname{23.9}
\expandafter\def\csname claimDBBagestd\endcsname{3.2}
\expandafter\def\csname claimDBBagemin\endcsname{18}
\expandafter\def\csname claimDBBagemax\endcsname{30}
\expandafter\def\csname claimDBCagecount\endcsname{24}
\expandafter\def\csname claimDBCagemean\endcsname{24.9}
\expandafter\def\csname claimDBCagestd\endcsname{2.4}
\expandafter\def\csname claimDBCagemin\endcsname{20}
\expandafter\def\csname claimDBCagemax\endcsname{30}
\expandafter\def\csname claimDBAagecount\endcsname{24}
\expandafter\def\csname claimDBAagemean\endcsname{23.4}
\expandafter\def\csname claimDBAagestd\endcsname{4.2}
\expandafter\def\csname claimDBAagemin\endcsname{18}
\expandafter\def\csname claimDBAagemax\endcsname{39}
\expandafter\def\csname claimDBBagecount\endcsname{24}
\expandafter\def\csname claimDBBagemean\endcsname{23.9}
\expandafter\def\csname claimDBBagestd\endcsname{3.2}
\expandafter\def\csname claimDBBagemin\endcsname{18}
\expandafter\def\csname claimDBBagemax\endcsname{30}
\expandafter\def\csname claimDBCagecount\endcsname{24}
\expandafter\def\csname claimDBCagemean\endcsname{24.9}
\expandafter\def\csname claimDBCagestd\endcsname{2.4}
\expandafter\def\csname claimDBCagemin\endcsname{20}
\expandafter\def\csname claimDBCagemax\endcsname{30}
\expandafter\def\csname claimDBAagecount\endcsname{24}
\expandafter\def\csname claimDBAagemean\endcsname{23.4}
\expandafter\def\csname claimDBAagestd\endcsname{4.2}
\expandafter\def\csname claimDBAagemin\endcsname{18}
\expandafter\def\csname claimDBAagemax\endcsname{39}
\expandafter\def\csname claimDBBagecount\endcsname{24}
\expandafter\def\csname claimDBBagemean\endcsname{23.9}
\expandafter\def\csname claimDBBagestd\endcsname{3.2}
\expandafter\def\csname claimDBBagemin\endcsname{18}
\expandafter\def\csname claimDBBagemax\endcsname{30}
\expandafter\def\csname claimDBCagecount\endcsname{24}
\expandafter\def\csname claimDBCagemean\endcsname{24.9}
\expandafter\def\csname claimDBCagestd\endcsname{2.4}
\expandafter\def\csname claimDBCagemin\endcsname{20}
\expandafter\def\csname claimDBCagemax\endcsname{30}
\expandafter\def\csname claimDBAagecount\endcsname{24}
\expandafter\def\csname claimDBAagemean\endcsname{23.4}
\expandafter\def\csname claimDBAagestd\endcsname{4.2}
\expandafter\def\csname claimDBAagemin\endcsname{18}
\expandafter\def\csname claimDBAagemax\endcsname{39}
\expandafter\def\csname claimDBBagecount\endcsname{24}
\expandafter\def\csname claimDBBagemean\endcsname{23.9}
\expandafter\def\csname claimDBBagestd\endcsname{3.2}
\expandafter\def\csname claimDBBagemin\endcsname{18}
\expandafter\def\csname claimDBBagemax\endcsname{30}
\expandafter\def\csname claimDBCagecount\endcsname{24}
\expandafter\def\csname claimDBCagemean\endcsname{24.9}
\expandafter\def\csname claimDBCagestd\endcsname{2.4}
\expandafter\def\csname claimDBCagemin\endcsname{20}
\expandafter\def\csname claimDBCagemax\endcsname{30}
\expandafter\def\csname claimDBAagecount\endcsname{24}
\expandafter\def\csname claimDBAagemean\endcsname{23.4}
\expandafter\def\csname claimDBAagestd\endcsname{4.2}
\expandafter\def\csname claimDBAagemin\endcsname{18}
\expandafter\def\csname claimDBAagemax\endcsname{39}
\expandafter\def\csname claimDBBagecount\endcsname{24}
\expandafter\def\csname claimDBBagemean\endcsname{23.9}
\expandafter\def\csname claimDBBagestd\endcsname{3.2}
\expandafter\def\csname claimDBBagemin\endcsname{18}
\expandafter\def\csname claimDBBagemax\endcsname{30}
\expandafter\def\csname claimDBCagecount\endcsname{24}
\expandafter\def\csname claimDBCagemean\endcsname{24.9}
\expandafter\def\csname claimDBCagestd\endcsname{2.4}
\expandafter\def\csname claimDBCagemin\endcsname{20}
\expandafter\def\csname claimDBCagemax\endcsname{30}

\expandafter\def\csname claimAComfortReviewP\endcsname{= .003}

\expandafter\def\csname claimAComfortReviewW\endcsname{0.310}

\expandafter\def\csname claimAConfidenceReviewP\endcsname{= .015}

\expandafter\def\csname claimAConfidenceReviewW\endcsname{0.231}

\expandafter\def\csname claimAPrefoverallVRPointCloudPct\endcsname{95.8}

\expandafter\def\csname claimBOverallReviewP\endcsname{= .072}

\expandafter\def\csname claimBOverallReviewW\endcsname{0.109}

\expandafter\def\csname claimBPrefoverallFACTRPct\endcsname{4.2}

\expandafter\def\csname claimBPrefoverallKTPct\endcsname{41.7}

\expandafter\def\csname claimBPrefoverallMCPct\endcsname{54.2}

\expandafter\def\csname claimBUnresolvedFACTR\endcsname{20}

\expandafter\def\csname claimBUnresolvedKT\endcsname{10}

\expandafter\def\csname claimBUnresolvedMC\endcsname{23}

\expandafter\def\csname claimCBalanceThreePct\endcsname{54.2}

\expandafter\def\csname claimCPreferredThreePct\endcsname{41.7}

\expandafter\def\csname claimAHKnown\endcsname{631}
\expandafter\def\csname claimAHUnresolved\endcsname{77}
\expandafter\def\csname claimAHImmediate\endcsname{407}
\expandafter\def\csname claimAHContinuation\endcsname{34}
\expandafter\def\csname claimAHRdvrE\endcsname{1.697}
\expandafter\def\csname claimAHRdvrL\endcsname{1.041}
\expandafter\def\csname claimAHRdvrU\endcsname{2.767}
\expandafter\def\csname claimAHRdvrP\endcsname{=.034}
\expandafter\def\csname claimAHRdpcE\endcsname{0.423}
\expandafter\def\csname claimAHRdpcL\endcsname{0.265}
\expandafter\def\csname claimAHRdpcU\endcsname{0.674}
\expandafter\def\csname claimAHRdpcP\endcsname{<.001}
\expandafter\def\csname claimAHRvrpcE\endcsname{0.249}
\expandafter\def\csname claimAHRvrpcL\endcsname{0.154}
\expandafter\def\csname claimAHRvrpcU\endcsname{0.403}
\expandafter\def\csname claimAHRvrpcP\endcsname{<.001}

\title[Supervise, Intervene, Improve]{%
    Supervise, Intervene, Improve:
    Interface Design for Human Oversight of Multiple
    Autonomous Robot Manipulators
}

\author{Enes Ulas Dincer}
\author{Gokay Toga}
\author{Atilla Alp Yavuz}
\author{Alexandra Nick}
\author{Barbara Deml}
\author{Gerhard Neumann}

\renewcommand{\shortauthors}{Dincer et al.}

\authorsaddresses{}

\makeatletter

\renewcommand{\@mkauthors@iii}{%
    \global\setbox\mktitle@bx=\vbox{%
        \unvbox\mktitle@bx
        \hsize=\textwidth

        \begingroup
        \centering
        \normalfont

        {\large
            Enes Ulas Dincer\textsuperscript{1}
            \quad
            Gokay Toga\textsuperscript{1,*}
            \quad
            Atilla Alp Yavuz\textsuperscript{1,*}
            \par

            Alexandra Nick\textsuperscript{2}
            \quad
            Barbara Deml\textsuperscript{2}
            \quad
            Gerhard Neumann\textsuperscript{1,3}
            \par
        }

        \vspace{0.5em}

        {\normalsize
            \textsuperscript{1}%
            Institute for Anthropomatics and Robotics,
            Karlsruhe Institute of Technology, Germany
            \par

            \textsuperscript{2}%
            Institute of Human and Industrial Engineering,
            Karlsruhe Institute of Technology, Germany
            \par

            \textsuperscript{3}%
            FZI Forschungszentrum Informatik,
            Karlsruhe, Germany
            \par
        }

        \vspace{0.4em}

        {\small
            \textsuperscript{*}%
            Equal contribution.
            \par

            Corresponding author:
            \href{mailto:enes.dincer@kit.edu}{%
                \textcolor{medcyan}{enes.dincer@kit.edu}}
            \par
        }

        \endgroup

        \vspace{0.8em}
    }%
}

\makeatother

\hypersetup{
    pdfauthor={
        Enes Ulas Dincer,
        Gokay Toga,
        Atilla Alp Yavuz,
        Alexandra Nick,
        Barbara Deml,
        Gerhard Neumann
    },
    pdftitle={
        Supervise, Intervene, Improve:
        Interface Design for Human Oversight of Multiple
        Autonomous Robot Manipulators
    }
}

\begingroup
  \let\savednewlabel\newlabel
  \renewcommand{\newlabel}[2]{\savednewlabel{supp-#1}{#2}}
\endgroup

\begin{document}


\begin{abstract}

Selective intervention could enable one operator to support multiple
autonomous manipulators while collecting demonstrations for policy
learning. This requires scene understanding, effective corrections,
and timely assistance, yet these requirements are rarely evaluated
together.

We present Supervise--Intervene--Improve, a risk-informed framework
connecting supervision, corrective control, and intervention-data
collection. Three independent studies with 72 participants compare
Desktop-RGB, VR-RGB, and VR-PointCloud supervision; Kinesthetic
Teaching, Motion Controller, and FACTR corrective control; and fleets
of one to nine robots. As implemented, VR-PointCloud supported higher
recovery and shorter corrections than both RGB interfaces.
Kinesthetic Teaching achieved higher recovery than Motion Controller
in the primary analysis, qualified by preparation costs and
sensitivity checks. Larger fleets reduced coverage and delayed
assistance; throughput increased descriptively without a detectable
primary omnibus effect. Policies fine-tuned with intervention data
achieved higher success rates than the base policies on both
manipulation tasks. Together, these findings connect effective
supervision and timely corrective assistance with subsequent policy
improvement, providing a path toward closing the
Supervise--Intervene--Improve loop.
Project website: \projectwebsite.

\end{abstract}





\begin{teaserfigure}
    \centering
    \includegraphics[width=\textwidth]{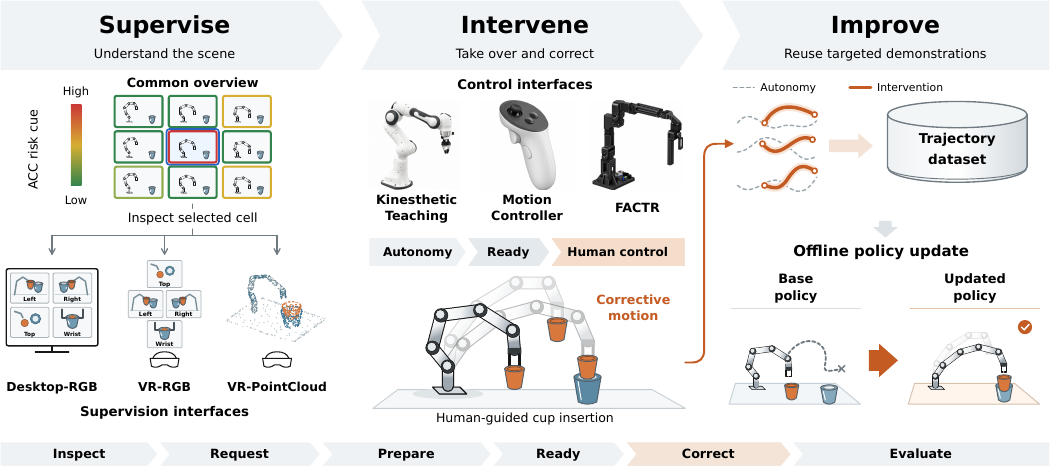}
    \caption{
        Selective-intervention workflow.
        Operators inspect a cell (blue selection outline) using
        one of three supervision interfaces; green-to-red borders
        show ACC risk (vertical scale).
        An intervention request pauses only that cell for controller
        preparation. Human control begins after Ready, while other
        unpaused cells continue autonomously.
        Ghosted robot poses illustrate human-guided cup insertion.
        Orange intervention segments are retained for offline policy
        updating. All imagery and trajectories are illustrative.
    }
    \label{fig:workflow}
    \Description{
        Overview of the Supervise--Intervene--Improve framework,
        including supervision interfaces, corrective control,
        and offline policy improvement.
    }
\end{teaserfigure}

\maketitle


\section{Introduction}
Learned manipulation policies can perform complex behaviors, yet unfamiliar configurations, imperfect grasps, and contact deviations can move them beyond their training experience. Selective intervention lets autonomy handle routine execution while a person temporarily takes control when assistance is needed. These corrections can also provide targeted demonstrations for subsequent policy learning~\cite{kelly2019hgdagger,hoque2022thrifty,liu2023robot}.

For one operator to support multiple manipulators, the interface must enable rapid scene understanding and effective correction while other robots continue operating~\cite{ojer2025supervision,nick2025framework}. Unlike local demonstration collection, remote supervision mediates the operator's view of the scene. Point-cloud telepresence may support spatial understanding~\cite{dincer2026multiview}, but choosing a representation also requires evidence about correction outcomes, workload, and operator preference. Concurrent demand adds a separate constraint: effective corrections cannot benefit robots that never receive assistance. The learning value of recorded corrections introduces a further objective beyond deployment-time success.

We present \emph{Supervise--Intervene--Improve} (Fig.~\ref{fig:workflow}), a framework connecting supervision, selective correction, and offline learning. Simulated manipulators execute fixed Action Chunking Transformer (ACT) policies~\cite{zhao2023act}. Simulation provides controlled, repeatable interface comparisons. A common Action Chunking Consistency (ACC) cue indicates disagreement among overlapping action predictions~\cite{seligmann2026vlafail}; operators decide which cell to inspect and when to intervene.

Three independent within-subjects studies involve 72 participants, 24 per study. Supervision compares Desktop-RGB, VR-RGB, and VR-PointCloud with Kinesthetic Teaching (KT) fixed. Control compares KT, Motion Controller (MC), and FACTR with VR-PointCloud fixed. Prior work motivates this shared configuration~\cite{tykal2016incrementally,li2025train,dincer2026multiview}. Fleet varies active robots from one to nine under VR-PointCloud and KT. An offline development comparison then examines autonomous success after fine-tuning with corrections from each controller.

We ask: \textbf{RQ1}, how do the supervision interfaces affect recovery, spatial understanding, and workload? \textbf{RQ2}, how does corrective control affect recovery, efficiency, and experience? \textbf{RQ3}, how does fleet size affect throughput, coverage, and response time? \textbf{RQ4}, how does correction-interface data relate to subsequent policy success? Our contributions are an integrated intervention-and-recording framework, empirical interface comparisons, an evaluation of access to assistance under concurrent demand, and a matched-frame policy-development comparison.

\section{Related Work}
\subsection{Multi-Robot Supervision and Selective Intervention}
Multi-robot supervision requires allocating attention among simultaneous autonomous processes. Fan-out and neglect tolerance characterize the relation between autonomous operation and human servicing demands~\cite{olsen2004fanout}, while surveys describe how task structure and autonomy shape this interaction~\cite{lewis2013multi,dahiya2022survey}. Mixed-initiative control and coordinated shared autonomy address transitions in authority and the scheduling of human assistance~\cite{chiou2021mixed,hagenow2023coordinated}. Our Fleet Study separates access to assistance from correction effectiveness.

\subsection{Interfaces for Supervision and Corrective Control}
Desktop, VR, and shared-control interfaces provide different ways to inspect and manipulate robot scenes~\cite{whitney2017comparing,rosen2023vr,xu2022shared}. Open-TeleVision, OPEN TEACH, and IRIS support immersive robot interaction and data collection~\cite{cheng2024opentelevision,iyer2024openteach,iris2025}. 
A comparative telepresence study found point-cloud visualization to outperform the tested RGB-stream and Open-TeleVision configurations~\cite{dincer2026multiview}. We compare matched RGB views across desktop/VR with an inspectable point cloud, varying configuration rather than isolating display modality.

Physical guidance enables kinesthetic teaching~\cite{tykal2016incrementally,ajaykumar2023curricula}, while GELLO~\cite{wu2023gello} and FACTR~\cite{liu2025factr} provide articulated leader devices for robot control and data collection. Comparative studies examine usability and demonstration quality~\cite{jiang2024comprehensive,li2025train}. Li et al.~\cite{li2025train} found advantages of kinesthetic demonstrations for tasks without strong contact forces, but users preferred teleoperation for large-scale collection because of physical effort and replay time. We examine these devices during brief corrections around autonomous execution, explicitly separating controller preparation from active correction. 

\subsection{Learning from Intervention}
DAgger addresses the distribution shift between demonstrated and policy-visited states~\cite{ross2011dagger}. Human-gated and risk-aware approaches reduce expert involvement by selecting when assistance is provided~\cite{kelly2019hgdagger,hoque2022thrifty}. Human-in-the-loop imitation learning and deployment-time learning systems incorporate corrective experience into subsequent policy updates~\cite{mandlekar2020human,liu2023robot,wang2026learningdeployingfleetscalereinforcement}. Physical corrections can also communicate desired behavior or objectives~\cite{losey2022physical,mehta2022unified}. We use an ACT policy~\cite{zhao2023act} and a fixed ACC cue~\cite{seligmann2026vlafail}; we do not propose a new failure detector. Our human studies connect access to assistance with correction quality. The offline comparison in Section~\ref{sec:learning} holds correction-frame budgets constant across control interfaces; it does not isolate targeted corrections from equal amounts of additional autonomous experience. 

\section{Experimental Setup}
\label{sec:system}
One operator supervises simulated Franka Panda cells in MuJoCo, with a 1-ms physics timestep and fixed pretrained ACT policies running at 10~Hz~\cite{zhao2023act}. Simulation enables repeatable comparisons of interfaces, fleet sizes, and scene difficulty; physical devices provide corrective input.

\subsection{Tasks and Success Detection}
\begin{figure}[!t]
\centering\includegraphics[width=\columnwidth]{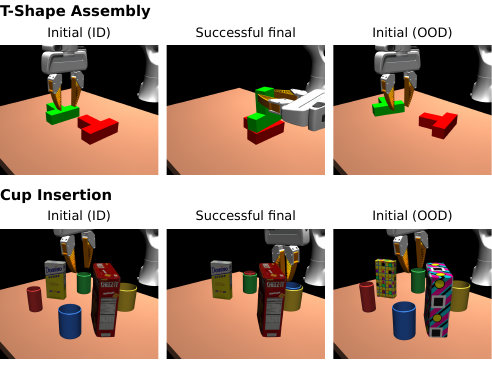}
\caption{Manipulation tasks and example evaluation states. Rows show T-Shape Assembly and Cup Insertion. Columns show an in-distribution initial state, a successful final state, and an out-of-distribution initial state.}
\Description{Two rows of simulation images show T-Shape Assembly and Cup Insertion. Columns show initial in-distribution, successful final, and initial out-of-distribution states. Cup scenes show the arrangement of cups around occluding objects, including changed obstacle appearance in the OOD example.}
\label{fig:tasks}
\end{figure}

Both tasks require grasping and precise placement (Fig.~\ref{fig:tasks}). T-Shape Assembly requires placing a T-shaped block upright on its base, emphasizing orientation and contact alignment. Cup Insertion requires inserting red into green and blue into yellow cups around obstacles, emphasizing depth judgment under occlusion.

Simulator-state detectors check T-Shape placement, alignment, contact, and gripper release, or both cup insertions, alignment, contact, and upright cups and obstacles. These completion checks differ from the ACC assistance cue; thresholds appear in Supplementary Section~\ref*{supp-sec:harmonized}.

\subsection{Nominal and Challenging Scenarios}
Nominal randomized scenes and deliberately altered scenes provide routine and challenging execution. In-distribution (ID) and out-of-distribution (OOD) identify scenario banks; either can succeed autonomously or require correction.

The author-reported ID scene bounds for Supervision and Control are 5~cm per horizontal axis and $15^\circ$ for block/box yaw; cup yaw is unchanged. OOD T-Shape scenes alter both blocks' positions and headings. OOD Cup scenes change cup heights and exchange box textures while retaining nominal placement randomization. Object-specific ranges and their implementation provenance appear in Supplementary Section~\ref*{supp-sec:harmonized}.

\subsection{Interfaces and Intervention Workflow}
\begin{figure}[!t]
\centering\includegraphics[width=\columnwidth]{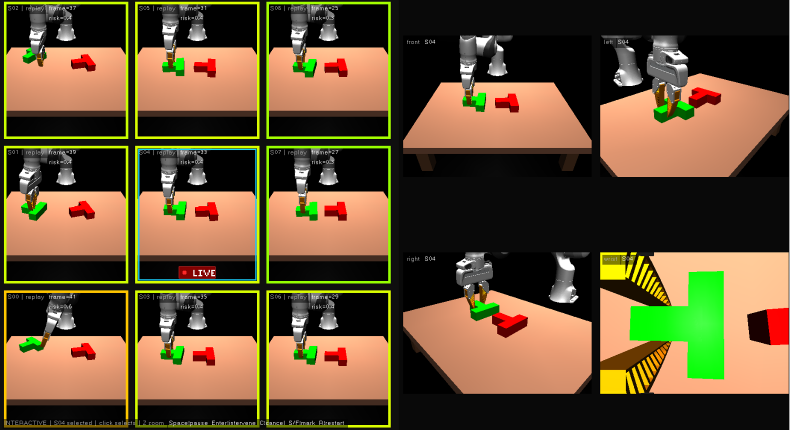}
\caption{Desktop-RGB operator view during T-Shape Assembly. The left panel shows nine concurrent cells with ACC risk cues along their borders. The right panel shows four enlarged views of the selected cell. Inspection leaves autonomy running until the operator requests intervention.}
\Description{Desktop-RGB displays nine robot cells with peripheral ACC risk cues alongside enlarged camera views of the selected cell.}
\label{fig:acc_cue}
\end{figure}

A shared overview displays all cells with a green-to-red Action Chunking Consistency (ACC) cue indicating disagreement among overlapping policy predictions~\cite{seligmann2026vlafail} (Fig.~\ref{fig:acc_cue}). Operators decide which cell to inspect and when to intervene.

\begin{figure}[!t]
\centering\includegraphics[width=\columnwidth]{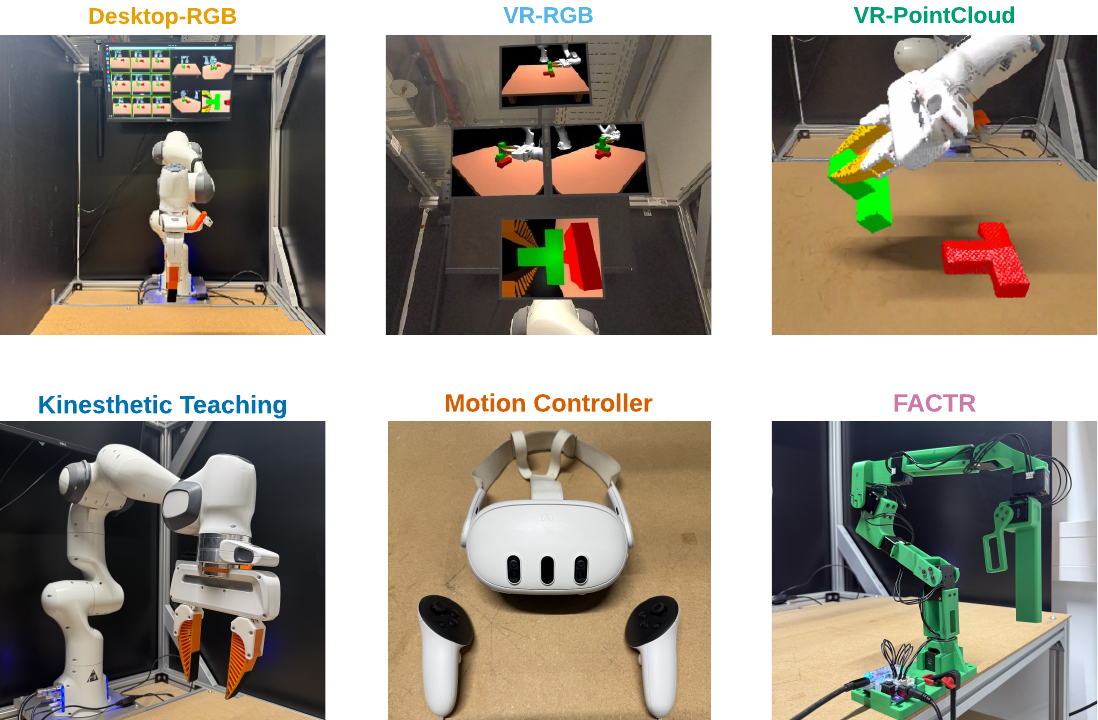}
\caption{Supervision and corrective-control interfaces. Top row, left to right: Desktop-RGB, VR-RGB, and VR-PointCloud, illustrated during T-Shape Assembly. Bottom row: the physical Panda used for Kinesthetic Teaching, the Meta Quest headset and controllers used for Motion Controller interaction, and the FACTR articulated leader.}
\Description{Six separate panels show Desktop-RGB, VR-RGB, VR-PointCloud, Kinesthetic Teaching, Motion Controller, and FACTR. The RGB interfaces show camera imagery and cell overviews. Physical guidance controls KT and FACTR. Relative tracked motion controls MC.}
\label{fig:interfaces}
\end{figure}

Desktop-RGB presents four enlarged camera views of the selected cell, with post-study rendering measured at approximately 60~fps. VR-RGB presents wrist, right, and left camera panels alongside an overview in a Meta Quest~3; post-study measurements showed stream reception at approximately 60~Hz. VR-PointCloud fuses three depth-camera views, published at approximately 30~Hz per camera, into geometry registered to the workspace (Fig.~\ref{fig:interfaces}). All share the intervention workflow; VR passthrough keeps physical devices visible.

Kinesthetic Teaching (KT) aligns a physical Panda to the selected simulated robot before gravity-compensated guidance. FACTR similarly aligns an articulated leader~\cite{liu2025factr}. Motion Controller (MC) maps tracked translation and rotation to relative end-effector motion, with buttons controlling the gripper. Physical alignment contributes to preparation time.

Inspection leaves autonomy running. An intervention request pauses the selected cell for preparation and correction; other unpaused cells continue autonomously. Only one cell receives human control at a time. A terminal outcome ends the episode; otherwise autonomy may resume. Active corrections are retained for offline learning.

\begin{table*}[t]
\centering\small
\caption{Independent within-subjects study designs ($n=24$ each). Supervision and Control include both tasks. Their primary objective estimates give both tasks equal weight.}
\label{tab:design}
\begin{tabular}{@{}lp{.37\textwidth}p{.43\textwidth}@{}}\toprule
Study & Varied factor & Fixed configuration\\\midrule
Supervision & Desktop-RGB, VR-RGB, VR-PointCloud & KT, nine cells, both tasks\\
Control & KT, MC, FACTR & VR-PointCloud, nine cells, both tasks\\
Fleet & F1, F3, F6, F9 & KT, VR-PointCloud, T-Shape Assembly\\\bottomrule
\end{tabular}
\end{table*}

\section{User Studies}
\label{sec:methods}
\subsection{Design and Participants}
Each independent cohort of 24 participants experienced all conditions of one study (72 total; Table~\ref{tab:design}). Participants were recruited through university advertisements and campus flyers, provided written informed consent, and were offered EUR~15 or study credit for approximately 90-min sessions.
All studies received institutional ethics approval (details withheld for anonymous review).

\subsection{Counterbalancing and Procedure}
Participants received a briefing, completed comprehension checks on the ACC cue, robot states, takeover, release, and safety, and practiced until completing at least one successful intervention. Each study prescribed 30~min of measured interaction. Supervision and Control allocated two nominal five-minute task blocks per interface; recorded blocks could run longer. Fleet allocated 7.5~min to each of four fleet sizes. Questionnaires followed each condition, with comparative ratings at the end. Briefing, practice, questionnaires, and breaks were outside task blocks.

Each of the six interface orders occurred four times per Supervision/Control cohort. Twelve participants performed each task first. Task order was associated with interface-order group. Fleet used all 24 condition-order permutations once. F1, F3, F6, and F9 denote the number of active cells. Further procedural details appear in Supplementary Sections~\ref*{supp-sec:participants} and~\ref*{supp-sec:procedure_software}.

Supervision and Control operated nine cells concurrently and introduced OOD scenes to maintain two to three challenging cases. Fleet targeted 0.4 scheduled incidents per robot-minute. Scheduling, scene activation, and the onset of assistance need are distinct events (Supplementary Section~\ref*{supp-sec:harmonized}).

\subsection{Outcomes and Eligibility}
In Supervision and Control, \emph{recovery} is task success after release or during autonomous continuation in the same cell and episode. A terminal failure or another request before success ends the attempt unsuccessfully; outcomes unestablished at observation end remain unresolved. This endpoint was harmonized retrospectively (Supplementary Section~\ref*{supp-sec:harmonized}).

Preparation delay runs from intervention request to \textsc{Ready}, which marks preparation completion. The logged human-control-start event begins active correction, which ends at release. Total intervention time runs from request to release and includes any Ready-to-start interval. These timings exclude pre-request inspection and response time.

Fleet \emph{coverage} is the proportion of effective needs reaching human-control start. \emph{Response delay} runs from need onset to control start among assisted needs. Effective needs use uncancelled online $T_{\mathrm{need}}$ annotations for a cell/episode; those unserved at observation end remain uncovered. Timing uses observed need onset, not scheduled incident time.

\emph{Useful intervention throughput} counts tasks completed at the first valid post-release check per minute of condition time. It therefore measures immediate completion, whereas Supervision/Control recovery also includes later autonomous completion.

A review-requested Supervision/Control rate analysis counts successful recovery outcomes per recorded block wall-clock minute, including startup, shutdown, and continued execution before the validated cutoff; practice is excluded. This denominator is not an exact ten-minute interface clock or pure policy-execution time (Supplementary Section~\ref*{supp-sec:review_rates}).

Agreement items use seven-point scales. Interface rankings and Fleet forced-choice preferences are analyzed separately from objective performance. All six NASA-TLX dimensions~\cite{hart1988nasa} use a 0--20 scale. Higher Performance ratings indicate better performance, from Failure (0) to Perfect (20). Higher ratings on the other five dimensions indicate greater workload. No weighted composite is used.

Attempts lasting 1.5~s or less are excluded to reduce the influence of brief accidental activations. After all attempt exclusions, Supervision retained 708 of 740 requests and Control retained 910 of 972. The recovery models use 631 and 857 known outcomes, respectively, with 77 and 53 unresolved outcomes left missing. All 24 participants in each cohort contribute data. Fleet analyses use \nval{CBlocks} eligible full blocks. Detailed exclusions, outcome-specific denominators, and sensitivity analyses appear in Supplementary Sections~\ref*{supp-sec:analysis} and~\ref*{supp-sec:harmonized}.

\begin{figure*}[!t]
\centering\includegraphics[width=.95\textwidth]{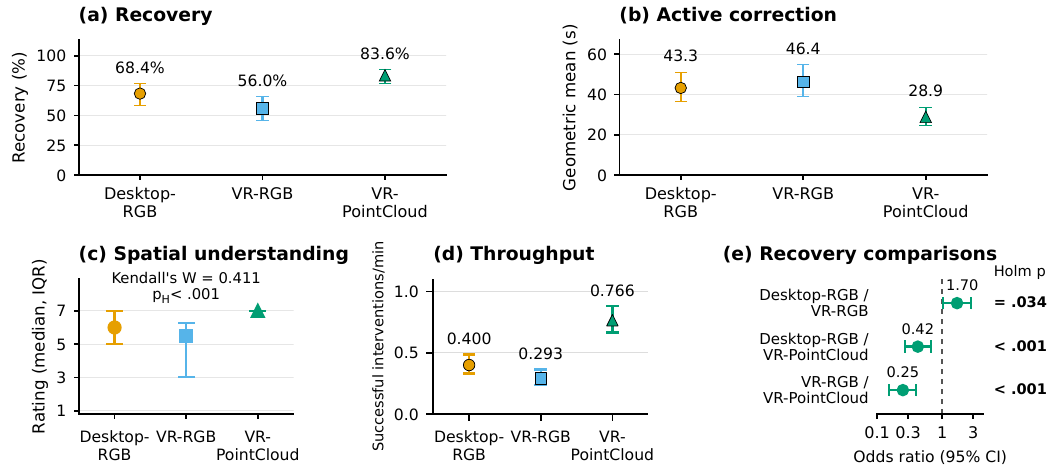}
\caption{Supervision ($n=\nval{AN}$; 708 retained attempts, 631 known recovery outcomes). (a,b) recovery and active-correction time; (c) spatial-understanding median/IQR; (d) successful interventions per recorded block minute; (e) recovery ORs. Model estimates use equal task weights and 95\% CIs. Filled contrast points indicate $p_H<.05$. Higher recovery, ratings, and throughput are favorable. Definitions and rate exposure: Supplementary Sections~\ref*{supp-sec:harmonized} and~\ref*{supp-sec:review_rates}.}
\Description{Five panels show recovery, correction time, spatial ratings, successful interventions per recorded block minute, and recovery contrasts.}
\label{fig:supervision}
\end{figure*}

\subsection{Statistical Analysis}
Studies are analyzed separately using Python and R. Supervision/Control objective models adjust for condition, task, and condition order. Task order was associated with interface-order group and was not separately modeled. The recovery analysis uses logistic mixed models with condition-by-task interactions and participant/scenario random intercepts. Marginal estimates weight tasks equally, regardless of attempt counts. Positive times use log-time Gaussian models, reported as adjusted geometric means and time ratios. Counts use exposure-offset Poisson models. The review-requested Supervision/Control rate models use log recorded block minutes as offset and Holm correction within each study. Fleet models account for condition position and participant dependence. Censored response timing additionally uses participant-clustered Cox inference.

Ordinal ratings and rankings use Friedman tests, Kendall's $W$, and paired Wilcoxon follow-ups; NASA-TLX uses participant-intercept Gaussian models. We report 95\% CIs and Holm-adjusted $p_H$, correcting objective pairs within outcome, TLX pairs across dimensions, and ordinal/ranking families separately. Task interactions, personalization, and concurrency associations are exploratory. Omnibus tests do not identify pairs, and non-significance does not establish equivalence. Supplementary Sections~\ref*{supp-sec:analysis}, \ref*{supp-sec:accounting}, and~\ref*{supp-sec:procedure_software} provide specifications, diagnostics, and full inference.

\section{User-Study Results}
\label{sec:results}
\begin{figure*}[!t]
\centering\includegraphics[width=.95\textwidth]{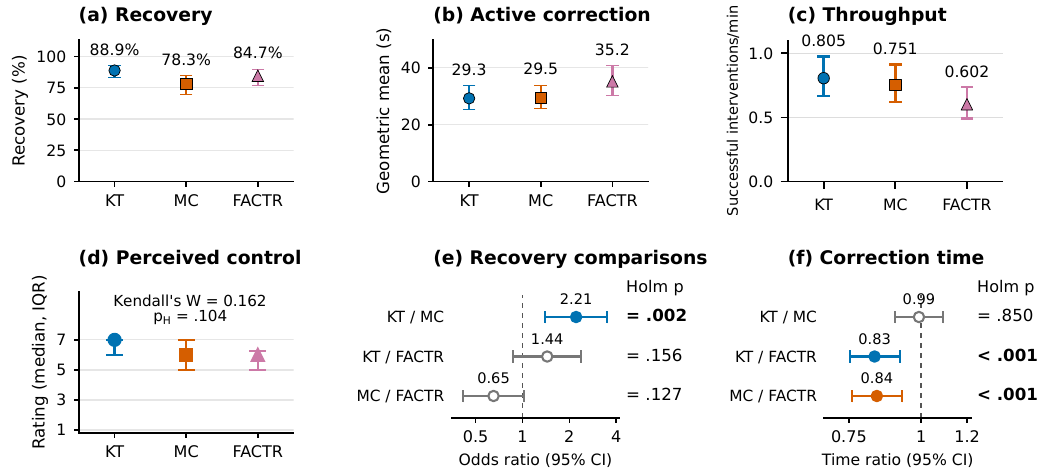}
\caption{Control ($n=\nval{BN}$; \nval{BRetained} attempts, \nval{BKnown} known recovery outcomes). (a,b) recovery and active-correction time; (c) successful interventions per recorded block minute; (d) perceived-control median/IQR; (e,f) recovery ORs and time ratios. Objective estimates use equal task weights and 95\% CIs; filled contrast points indicate $p_H<.05$. Higher recovery, throughput, and ratings and shorter correction times are favorable.}
\Description{Six panels distinguish recovery, active correction, successful interventions per recorded block minute, perceived control, recovery contrasts, and correction-time contrasts.}
\label{fig:control}
\end{figure*}

\begin{figure*}[!t]
\centering\includegraphics[width=.95\textwidth]{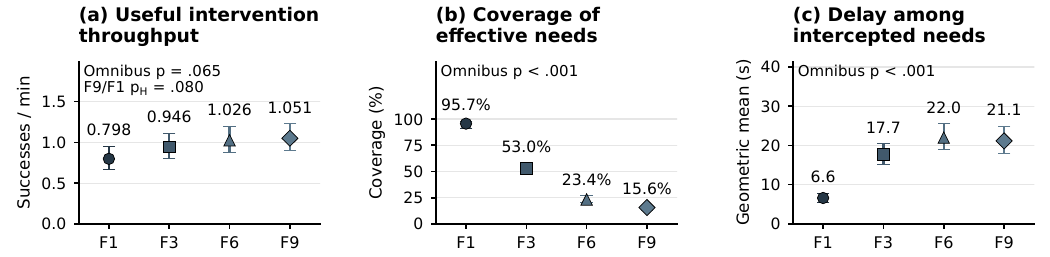}
\caption{Fleet Study ($n=\nval{CN}$, \nval{CBlocks} primary blocks): model estimates and 95\% CIs with omnibus tests. (a) Useful successes/minute: Poisson model. (b) Coverage of \nval{CNeeds} needs: logistic model. (c) Delay among \nval{CResponded} interceptions: log-time model. Models retain position/participant dependence. Higher throughput/coverage and shorter delay are favorable. F9/F1 throughput remains inconclusive after Holm correction.}
\Description{Fleet panels print omnibus p-values alongside estimates: modest descriptive throughput growth, lower coverage, and longer delays. The throughput panel also displays the non-significant Holm-adjusted F9/F1 comparison.}
\label{fig:fleet}
\end{figure*}

\begin{figure*}[!t]
\centering\includegraphics[width=.95\textwidth]{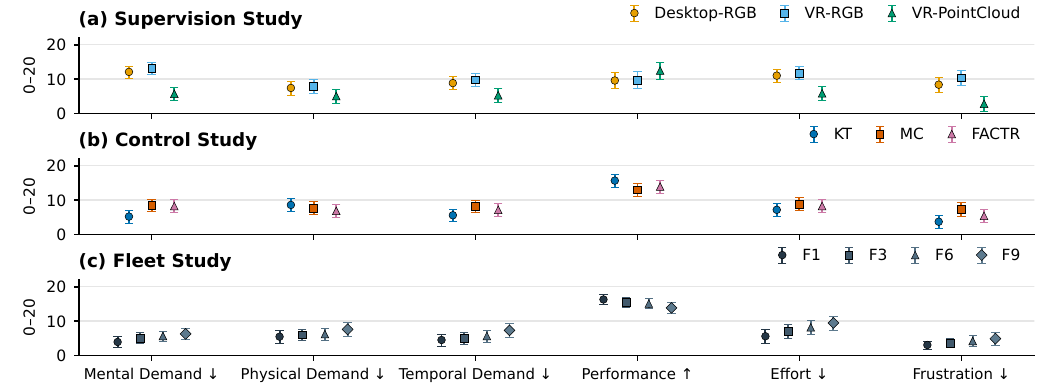}
\caption{NASA-TLX ($n=24$ per independent cohort): Gaussian mixed-model estimates and 95\% CIs, 0--20. Favorable direction: $\uparrow$ higher, $\downarrow$ lower. Performance: 0=Failure, 20=Perfect; other dimensions increase with workload. Within-study Holm correction covers pairwise condition comparisons across all six dimensions (Supplementary Tables~\ref*{supp-tab:pairwise_A}--\ref*{supp-tab:pairwise_C}).}
\Description{Three study rows show Mental Demand, Physical Demand, Temporal Demand, Performance, Effort and Frustration on a common 0-to-20 scale, with separate condition markers and confidence intervals. An upward arrow marks higher-is-better Performance; downward arrows mark lower-is-better demand, effort and frustration.}
\label{fig:workload}
\end{figure*}

\begin{figure*}[!t]
\centering\includegraphics[width=.95\textwidth]{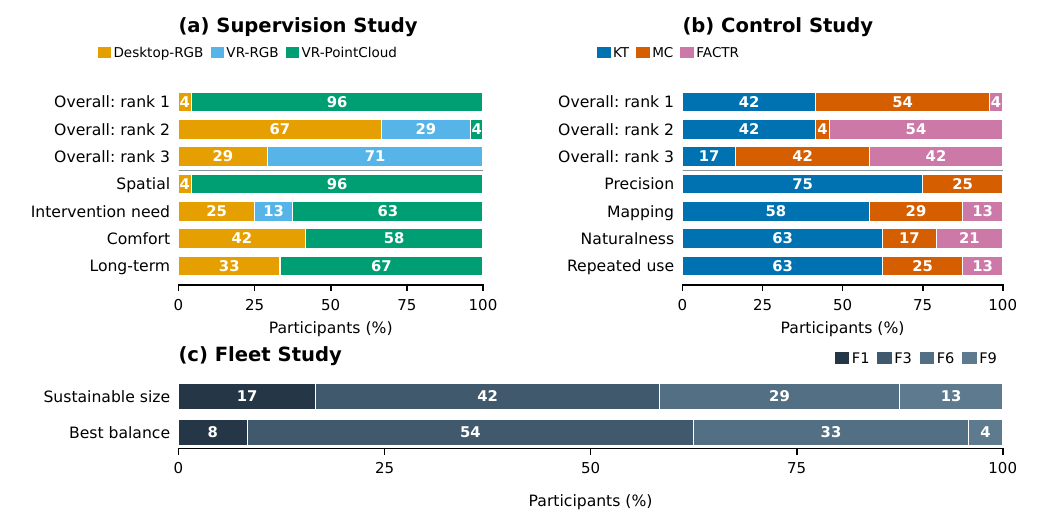}
\caption{Interface rankings and supervision preferences. Each question includes 24 respondents from its respective independent cohort. (a,b) Overall ranking distributions and the interface ranked first for each criterion. Rank 1 denotes the most preferred interface. (c) Fleet-size choices for sustainable supervision and best overall balance.}

\Description{Horizontal stacked bars distinguish overall ranks one through three, first-ranked conditions for four criteria, and Fleet sustainable-size and best-balance choices. Every row contains 24 responses.}
\label{fig:preferences}
\end{figure*}

Figures~\ref{fig:supervision}--\ref{fig:preferences} report separate outcomes; Supplementary Table~\ref*{supp-tab:headline} collects selected contrasts.

\subsection{Supervision Study}
\paragraph{Correction outcomes and duration.}
Estimated recovery was highest with VR-PointCloud (83.6\%), followed by Desktop-RGB (68.4\%) and VR-RGB (56.0\%). All three pairwise contrasts were significant after Holm correction (Fig.~\ref{fig:supervision}a,e; Supplementary Table~\ref*{supp-tab:headline}). VR-PointCloud also enabled shorter active corrections (28.9~s) than Desktop-RGB (43.3~s) and VR-RGB (46.4~s). Both timing differences survived correction; the difference between the RGB interfaces was inconclusive (Fig.~\ref{fig:supervision}b; Supplementary Table~\ref*{supp-tab:pairwise_A}).

\paragraph{Successful interventions per minute.} The review-requested rate analysis estimated 0.400 for Desktop-RGB, 0.293 for VR-RGB, and 0.766 for VR-PointCloud; all three contrasts survived Holm correction (Fig.~\ref{fig:supervision}d; Supplementary Section~\ref*{supp-sec:review_rates}).

\paragraph{Spatial understanding.} Ratings differed across representations ($W=\nval{ASpatialW}$, $p_H\nval{ASpatialP}$), with the highest descriptive ratings for VR-PointCloud. Corrected omnibus tests also detected differences in pose judgment, correction-sufficiency confidence, and visual comfort, but not attention identification, situation awareness, or risk-cue usefulness (Supplementary Table~\ref*{supp-tab:omnibus_A}). Omnibus tests do not identify specific pairs, and these ratings do not measure missed or unnecessary interventions.

\subsection{Control Study}
\paragraph{Correction outcomes and efficiency.}
Estimated recovery was 88.9\% for KT, 78.3\% for MC, and 84.7\% for FACTR (Fig.~\ref{fig:control}). KT exceeded MC; neither FACTR recovery contrast survived correction. KT and MC corrected faster than FACTR, without a detectable KT/MC difference (Supplementary Table~\ref*{supp-tab:headline}; Supplementary Table~\ref*{supp-tab:pairwise_B}).

MC's near-zero request-to-Ready interval reflects software setup; it excludes pre-request response and any Ready-to-control-start delay. KT prepared faster than FACTR (\pair{ratio}{BPktf}), while KT's total intervention time exceeded MC's (\pair{ratio}{BTotal}). 

Successful-intervention rates were 0.805/min for KT, 0.751/min for MC, and 0.602/min for FACTR (Fig.~\ref{fig:control}c). KT and MC exceeded FACTR ($p_H=.007$ and $.045$); KT--MC was inconclusive ($p_H=.438$; Supplementary Section~\ref*{supp-sec:review_rates}).

\paragraph{Perceived control and precision.}
Corrected Friedman tests detected differences in mapping ($W=\nval{BMappingW}$, $p_H\nval{BMappingP}$) and precision ($W=\nval{BPrecisionW}$, $p_H\nval{BPrecisionP}$), but not perceived control ($W=\nval{BControlW}$, $p_H\nval{BControlP}$). Follow-ups appear in Supplementary Table~\ref*{supp-tab:pairwise_B}.

\paragraph{Sensitivity checks.}
KT--MC favored KT in the primary analysis, but weakened below the corrected significance threshold in participant-summary ($p_H=.055$) and short-attempt ($p_H=.066$) checks. Both remained directionally consistent, indicating sensitivity to analysis choices rather than evidence of equivalence. Timing diagnostics and the separate three-controller omnibus analysis appear in Supplementary Sections~\ref*{supp-sec:analysis} and~\ref*{supp-sec:harmonized}.

\subsection{Fleet Study}
\paragraph{Throughput and coverage.}
Throughput rose descriptively, with similar F6/F9 estimates (Fig.~\ref{fig:fleet}), but the omnibus test was inconclusive ($\chi^2(3)=\nval{COThroughX}$, $p\nval{COThroughP}$). F9/F1 also fails Holm correction (Supplementary Table~\ref*{supp-tab:headline}); the apparent plateau is descriptive.

Coverage decreased across fleet sizes ($\chi^2(3)=\nval{COCoverageX}$, $p\nval{COCoverageP}$). All pairwise contrasts survived correction, including F3/F1 (\pair{OR}{CCov31}) and F9/F6 (\pair{OR}{CCov96}). This deterioration begins between F1 and F3.

\paragraph{Delay and correction outcomes.}
Among intercepted needs, F3/F1 need-to-control delay had \pair{ratio}{CDelay31}; F6 and F9 also exceeded F1, while comparisons among larger configurations were inconclusive after correction. The censored timing analysis also detected a fleet effect, with a borderline fleet-term proportional-hazards diagnostic (Supplementary Section~\ref*{supp-sec:analysis}).

Active-correction duration did not differ detectably ($\chi^2(3)=\nval{COActiveX}$, $p\nval{COActiveP}$).  This does not establish equal correction times or describe needs that never reached control. Additional post-release outcome diagnostics appear in the Supplementary Material.

\subsection{Workload and Preferences}
Figures~\ref{fig:workload} and~\ref{fig:preferences} separate workload from rankings and preferences ($n=24$ per question/cohort). In Supervision, VR-PointCloud had lower Mental Demand, Physical Demand, Temporal Demand, Effort, and Frustration than both RGB conditions in corrected pairwise tests; no Performance pair survived correction (Supplementary Table~\ref*{supp-tab:pairwise_A}). VR-PointCloud received \nval{APrefoverallVRPointCloudPct}\% of overall first ranks.

In Control Study, KT reduced Mental Demand relative to MC and FACTR, and Frustration relative to MC (Supplementary Table~\ref*{supp-tab:pairwise_B}). No other TLX pair survived correction, including Performance. Overall first ranks were KT \nval{BPrefoverallKTPct}\%, MC \nval{BPrefoverallMCPct}\%, and FACTR \nval{BPrefoverallFACTRPct}\%. KT led first ranks for precision, mapping, naturalness, and repeated use (Fig.~\ref{fig:preferences}). Complete overall rankings were inconclusive ($W=\nval{BOverallReviewW}$, $p_H\nval{BOverallReviewP}$); first-rank shares are descriptive.
Fleet F9 exceeded F1 in Effort (\pair{difference}{CEffort}) and Temporal Demand (\pair{difference}{CTemporal}). F3 was most often preferred for sustainable supervision (\nval{CPreferredThreePct}\%) and overall balance (\nval{CBalanceThreePct}\%).

\begin{figure*}[!t]
\centering\includegraphics[width=.98\textwidth]{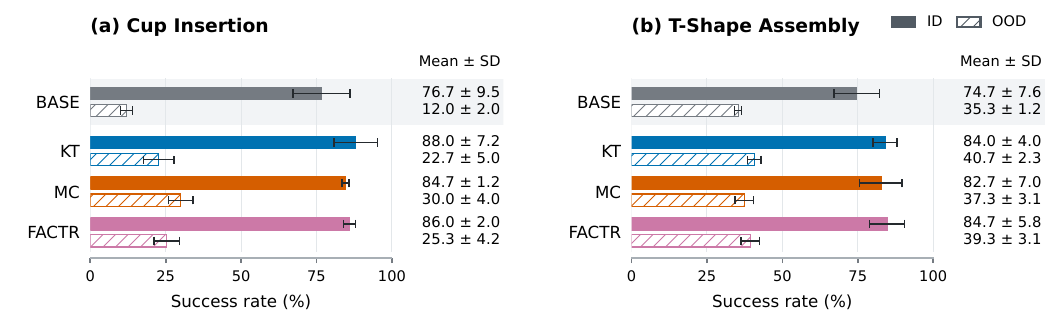}
\caption{Policy success: (a) Cup Insertion; (b) T-Shape Assembly. Mean $\pm$ sample SD across three evaluation seeds (BASE) or training seeds 0--2 (fine-tuned), 50 trials per seed/split. Evaluation settings appear in Supplementary Section~\ref*{supp-sec:learning_slots}. SD is not a confidence interval.}
\Description{Two panels show Cup Insertion and T-Shape Assembly ID and OOD success for BASE, KT, MC, and FACTR corrections.}
\label{fig:learning}
\end{figure*}

\section{Learning from Selective Interventions}
\label{sec:learning}
We fine-tuned policies using Control-study corrections collected under VR-PointCloud: 6,677 OOD frames per interface, sampled at 90\% base / 10\% correction data for 5,000 updates. Figure~\ref{fig:learning} reports training seeds 0--2 for both tasks. Supplementary Section~\ref*{supp-sec:learning_slots} documents the protocol and numerical provenance. Selection and reporting reuse validation scores.

Cup Insertion used ACT (Fig.~\ref{fig:learning}a). KT had the highest ID mean ($88.0\pm7.2\%$); MC had the highest OOD mean ($30.0\pm4.0\%$).

T-Shape used a Diffusion policy~\cite{chi2023diffusionpolicy} with an 80-s limit (Fig.~\ref{fig:learning}b). FACTR had the highest ID mean ($84.7\pm5.8\%$); KT had the highest OOD mean ($40.7\pm2.3\%$, versus BASE's $35.3\pm1.2\%$). Rankings are descriptive.

\section{Discussion}
VR-PointCloud improved task-averaged recovery, correction time, and five workload dimensions, extending point-cloud telepresence research~\cite{dincer2026multiview} to selective correction. Exploratory analyses by task showed higher recovery with VR-PointCloud than with both RGB interfaces for Cup Insertion. The T-Shape Assembly comparisons did not reach the corrected significance threshold (Supplementary Section~\ref*{supp-sec:supervision_task_followup}). These results compare implemented interfaces; geometry, immersion, camera configuration, and temporal fidelity were not isolated (Supplementary Section~\ref*{supp-sec:system_performance}). Selected-attempt outcomes do not establish better failure detection.

KT favored recovery over MC in the primary model, consistent with physical guidance of virtual robots~\cite{jiang2024comprehensive}, but sensitivity checks were inconclusive and alignment increased total intervention time. Successful-intervention throughput did not differ detectably from MC. 

Supervision outcomes and preference favored VR-PointCloud. For Control, KT reduced Mental Demand and Frustration relative to MC and led criterion-specific first ranks, while MC led overall first ranks. This distinction accords with prior work separating kinesthetic intuitiveness from teleoperation preference~\cite{li2025train}; the causal role of preparation overhead remains untested.

Larger fleets reduced coverage and delayed assistance, consistent with supervisory-control and fan-out accounts~\cite{cummings2008controllerCapacity,chen2011supervision,olsen2004fanout,reyBecerra2026robotWorkforce}. Useful corrections can coexist with unmet demand. The F1--F3 coverage decline is not a universal capacity threshold: fleet size changes visual burden and total demand. Larger-fleet preference likewise does not establish overconfidence because predicted coverage was not measured.

Interventions provide demonstrations for policy learning. In the reported development evaluations, intervention fine-tuning yielded higher success than the base policies on both tasks (Fig.~\ref{fig:learning}). Interface rankings varied by task and ID/OOD condition; episode composition and demonstration selection limit attribution to the collection interface. These findings connect corrective assistance with policy improvement, supporting evaluation of interventions through both recovery and learning outcomes.

\section{Limitations}
Our findings reflect two simulated manipulation tasks and the interfaces as implemented. Studies with physical robots, more varied tasks, and longer sessions would help assess broader applicability. Separate participant cohorts support within-study comparisons but do not establish interactions between supervision and control. The findings apply to the tested interface configurations and assistance demands; their applicability to other supervision settings remains to be established.

\section{Conclusion}
Supervise--Intervene--Improve connects human oversight with learning from corrective intervention. Across three studies with 72 participants, VR-PointCloud supported higher recovery and shorter corrections, while corrective-control interfaces offered different trade-offs between recovery, preparation, and preference. Increasing concurrent demand reduced access to assistance, showing why correction quality alone cannot characterize effective oversight. Fine-tuning with recorded interventions yielded higher observed policy success on both tasks in development evaluations. Together, these findings motivate interfaces that support scene understanding, effective correction, and timely assistance, while retaining corrections as demonstrations for subsequent policy improvement. This connects assistance during deployment with learning toward more capable autonomy.


\begin{acks}

The work of Enes Ulas Dincer was supported by the European Union
through the Marie Sk{\l}odowska-Curie Actions (MSCA) project RAICAM
under Grant Agreement No.~101072634.

The contributions of Alexandra Nick, Barbara Deml, and Gerhard
Neumann were supported in part by the Deutsche Forschungsgemeinschaft
(DFG, German Research Foundation) -- SFB 1574 -- 471687386
(``Circular Factory'').

\end{acks}


\clearpage

\bibliographystyle{ACM-Reference-Format}
\bibliography{references}

@article{ajaykumar2023curricula,
  author = {Ajaykumar, Gopika and Hager, Gregory D. and Huang, Chien-Ming},
  title = {Curricula for Teaching End-Users to Kinesthetically Program Collaborative Robots},
  journal = {PLOS ONE},
  volume = {18},
  number = {12},
  pages = {e0294786},
  year = {2023},
  doi = {10.1371/journal.pone.0294786}
}

@misc{wang2026learningdeployingfleetscalereinforcement,
      title={Learning While Deploying: Fleet-Scale Reinforcement Learning for Generalist Robot Policies}, 
      author={Yi Wang and Xinchen Li and Pengwei Xie and Pu Yang and Buqing Nie and Yunuo Cai and Qinglin Zhang and Chendi Qu and Jeffrey Wu and Jianheng Song and Xinlin Ren and Jingshun Huang and Mingjie Pan and Siyuan Feng and Zhi Chen and Jianlan Luo},
      year={2026},
      eprint={2605.00416},
      archivePrefix={arXiv},
      primaryClass={cs.RO},
      url={https://arxiv.org/abs/2605.00416}, 
}

@ARTICLE{chen2011supervision,
  author={Chen, Jessie Y. C. and Barnes, Michael J. and Harper-Sciarini, Michelle},
  journal={IEEE Transactions on Systems, Man, and Cybernetics, Part C (Applications and Reviews)}, 
  title={Supervisory Control of Multiple Robots: Human-Performance Issues and User-Interface Design}, 
  year={2011},
  volume={41},
  number={4},
  pages={435-454},
  doi={10.1109/TSMCC.2010.2056682}}

@misc{cheng2024opentelevision,
  author = {Cheng, Xuxin and Li, Jialong and Yang, Shiqi and Yang, Ge and Wang, Xiaolong},
  title = {Open-TeleVision: Teleoperation with Immersive Active Visual Feedback},
  year = {2024},
  eprint = {2407.01512},
  archivePrefix = {arXiv},
  primaryClass = {cs.RO}
}

@article{chiou2021mixed,
  author = {Chiou, Manolis and Hawes, Nick and Stolkin, Rustam},
  title = {Mixed-Initiative Variable Autonomy for Remotely Operated Mobile Robots},
  journal = {ACM Transactions on Human-Robot Interaction},
  volume = {10},
  number = {4},
  pages = {1--34},
  year = {2021},
  doi = {10.1145/3472206}
}

@article{cummings2008controllerCapacity,
  author={Cummings, Mary L. and Mitchell, Paul J.},
  journal={IEEE Transactions on Systems, Man, and Cybernetics - Part A: Systems and Humans}, 
  title={Predicting Controller Capacity in Supervisory Control of Multiple UAVs}, 
  year={2008},
  volume={38},
  number={2},
  pages={451-460},
  doi={10.1109/TSMCA.2007.914757}
}

@misc{dahiya2022survey,
  author = {Dahiya, Abhinav and Aroyo, Alexander M. and Dautenhahn, Kerstin and Smith, Stephen L.},
  title = {A Survey of Multi-Agent Human-Robot Interaction Systems},
  year = {2022},
  eprint = {2212.05286},
  archivePrefix = {arXiv},
  primaryClass = {cs.RO}
}

@misc{hagenow2023coordinated,
  author = {Hagenow, Michael and Senft, Emmanuel and Orr, Nitzan and Radwin, Robert and Gleicher, Michael and Mutlu, Bilge and Losey, Dylan P. and Zinn, Michael},
  title = {Coordinated Multi-Robot Shared Autonomy Based on Scheduling and Demonstrations},
  year = {2023},
  eprint = {2303.15972},
  archivePrefix = {arXiv},
  primaryClass = {cs.RO}
}

@incollection{hart1988nasa,
  author = {Hart, Sandra G. and Staveland, Lowell E.},
  title = {Development of NASA-TLX (Task Load Index): Results of Empirical and Theoretical Research},
  booktitle = {Human Mental Workload},
  series = {Advances in Psychology},
  volume = {52},
  pages = {139--183},
  publisher = {Elsevier},
  year = {1988},
  doi = {10.1016/S0166-4115(08)62386-9}
}

@inproceedings{hoque2022thrifty,
  author = {Hoque, Ryan and Balakrishna, Ashwin and Novoseller, Ellen and Wilcox, Albert and Brown, Daniel S. and Goldberg, Ken},
  title = {ThriftyDAgger: Budget-Aware Novelty and Risk Gating for Interactive Imitation Learning},
  booktitle = {Proceedings of the 5th Conference on Robot Learning},
  series = {Proceedings of Machine Learning Research},
  volume = {164},
  pages = {598--608},
  year = {2022}
}

@misc{iyer2024openteach,
  author = {Iyer, Aadhithya and Peng, Zhuoran and Dai, Yinlong and Guzey, Irmak and Haldar, Siddhant and Chintala, Soumith and Pinto, Lerrel},
  title = {OPEN TEACH: A Versatile Teleoperation System for Robotic Manipulation},
  year = {2024},
  eprint = {2403.07870},
  archivePrefix = {arXiv},
  primaryClass = {cs.RO}
}

@inproceedings{kelly2019hgdagger,
  author = {Kelly, Michael and Sidrane, Chelsea and Driggs-Campbell, Katherine and Kochenderfer, Mykel J.},
  title = {HG-DAgger: Interactive Imitation Learning with Human Experts},
  booktitle = {Proceedings of the IEEE International Conference on Robotics and Automation},
  pages = {8077--8083},
  year = {2019}
}

@article{lewis2013multi,
  author = {Lewis, Michael},
  title = {Human Interaction With Multiple Remote Robots},
  journal = {Reviews of Human Factors and Ergonomics},
  volume = {9},
  number = {1},
  pages = {131--174},
  year = {2013},
  doi = {10.1177/1557234X13506688}
}

@inproceedings{liu2025factr,
  author = {Liu, Jason Jingzhou and Li, Yulong and Shaw, Kenneth and Tao, Tony and Salakhutdinov, Ruslan and Pathak, Deepak},
  title = {FACTR: Force-Attending Curriculum Training for Contact-Rich Policy Learning},
  booktitle = {Robotics: Science and Systems},
  year = {2025},
  doi = {10.15607/RSS.2025.XXI.079}
}

@article{losey2022physical,
  author = {Losey, Dylan P. and Bajcsy, Andrea and O'Malley, Marcia K. and Dragan, Anca D.},
  title = {Physical Interaction as Communication: Learning Robot Objectives Online from Human Corrections},
  journal = {The International Journal of Robotics Research},
  volume = {41},
  number = {1},
  pages = {20--44},
  year = {2022},
  doi = {10.1177/02783649211050958}
}

@misc{mandlekar2020human,
  author = {Mandlekar, Ajay and Xu, Danfei and Martin-Martin, Roberto and Zhu, Yuke and Li, Fei-Fei and Savarese, Silvio},
  title = {Human-in-the-Loop Imitation Learning Using Remote Teleoperation},
  year = {2020},
  eprint = {2012.06733},
  archivePrefix = {arXiv},
  primaryClass = {cs.RO}
}

@misc{mehta2022unified,
  author = {Mehta, Shaunak A. and Losey, Dylan P.},
  title = {Unified Learning from Demonstrations, Corrections, and Preferences during Physical Human-Robot Interaction},
  year = {2022},
  eprint = {2207.03395},
  archivePrefix = {arXiv},
  primaryClass = {cs.RO}
}

@article{nick2025framework,
    author = {Nick, A. M. and Damm, N. and Reiser, J. E. and  Baumann, M. and Deml, B.},
    title = {Understanding teleoperation: A human-centered framework for workplace design},
    journal = {Zeitschrift für Arbeitswissenschaft},
    year = {2025},
    doi ={10.1007/s41449-025-00492-3},
    number = {79},
    pages = {581--593}
}

@article{ojer2025supervision,
  author={Ojer, Marco and Valdés, Sergio and Garcia, Ander and Oregui, Xabier and Gastesi, Iker and Lin, Xiao and Mendizabal-Arrieta, Iñigo and Sanchez, Jairo R. and Lazkano, Elena},
  journal={IEEE Access}, 
  title={Operator as a Service: A New Concept for Remote Supervision of Automated Manufacturing Lines}, 
  year={2025},
  volume={13},
  number={},
  pages={93661-93671},
  doi={10.1109/ACCESS.2025.3574415}
}

@inproceedings{olsen2004fanout,
  author = {Olsen, Dan R. Jr. and Wood, Stephen Bart},
  title = {Fan-out: Measuring Human Control of Multiple Robots},
  booktitle = {Proceedings of the SIGCHI Conference on Human Factors in Computing Systems},
  pages = {231--238},
  year = {2004},
  doi = {10.1145/985692.985722}
}

@article{reyBecerra2026robotWorkforce,
    author = {Estefany Rey-Becerra and Sascha Wischniewski},
    title = {Mastering a robot workforce: review of single human multiple robots systems and their impact on occupational safety and health and system performance},
    journal = {Ergonomics},
    volume = {69},
    number = {8},
    pages = {1425--1449},
    year = {2026},
    publisher = {Taylor \& Francis},
    doi = {10.1080/00140139.2025.2529316},
}

@misc{rosen2023vr,
  author = {Rosen, Eric and Jha, Devesh K.},
  title = {A Virtual Reality Teleoperation Interface for Industrial Robot Manipulators},
  year = {2023},
  eprint = {2305.10960},
  archivePrefix = {arXiv},
  primaryClass = {cs.RO}
}

@inproceedings{ross2011dagger,
  author = {Ross, Stephane and Gordon, Geoffrey J. and Bagnell, Drew},
  title = {A Reduction of Imitation Learning and Structured Prediction to No-Regret Online Learning},
  booktitle = {Proceedings of the Fourteenth International Conference on Artificial Intelligence and Statistics},
  pages = {627--635},
  year = {2011}
}

@misc{seligmann2026vlafail,
  author = {Seligmann, Florian and Gospodinov, Emiliyan and Dincer, Enes Ulas and Neumann, Gerhard},
  title = {VLA-FAIL: Efficient Task Failure Detection for Finetuned Vision-Language-Action Models},
  year = {2026},
  eprint = {2606.21386},
  archivePrefix = {arXiv},
  primaryClass = {cs.LG},
  doi = {10.48550/arXiv.2606.21386}
}

@inproceedings{tykal2016incrementally,
  author = {Tykal, Martin and Montebelli, Alberto and Kyrki, Ville},
  title = {Incrementally Assisted Kinesthetic Teaching for Programming by Demonstration},
  booktitle = {Proceedings of the 11th ACM/IEEE International Conference on Human-Robot Interaction},
  pages = {205--212},
  year = {2016},
  doi = {10.1109/HRI.2016.7451753}
}

@inproceedings{whitney2017comparing,
  author = {Whitney, David and Rosen, Eric and Phillips, Elizabeth and Konidaris, George and Tellex, Stefanie},
  title = {Comparing Robot Grasping Teleoperation Across Desktop and Virtual Reality with ROS Reality},
  booktitle = {International Symposium on Robotics Research},
  pages = {335--350},
  year = {2017}
}

@misc{wu2023gello,
  author = {Wu, Philipp and Shentu, Yide and Yi, Zhongke and Lin, Xingyu and Abbeel, Pieter},
  title = {GELLO: A General, Low-Cost, and Intuitive Teleoperation Framework for Robot Manipulators},
  year = {2023},
  eprint = {2309.13037},
  archivePrefix = {arXiv},
  primaryClass = {cs.RO}
}

@misc{xu2022shared,
  author = {Xu, Shiyu and Moore, Scott and Cosgun, Akansel},
  title = {Shared-Control Robotic Manipulation in Virtual Reality},
  year = {2022},
  eprint = {2205.10564},
  archivePrefix = {arXiv},
  primaryClass = {cs.RO}
}

@inproceedings{zhao2023act,
  author = {Zhao, Tony Z. and Kumar, Vikash and Levine, Sergey and Finn, Chelsea},
  title = {Learning Fine-Grained Bimanual Manipulation with Low-Cost Hardware},
  booktitle = {Robotics: Science and Systems},
  year = {2023},
  doi = {10.15607/RSS.2023.XIX.016}
}

@inproceedings{jiang2024comprehensive,
  author    = {Xinkai Jiang and Paul Mattes and Xiaogang Jia and
               Nicolas Schreiber and Gerhard Neumann and Rudolf Lioutikov},
  title     = {A Comprehensive User Study on Augmented Reality-Based
               Data Collection Interfaces for Robot Learning},
  booktitle = {Proceedings of the 2024 ACM/IEEE International Conference
               on Human-Robot Interaction},
  pages     = {333--342},
  year      = {2024},
  publisher = {Association for Computing Machinery},
  doi       = {10.1145/3610977.3634995}
}

@article{li2025train,
  author  = {Haozhuo Li and Yuchen Cui and Dorsa Sadigh},
  title   = {How to Train Your Robots? The Impact of Demonstration
             Modality on Imitation Learning},
  journal = {arXiv preprint arXiv:2503.07017},
  year    = {2025},
  doi     = {10.48550/arXiv.2503.07017}
}

@article{dincer2026multiview,
  author        = {Dincer, Enes Ulas and Zaremski, Manuel and Nick, Alexandra
                   and Wucher, Elias and Deml, Barbara and Neumann, Gerhard},
  title         = {A Multi-View 3D Telepresence System for
                   {XR} Robot Teleoperation},
  journal       = {arXiv preprint arXiv:2604.03730},
  year          = {2026},
  eprint        = {2604.03730},
  archivePrefix = {arXiv},
  primaryClass  = {cs.RO},
  doi           = {10.48550/arXiv.2604.03730}
}

@inproceedings{iris2025,
  author    = {Jiang, Xinkai and Yuan, Qihao and Dincer, Enes Ulas and
               Zhou, Hongyi and Li, Ge and Li, Xueyin and Jia, Xiaogang and
               Schnizer, Timo and Schreiber, Nicolas and Liao, Weiran and
               Haag, Julius and Li, Kailai and Neumann, Gerhard and
               Lioutikov, Rudolf},
  title     = {{IRIS}: An Immersive Robot Interaction System},
  booktitle = {Proceedings of the 9th Conference on Robot Learning},
  series    = {Proceedings of Machine Learning Research},
  volume    = {305},
  pages     = {2555--2582},
  year      = {2025},
  publisher = {PMLR},
  eprint    = {2502.03297},
  archivePrefix = {arXiv},
  primaryClass  = {cs.RO}
}

@inproceedings{liu2023robot,
  author    = {Liu, Huihan and Nasiriany, Soroush and Zhang, Lance and
               Bao, Zhiyao and Zhu, Yuke},
  title     = {Robot Learning on the Job: Human-in-the-Loop Autonomy
               and Learning During Deployment},
  booktitle = {Proceedings of Robotics: Science and Systems},
  year      = {2023},
  address   = {Daegu, Republic of Korea},
  month     = {July},
  doi       = {10.15607/RSS.2023.XIX.005}
}

@inproceedings{chi2023diffusionpolicy,
  title={Diffusion Policy: Visuomotor Policy Learning via Action Diffusion},
  author={Chi, Cheng and Feng, Siyuan and Du, Yilun and Xu, Zhenjia and Cousineau, Eric and Burchfiel, Benjamin and Song, Shuran},
  booktitle={Proceedings of Robotics: Science and Systems},
  year={2023},
  url={https://diffusion-policy.cs.columbia.edu/}
}

\end{document}